%% file: main.tex
\documentclass[11pt]{article}

\usepackage[preprint]{acl}

\usepackage{times}
\usepackage{latexsym}
\usepackage[T1]{fontenc}
\usepackage[utf8]{inputenc}
\usepackage{microtype}
\usepackage{inconsolata}
\usepackage{graphicx}
\usepackage{booktabs}
\usepackage{colortbl}
\usepackage{amsmath}

\definecolor{reportPresent}{HTML}{006B61}
\definecolor{reportDenied}{HTML}{68409A}
\definecolor{reportUnclear}{HTML}{586B80}
\definecolor{contributionHeading}{HTML}{354F6B}
\definecolor{deltaNeg}{HTML}{9E3A33}
\newcommand{\PreVisitCore}{PreVisit-Core}
\newcommand{\PreVisitRepo}{\href{https://github.com/zxh20001117/PreVisit}{GitHub}}

\DeclareRobustCommand{\caseBadge}[1]{\textcircled{\scriptsize #1}}
\newcommand{\contribution}[1]{\textcolor{contributionHeading}{\textbf{#1}}}
\newcommand{\posd}[1]{\textcolor{reportPresent}{$+#1$}}
\newcommand{\negd}[1]{\textcolor{deltaNeg}{$-#1$}}
\newcommand{\tableBar}[2]{%
  \rlap{\textcolor{contributionHeading!14}{\rule[0.55pt]{#1}{2pt}}}%
  \makebox[#1][l]{\textcolor{contributionHeading!72}{\rule[0.55pt]{#2}{2pt}}}%
}
\makeatletter
\newcommand{\resultRowBand}{%
  \noalign{\vbox to 0pt{%
    \color{contributionHeading!8}%
    \hrule width \textwidth height \dimexpr\ht\@arstrutbox+\dp\@arstrutbox\relax
    \vss
  }}%
}
\makeatother
\DeclareRobustCommand{\turnMark}{\textsuperscript{\ensuremath{\dagger}}}
\newcommand{\dashedrule}[1]{%
  \noalign{\vskip 2.5pt\hbox to #1{\color{black!50}\cleaders\hbox{\hspace{1pt}\rule{3pt}{0.45pt}\hspace{1pt}}\hfill}\vskip 2.5pt}%
}

\title{Beyond the Chief Complaint:\\
Learning to Ask What Matters for Diagnosis}
\author{%
  Xuhui Zheng$^{\ast}$\hspace{1.55em}%
  Guanyu Wang$^{\ast}$\hspace{1.55em}%
  Zhoujian Sun$^{\ast\dagger}$\\[1pt]
  \textbf{Zhifeng Wang\hspace{1.35em}Yue He\hspace{1.35em}%
  Li Wang\hspace{1.35em}Pengwei Yan\hspace{1.35em}Danfeng Cheng}\\[1pt]
  \textbf{Minghui Yang$^{\ddagger}$\hspace{1.55em}Jinjie Gu}\\[3pt]
  \normalfont
  \raisebox{-6.42pt}[0pt][0pt]{\includegraphics[height=19pt]{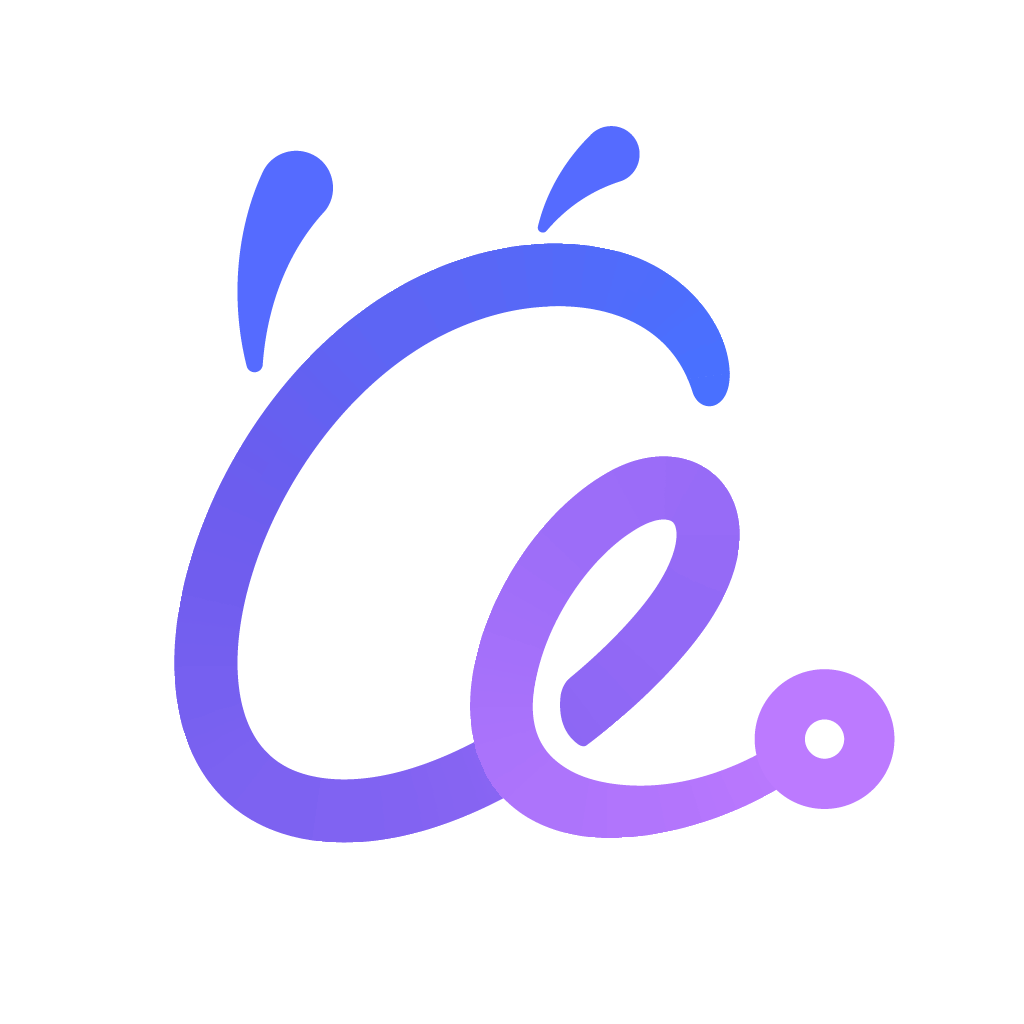}}%
  \hspace{0.13em}Ant Health, Ant Group}
\hypersetup{
  pdftitle={Beyond the Chief Complaint: Learning to Ask What Matters for Diagnosis},
  pdfauthor={Xuhui Zheng, Guanyu Wang, Zhoujian Sun, Zhifeng Wang, Yue He, Li Wang, Pengwei Yan, Danfeng Cheng, Minghui Yang, Jinjie Gu}
}

\begin{document}
\maketitle
\begingroup
  \makeatletter
  \renewcommand{\@makefntext}[1]{\noindent#1}
  \makeatother
  \footnotetext[0]{%
    $^{\ast}$These authors contributed equally and share first authorship.\\
    $^{\dagger}$Project leader.\quad $^{\ddagger}$Corresponding author.}
\endgroup

\begin{abstract}
\input{sections/abstract}
\end{abstract}

% Keep captions and floats close to the passages that discuss them.
\setlength{\textfloatsep}{9pt plus 4pt minus 2pt}
\setlength{\dbltextfloatsep}{9pt plus 6pt minus 2pt}
\setlength{\dblfloatsep}{8pt plus 2pt minus 1pt}
\setlength{\floatsep}{8pt plus 2pt minus 1pt}
\captionsetup{skip=4pt}

% Share spare column space across paragraph breaks without changing line spacing.
\setlength{\parskip}{0pt plus 2pt}
\input{sections/introduction}
\input{sections/related-work}
\input{sections/method}
\input{sections/evaluation}
\input{sections/conclusion}

\clearpage
\input{sections/limitations}

% Set the leading only inside the bibliography.
\setlength{\parskip}{0pt}
\AddToHookNext{cmd/thebibliography/after}{\setlength{\baselineskip}{13.3pt}}
\bibliography{references}

\clearpage
\appendix
\setlength{\parskip}{0pt plus 3pt}
\input{sections/appendix}

\end{document}

%% file: sections/abstract.tex
% !TeX root = ../main.tex
\frenchspacing
\spaceskip=0.25em plus 0.15em minus 0.10em\relax
\hyphenpenalty=150\relax
Before a medical visit, a patient asks an AI assistant,
\emph{``What could this be, and can it wait?''}
Both answers may hinge on a symptom the patient
mentions only if asked. Scoring advice alone cannot
distinguish \emph{better questioning} from
\emph{better use of the same facts}. It gives little
guidance on which questions to reward.
Our benchmark on \mbox{\PreVisitCore{}} and \mbox{MIMIC-IV}
limits simulated patients to what they could report
before examination. To compare histories, two fixed
\emph{reader} models diagnose each case at matched
turns without the original advice.
We score each question, topic coverage and advice
separately. Pooling them in standard GRPO can
penalize a useful question as heavily as poor advice.
Turn-weighted GRPO scales the shared advantage
using each turn's score.
After training, our compact models outperform
proprietary baselines on both datasets in diagnostic
direction and a combined assessment and referral score.
Under our primary judge, adding turn weights to
standard GRPO barely changes the interviewer's
agreement with discharge diagnoses. Yet the
resulting histories improve both readers' agreement by
\textcolor{reportPresent}{\textbf{5.49~to~12.45~points}} out of 100.
\textbf{A model that learns to ask well can improve
a~\mbox{diagnosis} it~never~makes.}
We release both test sets, the simulator, scoring tools, model
weights, and training and inference code and configurations
via~\PreVisitRepo.

%% file: sections/introduction.tex
% !TeX root = ../main.tex
\section{Introduction}
\label{sec:introduction}

\newlength{\savedtextfloatsep}
\setlength{\savedtextfloatsep}{\textfloatsep}
\setlength{\textfloatsep}{6pt minus 1pt}

\emph{``I sometimes choke when I eat.''}
Before a medical visit, this may be all a patient tells an AI
assistant. Yet they want to know what might be wrong,
where to seek care and how soon.

\begin{figure}[!t]
  \centering
  \includegraphics[width=\columnwidth]{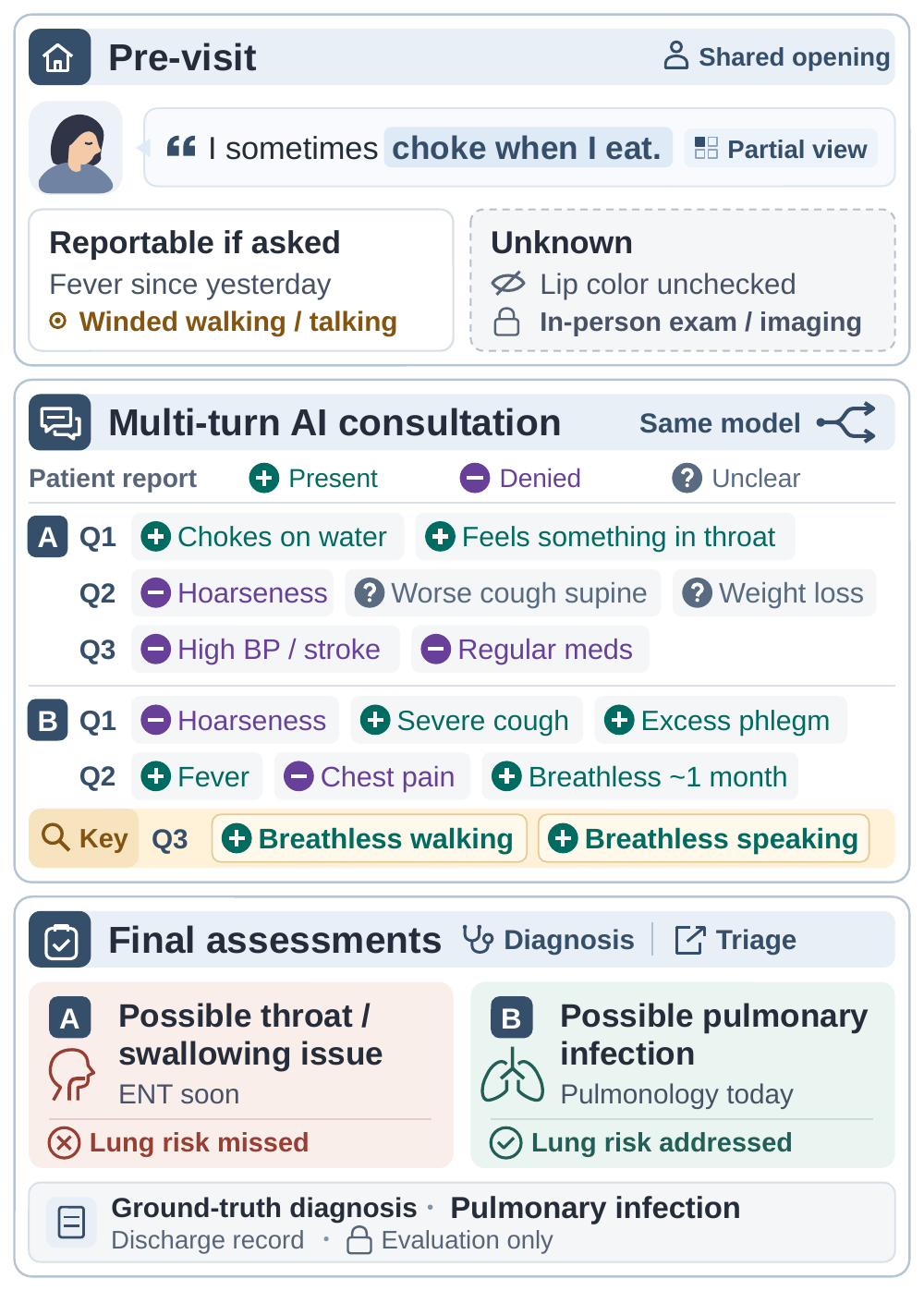}
  \caption[One complaint, two referrals]{%
    \textbf{One complaint, two referrals.}
    In~\caseBadge{A}, the model suspects a swallowing
    disorder and recommends an ENT visit.
    In~\caseBadge{B}, it learns that even talking leaves
    the patient winded, suspects a pulmonary infection
    and recommends seeing a pulmonologist that day.
    The two independently sampled training interviews
    already differ before the highlighted follow-up.}
  \label{fig:task-overview}
\end{figure}

Figure~\ref{fig:task-overview} shows one model interviewing
the same simulated patient twice. In~\caseBadge{A}, it never
asks about breathing. In~\caseBadge{B}, fever and about
a month of breathlessness point to the \emph{pulmonary
infection} recorded at discharge.

A follow-up reveals that even talking leaves the patient
winded. That detail helps explain why the model recommends
\emph{same-day care}.

A model can miss the urgency by \emph{failing to ask
about breathing} or by \emph{failing to act on the answer}.
Its final advice alone cannot tell us which mistake
to correct.

\begin{center}
\textbf{How can we evaluate questions turn by turn
and train a model to elicit the history needed for
preliminary diagnosis and referral?}
\end{center}

Longer interviews give a model more chances to
discover that the patient is short of breath.
\mbox{MedDDC-Eval}~\citep{zhang2026medddc}
gives a fixed reader completed histories of
varying lengths. ELICITED~\citep{elicited2026} tracks
information gathering and triage uncertainty at matched
turns. Neither pairs \emph{question-level assessment}
with a test of which history better supports
\emph{diagnosis and referral} at equal turn counts.

A follow-up like the one in~\caseBadge{B} can earn a
training reward for what it reveals~\citep{ding2026promed}.
In~\caseBadge{A}, there is no question about breathing
to score. Topic coverage can flag that omission.
Yet pooling question, coverage and advice scores in
standard group relative policy optimization (GRPO)
gives every turn the same advantage.
\textbf{Getting the advice wrong should not teach the
model to skip the question that revealed the risk.}

Our pre-visit benchmark separates
\textbf{what interviewers uncover} from
\textbf{how they use the answers}. We build
\PreVisitCore{} from private discharge records and
adapt MIMIC-IV~\citep{johnson2023mimiciv} for evaluation
only. In both, we limit simulated patients to
\emph{what they could report before examination}.
We score each question in context and assess topic
coverage and final advice separately.

In~\caseBadge{B}, the second exchange reveals the
\emph{duration} of breathlessness and the third its
\emph{severity}. Topic counts alone cannot establish
diagnostic value. We match dialogues by case, opening
and number of completed exchanges. Two fixed
\emph{reader} models propose a diagnosis and referral
without seeing the original advice.

On separate training cases, we compare whole interviews
so that omissions count. \textbf{Turn-weighted GRPO} reuses
question and advice scores to rescale the shared
advantage turn by turn. Higher-scoring turns retain
more credit or incur a smaller penalty.

\par\addvspace{0.45\baselineskip}
\noindent\textsc{Contributions}\enspace
{\color{contributionHeading!45}\leaders\hrule height 0.45ex depth -0.39ex\hfill\kern0pt}%
\par\nobreak
\begin{list}{\textcolor{contributionHeading}{\sffamily\bfseries\arabic{enumi}.}}%
  {\usecounter{enumi}\setlength{\topsep}{3pt}\setlength{\itemsep}{3pt}%
   \setlength{\parsep}{0pt}\setlength{\partopsep}{0pt}%
   \setlength{\leftmargin}{1.5em}\setlength{\labelwidth}{1.1em}%
   \setlength{\labelsep}{0.4em}}
  \item \contribution{A pre-visit benchmark.}
    We release two test sets, a simulator and scoring
    tools to assess the diagnostic value of elicited
    histories (Sections~\ref{sec:experiment-prefix}
    and~\ref{sec:experiment-evidence}).
  \item \contribution{Turn-weighted GRPO.}
    It improves all four measures of question quality
    over GRPO and Uniform-Matched on both datasets
    \mbox{(Table~\ref{tab:turn-weighting-gains})}.
  \item \contribution{Final scores can hide better histories.}
    Turn weighting changes the interviewer's diagnostic
    direction by at most \mbox{1.48 points} under our primary
    judge. At matched turns, both readers gain
    \textcolor{reportPresent}{\textbf{\mbox{5.49--12.45 points}}}
    (Figure~\ref{fig:strict-prefix-effects}).
\end{list}

\setlength{\textfloatsep}{\savedtextfloatsep}

%% file: sections/related-work.tex
% !TeX root = ../main.tex
\section{Related Work}
\label{sec:related-work}

\paragraph{What can patients report?}
Simulated clinics let agents interview patients and
order tests~\citep{chen2026gpagentbench,qiu2025diaggym}.
In EviMed, some models diagnose more accurately
despite gathering less evidence~\citep{long2026evimed}.
That distinction matters when assistants take histories
before a visit~\citep{tao2026prea,brodeur2026amie}. In
triage~\citep{hua2026care,heerschap2026acuity}, a detail
that changes the urgency of care may emerge only
on follow-up~\citep{ustriagebench2026}.

Discharge notes can reveal more than patients knew at
presentation~\citep{zhu2026hindsight}. MedCIA excludes later
test results from its inquiry targets~\citep{wenbo2026medcia}.
ClinVerse checks whether simulated patients disclose
privileged information~\citep{clinverse2026}.
On \PreVisitCore{} and MIMIC-IV, we use this boundary
to test the limits of history taking. We measure what
readers gain when we supplement the interview first
with \emph{details the patient could have reported}
and then with \emph{examination and test findings}
(Section~\ref{sec:experiment-evidence}).

\paragraph{How useful is a history?}
In a MedDDC-Eval audit, changing only the diagnostic
reader reversed some interviewer rankings~\citep{zhang2026medddc}.
Even with a fixed reader, \emph{what the reader sees}
matters. ELICITED tracks a triage reader's uncertainty
as structured facts accumulate alongside clinical
data~\citep{elicited2026}. For each case, our readers see
the \emph{original questions and answers} up to the same
turn, without the interviewer's advice. We test whether
changing interviewers helps the same reader match
the discharge diagnosis and recommend where and how
soon to seek care (Section~\ref{sec:experiment-prefix}).

% Queue the two-column Method figure before the next page is built.
\input{sections/method/overview}
\paragraph{What earns a question credit?}
Clinical agents learn to take histories and diagnose
through interaction~\citep{lai2026doctor,feng2026doctoragent,lievin2026residency}.
Step rewards guide search and
revision~\citep{zheng2025stepsearch,an2026erase}. Group Turn
Policy Optimization~\citep[GTPO,][]{ding2026gtpo} normalizes
discounted returns across turns. Advantages can
differ in sign within one trajectory. In clinical
dialogue, SPAR penalizes redundant or unsafe
turns~\citep{baichuan2026m3}.

PCQC compares alternative questions at the same turn
using answers generated from privileged patient
data~\citep{li2026pcqc}. ProMed~\citep{ding2026promed} uses
Shapley information gain to score questions and share
part of the reward for a correct answer among them.
It assigns these rewards to tokens \emph{before group
normalization}.

Even a series of relevant questions can leave a
crucial symptom unexplored. Feedback on the whole
interview can capture such omissions.
MedDDC-Eval combines feedback on the interview and
diagnosis in one training reward~\citep[Table~S8]{zhang2026medddc}.
Standard GRPO then assigns every turn the same
advantage~\citep{shao2024deepseekmath}. When it is positive,
a redundant question earns as much credit as a
correct diagnosis.

\contribution{Fine-grained evaluation does not guarantee fine-grained learning.}
We propose \emph{turn-weighted GRPO} to preserve both
levels of feedback. Comparing whole interviews sets
the sign of the shared advantage. \emph{After group
normalization}, we reuse the question and advice
scores to scale its magnitude for each turn
\mbox{(Equation~\ref{eq:turn-advantage})}.

%% file: sections/method/overview.tex
% !TeX root = ../../main.tex
\begin{figure*}[!t]
  \centering
  \includegraphics[width=.89\textwidth]{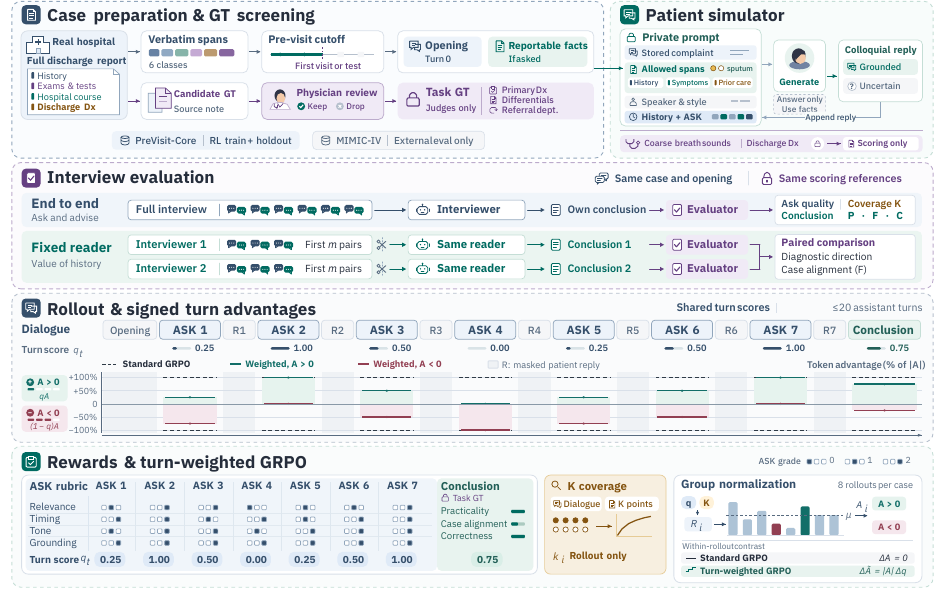}
  \caption[Evaluating histories and training interviewers]{%
    \textbf{Evaluating histories and training interviewers.}
    Both datasets separate reportable facts from evidence reserved for scoring
    (top, \PreVisitCore{}).
    \contribution{End to end,} we score questions, coverage and advice.
    A \textcolor{reportPresent}{\textbf{fixed reader}} diagnoses and recommends care
    from two histories of the same case. It sees each separately, with only the
    common opening and first $m$ exchanges and no final advice.
    In training, question and advice scores enter the reward and scale each turn's
    advantage. \textsc{Ask}~1 ($q=0.25$) retains
    \textcolor{reportPresent}{$25\%$ of a positive advantage} or
    \textcolor{deltaNeg}{$75\%$ of a negative one}.}
  \label{fig:method-overview}
\end{figure*}

%% file: sections/method.tex
% !TeX root = ../main.tex
\section{Method}
\label{sec:method}

A consultation yields \emph{advice for the patient} and a
\emph{history another model can use}. We evaluate the
interviewer end to end and test the history with a
fixed reader (Figure~\ref{fig:method-overview}).

\input{sections/method/episodes}%

\input{sections/method/simulator}%

\input{sections/method/interview-evaluation}%

\input{sections/method/consultation-feedback}%

% Queue Table 1 here so its two-column float opens the results page.
\input{sections/evaluation/main-results-table}%
\input{sections/method/turn-weighted-grpo}%

%% file: sections/method/episodes.tex
% !TeX root = ../../main.tex
\subsection{Cases and Simulated Patients}
\label{sec:case-construction}

From each discharge record, we separate what a patient
or proxy could report before the visit from later
findings. The patient in Figure~\ref{fig:method-overview} can describe
their sputum, but coarse breath sounds require an
examination.

\begin{list}{\color{contributionHeading}\raisebox{.15ex}{\scriptsize$\bullet$}}{%
  \setlength{\leftmargin}{1em}\setlength{\labelsep}{.45em}%
  \setlength{\topsep}{1pt}\setlength{\partopsep}{0pt}%
  \setlength{\itemsep}{1.4pt}\setlength{\parsep}{0pt}}
  \item The \emph{opening} states why the patient seeks advice.
  \item \emph{Reportable facts} ground the simulator's replies.
  \item \emph{Inquiry targets} identify topics worth asking
    about even when the patient is unsure.
\end{list}

We build \PreVisitCore{} from private discharge records.
Physicians screened candidate diagnoses and referral
specialties for its training and test splits. We adapt
\mbox{MIMIC-IV}~\citep{johnson2023mimiciv} to the same protocol
for testing only (Appendix~\ref{sec:appendix},
Table~\ref{tab:appendix-cohort-stats}).

%% file: sections/method/simulator.tex
% !TeX root = ../../main.tex
\label{sec:consultation-environment}
\noindent\contribution{Who sees what?}\enspace
{\color{contributionHeading!45}\leaders\hrule height 0.43ex depth -0.35ex\hfill\kern0pt}\par\nobreak
\noindent
We hold each case's opening and the simulator's
reportable facts fixed across interviewers.

\smallskip\noindent\begin{minipage}{\columnwidth}
{\small\renewcommand{\arraystretch}{1.22}%
\begin{tabular}{@{}l@{\hspace{0.8em}}>{\raggedright\arraybackslash}p{0.715\columnwidth}@{}}
  \contribution{Interviewer} & Opening and dialogue so far. \\
  \textbf{Simulator} & Recorded complaint, reportable facts,
    speaker context and dialogue. \\
  \textcolor{reportPresent}{\textbf{Reader}} & Opening and first $m$ exchanges,
    without the interviewer's advice. \\
  \textcolor{reportDenied}{\textbf{Evaluator}} & Dialogue, advice, inquiry targets,
    later findings, diagnosis and referral references.
\end{tabular}}\par
\end{minipage}\par
\smallskip\noindent
The recorded complaint can be more specific than
the opening. We prompt the simulator to answer
only the current question in everyday language
and express uncertainty about missing details.

One \emph{exchange} pairs a questioning turn with the
patient's reply. The interviewer then follows up or
gives a provisional diagnosis, referral and care advice
(Appendix~\ref{sec:appendix-rollouts}).

We audit simulator inputs and replies for workup
findings (Appendices~\ref{sec:appendix-material-audit}
and~\ref{sec:appendix-behavior-audit}). We separately
test what other reportable facts and subsequent
findings add (Figure~\ref{fig:evidence-diagnosis-gains}).

%% file: sections/method/interview-evaluation.tex
% !TeX root = ../../main.tex
\subsection{Evaluating the Interview}
\label{sec:interview-evaluation}

\noindent\contribution{End-to-end consultation}\enspace
{\color{contributionHeading!45}\leaders\hrule height 0.43ex depth -0.35ex\hfill\kern0pt}\par\nobreak
\noindent
\emph{Question quality} (\textsc{Ask}) is the mean score across
question turns. An automated evaluator rates each
for relevance, timing, tone and grounding in the
dialogue so far, without seeing the patient's next reply.

\emph{Topic coverage} ($K$) is the fraction of inquiry
targets explicitly asked about or volunteered. Each
counts once, even if unanswered. In Figure~\ref{fig:task-overview}\caseBadge{A},
the patient denies hoarseness and is unsure about
weight loss. Both topics count, while breathing
difficulties go unexplored.

The \emph{conclusion score} combines practicality ($P$),
case alignment ($F$) and medical correctness ($C$).
$F$ covers \emph{diagnostic direction}, specialty match,
urgency and how well the history supports the advice.
Diagnostic direction measures agreement with the
discharge diagnosis ($0$, $0.5$ or $1$). For full credit,
the leading diagnosis must match the reference and
be supported by the dialogue (Appendix~\ref{sec:appendix-scoring},
Table~\ref{tab:rubric-anchors}).

\par\smallskip
\noindent\textcolor{reportPresent}{\textbf{Fixed-reader comparison}}\enspace
{\color{reportPresent!45}\leaders\hrule height 0.43ex depth -0.35ex\hfill\kern0pt}\par\nobreak
\noindent
In~\caseBadge{B}, even talking leaves the patient winded.
A topic count cannot show what that detail adds to
a diagnosis, and the interviewer's own advice also
reflects its reasoning. We therefore vary the
\emph{interviewer} and hold the \emph{reader} fixed.

For each $m\in\{6,8,10\}$, we pair interviews of
the same case only if both policies complete at least
$m$ exchanges. Each of two readers sees the common
opening and the first $m$ original question--answer
pairs, one history per call. It proposes a diagnosis
and referral for each history without seeing the
interviewer's advice or asking further questions.

We score both against case references and average
\textbf{within-case differences} in diagnostic direction
and $F$ per reader and $m$
(Section~\ref{sec:experiment-prefix}, Appendix~\ref{sec:appendix-paired-pf}).
In a separate ten-turn test, DeepSeek sees only
the opening and extracted patient facts.

%% file: sections/method/consultation-feedback.tex
% !TeX root = ../../main.tex
\subsection{From Evaluation to Training}
\label{sec:consultation-rewards}

We sample a group of interviews for each opening
in the separate \PreVisitCore{} training set.
Fixed~readers play no role in training. Only assistant
tokens contribute to the loss (Appendix~\ref{sec:appendix-rollouts}).

A topic neither party raises leaves no turn to score.
To account for such omissions, we compare
\emph{whole interviews}. The reward $R_i$ for interview $i$
is a weighted mean of \textsc{Ask}, the conclusion score
and a coverage reward $k_i$. The same gain in $K$
earns more at low coverage
(Appendices~\ref{sec:appendix-scoring}
and~\ref{sec:appendix-coverage-shaping}).

%% file: sections/evaluation/main-results-table.tex
% !TeX root = ../../main.tex
\begin{table*}[!t]
  \centering
  \fontsize{8pt}{10pt}\selectfont
  \setlength{\aboverulesep}{1.3pt}
  \setlength{\belowrulesep}{1.5pt}
  \setlength{\tabcolsep}{1.45pt}
  \renewcommand{\arraystretch}{0.83}
  \newcommand{\modelGroup}[1]{%
    \multicolumn{15}{@{}l@{}}{%
      \hbox to \textwidth{\footnotesize\contribution{#1}\hskip 6pt%
        {\color{contributionHeading!42}\leaders\hrule height 2.5pt depth -2.1pt\hfill}}}\\}
  \newcommand{\formatErrorMark}{%
    \hyperref[tab:terminal-format-rates]{\textsuperscript{\ensuremath{\diamond}}}}
  \begin{tabular*}{\textwidth}{@{\extracolsep{\fill}}l*{7}{c}@{\hspace{10pt}}*{7}{c}@{}}
    \toprule
    & \multicolumn{7}{c@{\hspace{10pt}}}{\contribution{\PreVisitCore} ($n=256$)}
    & \multicolumn{7}{c@{}}{\contribution{MIMIC-IV} ($n=512$)} \\
    \cmidrule(l{2pt}r{10pt}){2-8}\cmidrule{9-15}
    \textbf{System} & \contribution{Ask} & $K$ & \contribution{\boldmath$F$} & Spec. & Urg. & Conc. & \contribution{Overall}
           & \contribution{Ask} & $K$ & \contribution{\boldmath$F$} & Spec. & Urg. & Conc. & \contribution{Overall} \\
    \midrule
    \modelGroup{General-purpose models}
    GPT-5.4\formatErrorMark{} & 72.9 & 8.65 & 48.8 & 50.8 & 71.1 & 57.9 & 51.87 & 76.6 & 8.91 & 55.2 & 63.4 & 76.0 & 63.7 & 56.03 \\
    GPT-5.6 Luna & 22.7 & 5.42 & 51.6 & 51.6 & 73.6 & 60.2 & 38.54 & 49.2 & 6.55 & 52.8 & 51.3 & 76.5 & 65.1 & 47.49 \\
    GPT-5.6 Sol & 78.3 & 13.83 & \underline{59.3} & 59.0 & 83.0 & 63.8 & 58.68 & 75.2 & 12.73 & 58.5 & 57.0 & 84.1 & 68.2 & 59.55 \\
    GPT-5.6 Terra & 68.4 & 10.38 & 54.9 & 50.2 & 79.9 & 61.8 & 53.19 & 71.3 & 8.58 & 53.8 & 52.6 & 80.2 & 65.4 & 54.97 \\
    GPT-6 Luna & 35.3 & 5.82 & 47.3 & 38.2 & 73.9 & 57.2 & 40.74 & 53.3 & 6.91 & 51.3 & 38.9 & 78.5 & 63.8 & 49.20 \\
    GPT-6 Sol & 75.7 & 13.60 & 56.7 & 51.3 & 79.9 & 63.6 & 57.79 & 68.4 & 13.83 & 58.0 & 45.8 & 86.8 & 67.9 & 58.24 \\
    GPT-6.1 Terra & 79.4 & 11.66 & 59.1 & 53.2 & 80.6 & 64.7 & 58.44 & 71.5 & 10.96 & \underline{63.7} & 52.3 & 86.4 & 70.3 & 59.03 \\
    \addlinespace[1pt]
    Claude Haiku 5.5\formatErrorMark{} & 68.1 & 17.77 & 55.6 & 57.5 & 76.8 & 59.9 & 55.78 & 76.5 & 13.62 & 54.7 & 60.0 & 76.2 & 62.6 & 57.51 \\
    Claude Opus 5\formatErrorMark{} & 72.4 & 16.18 & 51.1 & 52.1 & 74.1 & 56.1 & 53.77 & 66.2 & 14.33 & 54.6 & 56.8 & 78.7 & 63.2 & 55.67 \\
    Claude Sonnet 5.5\formatErrorMark{} & 77.0 & 13.31 & 58.5 & 62.6 & 78.6 & 61.2 & 56.84 & 78.4 & 11.32 & 57.1 & 61.5 & 81.1 & 65.6 & 58.56 \\
    \addlinespace[1pt]
    DeepSeek V4 Flash\formatErrorMark{} & 53.7 & 12.90 & 51.9 & 47.1 & 75.5 & 58.0 & 48.04 & 51.1 & 12.91 & 48.2 & 45.3 & 74.9 & 60.0 & 49.07 \\
    DeepSeek V4 Pro\formatErrorMark{} & 64.7 & 15.77 & 56.0 & 52.7 & 78.8 & 62.5 & 54.56 & 58.3 & 14.38 & 55.2 & 56.4 & 82.6 & 65.2 & 53.80 \\
    DeepSeek V4.1 Flash\formatErrorMark{} & 71.2 & 16.19 & 54.1 & 52.1 & 78.0 & 58.7 & 54.93 & 72.8 & 14.72 & 58.8 & 60.7 & 82.9 & 67.2 & 59.28 \\
    \addlinespace[1pt]
    Qwen3.8 Flash\formatErrorMark{} & 18.1 & 6.69 & 33.1 & 30.3 & 50.0 & 38.2 & 23.03 & 20.8 & 7.34 & 35.0 & 32.0 & 48.4 & 40.0 & 25.78 \\
    Qwen3.8 Max\formatErrorMark{} & 76.7 & 11.37 & 55.0 & 59.3 & 77.6 & 58.6 & 54.22 & 72.3 & 11.43 & 54.5 & 61.2 & 76.2 & 62.3 & 54.72 \\
    Qwen4 Max\formatErrorMark{} & 88.4 & 21.24 & 58.8 & 58.1 & 81.9 & 59.9 & \underline{62.25} & 89.0 & 19.80 & 60.6 & 60.9 & 83.4 & 66.8 & \underline{65.35} \\
    \addlinespace[1.5pt]
    \modelGroup{Open-weight clinical models (direct transfer, Appendix~\ref{sec:appendix-rollouts})}
    Doctor-R1\formatErrorMark{} & 18.8 & 5.24 & 36.9 & 44.1 & 52.6 & 45.6 & 27.97 & 28.3 & 5.76 & 35.5 & 45.0 & 50.2 & 46.0 & 29.96 \\
    DoctorAgent-RL\formatErrorMark{} & 6.5 & 6.40 & 17.6 & 11.7 & 38.3 & 25.2 & 15.95 & 6.1 & 7.96 & 15.5 & 11.0 & 35.8 & 25.1 & 16.93 \\
    DiagAgent-8B\formatErrorMark{} & 0.9 & 3.61 & 0.7 & 0.9 & 0.5 & 4.0 & 4.98 & 1.5 & 3.14 & 1.2 & 0.4 & 2.8 & 5.5 & 5.26 \\
    \addlinespace[1.5pt]
    \modelGroup{Base model and training variants}
    Qwen3.8-27B\formatErrorMark{} & 52.8 & 12.58 & 49.0 & 47.0 & 71.4 & 55.5 & 44.56 & 52.6 & 12.98 & 49.5 & 51.3 & 70.7 & 59.7 & 47.28 \\
    \arrayrulecolor{black!35}
    \specialrule{0.22pt}{1pt}{1pt}
    \arrayrulecolor{black}
    Qwen-GTPO & 91.1 & 18.37 & 63.4 & 66.2 & 79.8 & 73.0 & 68.23 & \textbf{92.6} & 19.53 & 74.3 & 79.5 & 90.5 & 80.3 & 73.10 \\
    Qwen-GRPO & 86.5 & 34.50 & 73.0 & 73.5 & 86.5 & 78.3 & 75.05 & 85.6 & 35.34 & 77.8 & 78.0 & 93.2 & 81.7 & 77.31 \\
    Uniform-Matched & 88.2 & 28.87 & 72.9 & 74.1 & 85.8 & 79.3 & 73.05 & 85.7 & 31.48 & 78.3 & 79.6 & 93.5 & 82.1 & 75.45 \\
    \contribution{Qwen-GRPO\turnMark} & \textbf{92.4} & \textbf{34.55} & \textbf{74.9} & \textbf{76.7} & \textbf{86.8} & \textbf{81.8} & \textbf{77.68} & 92.2 & \textbf{37.77} & \textbf{79.0} & \textbf{80.8} & \textbf{94.3} & \textbf{83.3} & \textbf{80.61} \\
    \addlinespace[1pt]
    \resultRowBand
    \contribution{$\Delta$ vs.\ GRPO} & \posd{6.0} & \posd{0.05} & \posd{1.9} & \posd{3.1} & \posd{0.2} & \posd{3.5} & \posd{2.63} & \posd{6.6} & \posd{2.43} & \posd{1.2} & \posd{2.8} & \posd{1.2} & \posd{1.6} & \posd{3.30} \\
    \bottomrule
  \end{tabular*}
  \caption{\textbf{End-to-end scores} ($\times 100$, $\uparrow$).
    Ask is zero without questions. $K$ is topic coverage.
    $F$ combines diagnostic direction, specialty match (Spec.), urgency (Urg.) and history use.
    Conc.\ combines $P$, $F$ and $C$. Conclusion metrics use available scores for format-valid answers.
    Overall excludes final format errors ($\diamond$, Table~\ref{tab:terminal-format-rates}).
    $\Delta$ compares turn weighting\turnMark{} with GRPO before rounding.
    Bold marks maxima. We underline the best external $F$ and Overall.}
  \label{tab:end-to-end-results}
\end{table*}

%% file: sections/method/turn-weighted-grpo.tex
% !TeX root = ../../main.tex
\subsection{Turn-Weighted GRPO}
\label{sec:turn-weighting}

In our standard GRPO baseline~\citep{shao2024deepseekmath},
all assistant tokens in rollout $i$ share one advantage,
\begin{equation}
A_i = \frac{R_i-\mu_R}{\sigma_R+\epsilon},
\label{eq:group-advantage}
\end{equation}
where $\mu_R$ and $\sigma_R$ are the mean and sample standard
deviation of rewards for that case. A question that
reveals a risk can thus incur the same penalty as
advice that ignores it.

Turn-weighted GRPO keeps the reward and clipped
objective unchanged. \emph{After group normalization}, we
\textbf{reuse each turn's score} \mbox{$q_{it}\in[0,1]$} to scale
$A_i$. For a question, $q_{it}$ is its score before
averaging (Equation~\ref{eq:question-score}). For valid advice,
it is the composite conclusion score
(Equation~\ref{eq:conclusion-score}). Coverage enters only
through $R_i$.

Multiplying a negative advantage by $q_{it}$ would
penalize high-scoring turns more than low-scoring
ones. We therefore use $q_{it}$ for credit and
$1-q_{it}$ for penalties.
Each assistant token on a scored turn $t$ receives
\begin{equation}
\widetilde{A}_{it} =
\begin{cases}
q_{it} A_i, & A_i \geq 0,\\
(1-q_{it}) A_i, & A_i < 0.
\end{cases}
\label{eq:turn-advantage}
\end{equation}
Weighting can reduce an advantage to zero but
cannot amplify it or reverse its sign.
For $A_i<0$ in Figure~\ref{fig:method-overview},
\textsc{Ask}~2 ($q=1$) incurs no penalty and \textsc{Ask}~4
($q=0$) receives the full penalty. For any two scored
turns $t$ and $u$ in one interview,
\begin{equation}
\widetilde{A}_{it} - \widetilde{A}_{iu} = |A_i|(q_{it} - q_{iu}).
\label{eq:turn-advantage-gap}
\end{equation}
A higher score thus means \textbf{more credit} for \mbox{$A_i>0$}
and \textbf{a smaller penalty} for \mbox{$A_i<0$}.

\par\smallskip
\noindent\textbf{Does allocation across turns matter?}
Turn weighting can reduce the total magnitude of
the advantages. To control for this, we train
\emph{Uniform-Matched}. On each rollout, it averages
the advantages in Equation~\ref{eq:turn-advantage} over assistant
tokens and assigns that mean to each. Since all
nonzero terms share a sign, this removes
variation across turns while preserving the \emph{sum of
absolute advantages}.
Trajectories and gradient norms can still differ
(Appendix~\ref{sec:appendix-advantage-replay}).

%% file: sections/evaluation.tex
% !TeX root = ../main.tex
\begingroup
\setlength{\textfloatsep}{6pt plus 2pt minus 1pt}
\setlength{\dbltextfloatsep}{6pt plus 2pt minus 1pt}
\setlength{\dblfloatsep}{6pt plus 2pt minus 1pt}
\setlength{\floatsep}{6pt plus 2pt minus 1pt}
\setlength{\aboverulesep}{1.3pt}
\setlength{\belowrulesep}{1.5pt}
\captionsetup{skip=3pt}
\section{Experiments}
\label{sec:evaluation}

\input{sections/evaluation/paired-results-table}%
\input{sections/evaluation/setup}%
\input{sections/evaluation/strict-plot}%

\input{sections/evaluation/end-to-end}%
\input{sections/evaluation/independent-results-table}%
% Queue the paired coverage plots one page before the interview analysis.
\input{sections/evaluation/coverage-plot}%

\input{sections/evaluation/prefix}%

\input{sections/evaluation/coverage-ablation}%

\input{sections/evaluation/evidence-plot}%
\input{sections/evaluation/evidence-tiers}\endgroup

%% file: sections/evaluation/paired-results-table.tex
% !TeX root = ../../main.tex
\begin{table*}[!t]
  \centering
  \footnotesize
  \renewcommand{\arraystretch}{0.93}
  \setlength{\tabcolsep}{2pt}
  \newcommand{\pairedCell}[3]{%
    \makebox[22pt][r]{#1}\kern2pt\makebox[46pt][l]{\scriptsize$[#2,\,#3]$}}
  \newcommand{\pairedValue}[3]{\pairedCell{$#1$}{#2}{#3}}
  \newcommand{\pairedGain}[3]{%
    \pairedCell{\textcolor{reportPresent}{\bfseries #1}}{#2}{#3}}
  \begin{tabular*}{\textwidth}{@{\extracolsep{\fill}}lcccc@{}}
    \toprule
    & \multicolumn{2}{c}{\contribution{\PreVisitCore}} & \multicolumn{2}{c}{\contribution{MIMIC-IV}} \\
    \cmidrule(lr){2-3}\cmidrule(l){4-5}
    Turn-weighted vs. & GRPO & Uniform-Matched & GRPO & Uniform-Matched \\
    \midrule
    \resultRowBand
    \textbf{Ask} & \pairedGain{+5.99}{4.74}{7.27} & \pairedGain{+4.35}{3.16}{5.55} & \pairedGain{+6.58}{5.66}{7.53} & \pairedGain{+6.47}{5.42}{7.53} \\
    \quad Relevance & \pairedGain{+3.19}{2.33}{4.08} & \pairedGain{+3.06}{2.28}{3.88} & \pairedGain{+3.49}{2.96}{4.03} & \pairedGain{+4.89}{4.09}{5.71} \\
    \quad Timing & \pairedGain{+1.45}{0.46}{2.46} & \pairedGain{+1.14}{0.14}{2.12} & \pairedGain{+2.62}{1.88}{3.40} & \pairedGain{+1.91}{1.17}{2.67} \\
    \quad Friendliness & \pairedGain{+2.28}{1.63}{2.94} & \pairedGain{+0.94}{0.35}{1.55} & \pairedGain{+2.17}{1.68}{2.65} & \pairedGain{+0.84}{0.44}{1.26} \\
    \quad Grounding & \pairedGain{+0.88}{0.60}{1.18} & \pairedGain{+0.42}{0.16}{0.69} & \pairedGain{+0.68}{0.48}{0.89} & \pairedGain{+0.28}{0.09}{0.46} \\
    \addlinespace[2pt]
    \resultRowBand
    \textbf{Conclusion} & \pairedGain{+3.45}{0.71}{6.26} & \pairedGain{+3.24}{0.53}{5.91} & \pairedValue{+1.56}{-0.16}{3.28} & \pairedGain{+2.30}{0.45}{4.15} \\
    Case alignment ($F$) & \pairedValue{+1.49}{-0.34}{4.17} & \pairedGain{+1.91}{0.45}{2.89} & \pairedValue{+1.59}{-0.41}{3.64} & \pairedValue{+1.04}{-0.14}{2.16} \\
    \quad Diagnostic direction & \pairedValue{+1.48}{-0.73}{4.11} & \pairedValue{+0.50}{-0.92}{1.92} & \pairedValue{-1.00}{-2.33}{1.14} & \pairedValue{+1.19}{-0.09}{2.47} \\
    \quad Specialty match & \pairedGain{+2.42}{1.13}{3.57} & \pairedValue{+0.91}{-0.45}{2.60} & \pairedValue{+3.66}{-0.35}{7.67} & \pairedValue{+1.09}{-1.11}{2.83} \\
    \quad Urgency & \pairedValue{+0.21}{-0.44}{1.06} & \pairedValue{+0.90}{-0.10}{2.02} & \pairedValue{+0.99}{-0.49}{2.48} & \pairedValue{+0.79}{-0.17}{1.68} \\
    \quad History use & \pairedValue{+2.72}{-0.84}{6.28} & \pairedGain{+7.89}{4.66}{11.34} & \pairedGain{+5.85}{3.09}{8.61} & \pairedGain{+9.94}{7.38}{12.50} \\
    Practicality ($P$) & \pairedGain{+4.23}{1.21}{7.26} & \pairedGain{+7.96}{4.69}{11.22} & \pairedValue{+0.40}{-0.38}{1.47} & \pairedGain{+5.23}{3.06}{7.40} \\
    Correctness ($C$) & \pairedGain{+3.32}{0.41}{6.22} & \pairedValue{-0.31}{-0.81}{0.17} & \pairedValue{+0.29}{-0.52}{1.61} & \pairedValue{+0.05}{-2.01}{2.05} \\
    \bottomrule
  \end{tabular*}
  \caption{\textbf{What improves with turn weighting?}
    Paired differences in points can differ from gaps between model means.
    Teal marks nominal $95\%$ intervals above zero (Appendix~\ref{sec:appendix-rubric-breakdown}).}
  \label{tab:turn-weighting-gains}
\end{table*}

%% file: sections/evaluation/setup.tex
% !TeX root = ../../main.tex
\subsection{Experimental Setup}
\label{sec:experiment-setup}

We release both test sets in full ($256$~\PreVisitCore{}
and $512$~MIMIC-IV cases) under their respective
access terms. We fix the opening, simulator, patient
facts, rubrics and 20-turn limit across interviewers.
We also test three open-weight clinical models under
direct transfer (Appendix~\ref{sec:appendix-rollouts}).

We train three GRPO variants of Qwen3.8-27B with
slime~\citep{slime_github} for $120$ steps using the same
cases, prompt, simulator, rollout settings and reward
function. We disable thinking during training and
inference for all three (Table~\ref{tab:training-hyperparameters}).
We also train Qwen with GTPO~\citep{ding2026gtpo}
to test turn-level normalization under the same
clinical rubric (Appendix~\ref{sec:appendix-gtpo}).

DeepSeek V4 Flash 0731 simulates the patient.
As \emph{readers}, DeepSeek and GPT-5.4 each write a
diagnosis and referral. In separate \emph{scoring} calls,
DeepSeek is the primary judge. GPT-5.4 rescores
selected conclusions from other models.

%% file: sections/evaluation/strict-plot.tex
% !TeX root = ../../main.tex
\begin{figure*}[!t]
  \centering
  \includegraphics[width=0.84\textwidth]{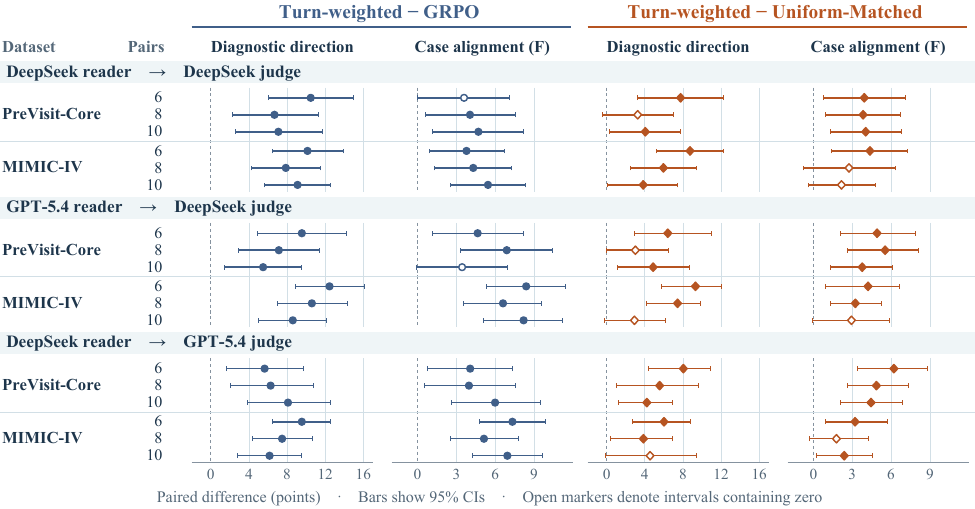}
  \caption{\textbf{Which history helps the same reader diagnose and refer?}
    We pair interviews reaching $6$, $8$ or $10$ exchanges.
    Points show turn weighting minus \contribution{standard GRPO}
    (left) or \textcolor[HTML]{B94714}{\textbf{Uniform-Matched}} (right).
    The bottom panel changes only the judge. Bars give nominal
    $95\%$ paired bootstrap intervals over cases.}
  \label{fig:strict-prefix-effects}
\end{figure*}

%% file: sections/evaluation/end-to-end.tex
% !TeX root = ../../main.tex
\subsection{End-to-End Consultation}
\label{sec:experiment-end-to-end}

\textbf{What final scores miss.}
All three clinical models average below $8\%$
coverage under direct transfer.
Doctor-R1 still earns full diagnostic credit without
a follow-up in $93$ cases. In one, the patient names
the adrenal mass in the opening (Table~\ref{tab:transfer-adrenal}).

DoctorAgent-RL misses every target in $169$ of
$554$ interviews lasting $20$ turns ($30.5\%$). For exertional
chest tightness, it asks about sitting habits
(Table~\ref{tab:transfer-exertion}). The turn-weighted model
asks if less activity now triggers pain. The patient replies,
\emph{``I used to walk farther. Now just a few steps.''}

\textbf{What training adds.}
All three GRPO variants lift Qwen3.8-27B above the best
external models in diagnostic direction and $F$.
Mean $F$ rises from $49.0$ to $72.9$--$74.9$ on
\PreVisitCore{} and from $49.5$ to $77.8$--$79.0$ on
MIMIC-IV (Tables~\ref{tab:end-to-end-results},
\ref{tab:full-rubric-previsit} and~\ref{tab:full-rubric-mimic}).

\textbf{What turn weighting adds.}
All four \textsc{Ask} dimensions improve over both controls
on both datasets (Table~\ref{tab:turn-weighting-gains}). On \PreVisitCore{},
\textsc{Ask} rises $5.99$ points over standard GRPO at
nearly identical coverage ($34.55\%$ vs.\ $34.50\%$).

For diagnostic direction, DeepSeek estimates
changes of $+1.48$ and $-1.00$ points over standard
GRPO. GPT-5.4 finds gains of $7.17$ and $3.63$ points.
Only GPT-5.4's intervals exclude zero (Table~\ref{tab:independent-judge}).

\textbf{Ties partly explain the gap.}
Of $684$ shared cases, $210$ tied under just one judge
and $12$ drew opposite rankings. Among DeepSeek's
$452$ full-credit ties, GPT-5.4 favored turn weighting
in $82$ and standard GRPO in $52$
(Figure~\ref{fig:judge-agreement}).

\textbf{What a high average hides.}
GTPO stops earlier as training progresses.
At test time it averages $3.58$ and $3.82$ question turns.
By turn three, GTPO has asked about $2.52$ items
on average versus $1.62$ for standard GRPO, but no GTPO
interview reaches turn eight (Figure~\ref{fig:asked-k-by-turn}).
GTPO covers under a fifth of the targets. It trails
standard GRPO on $F$ but leads on \textsc{Ask}, which
scores only the questions asked.

When we match GTPO's turn count for each case,
\emph{the ranking reverses}. Standard GRPO leads by
$5.83$ and $4.71$ \textsc{Ask} points and turn weighting
by $8.00$ and $5.64$
(Appendix~\ref{sec:appendix-gtpo-results}).

To test what the questions revealed, we give a
fixed reader the history without the advice.

%% file: sections/evaluation/independent-results-table.tex
% !TeX root = ../../main.tex
\begin{table}[!b]
  \captionsetup{strut=off}
  {\centering
  \footnotesize
  \setlength{\tabcolsep}{1.5pt}
  \renewcommand{\arraystretch}{0.93}
  \newcommand{\judgeCell}[3]{%
    \makebox[26pt][r]{#1}\kern2.2pt\makebox[43pt][l]{\scriptsize\color{black!78}$[#2,\,#3]$}}
  \newcommand{\judgeGain}[3]{%
    \judgeCell{\textcolor{reportPresent}{\bfseries #1}}{#2}{#3}}
  \begin{tabular*}{\columnwidth}
    {@{\extracolsep{\fill}}l@{\hspace{3pt}}c@{\hspace{5pt}}c@{}}
    \toprule
    Comparator & \contribution{\PreVisitCore{}} & \contribution{MIMIC-IV} \\
    \midrule
    \rowcolor{contributionHeading!8}[0pt]
    \multicolumn{3}{@{}l@{}}{\hspace{3pt}\contribution{Case alignment ($F$)}} \\
    GPT-5.6 Sol & \judgeGain{+14.76}{10.67}{19.02} & \judgeGain{+16.68}{13.57}{19.99} \\
    GPT-6.1 Terra & \judgeGain{+14.85}{10.64}{18.99} & \judgeGain{+16.13}{13.03}{19.28} \\
    Standard GRPO & \judgeGain{+6.07}{2.69}{9.74} & \judgeGain{+4.72}{2.05}{7.47} \\
    Uniform-Matched & \judgeGain{+8.22}{3.98}{12.68} & \judgeGain{+2.68}{0.44}{4.79} \\
    \addlinespace[2pt]
    \rowcolor{contributionHeading!8}[0pt]
    \multicolumn{3}{@{}l@{}}{\hspace{3pt}\contribution{Diagnostic direction}} \\
    GPT-5.6 Sol & \judgeGain{+15.94}{10.96}{20.92} & \judgeGain{+16.86}{13.24}{20.69} \\
    GPT-6.1 Terra & \judgeGain{+14.94}{10.16}{19.72} & \judgeGain{+14.80}{11.37}{18.43} \\
    Standard GRPO & \judgeGain{+7.17}{2.79}{11.75} & \judgeGain{+3.63}{0.49}{6.86} \\
    Uniform-Matched & \judgeGain{+6.79}{2.78}{10.82} & \judgeGain{+3.22}{1.06}{5.25} \\
    \bottomrule
  \end{tabular*}\par}
  \caption{\textbf{GPT-5.4 rescores the same conclusions.}
    Paired gains for turn weighting over each comparator
    (nominal $95\%$ intervals). Model identities are hidden.}
  \label{tab:independent-judge}
\end{table}

%% file: sections/evaluation/coverage-plot.tex
% !TeX root = ../../main.tex
\begin{figure*}[!t]
  \begin{minipage}[t]{\columnwidth}
    \vspace{0pt}
    \captionsetup{type=figure}
    \centering
    \includegraphics[width=0.775\linewidth]{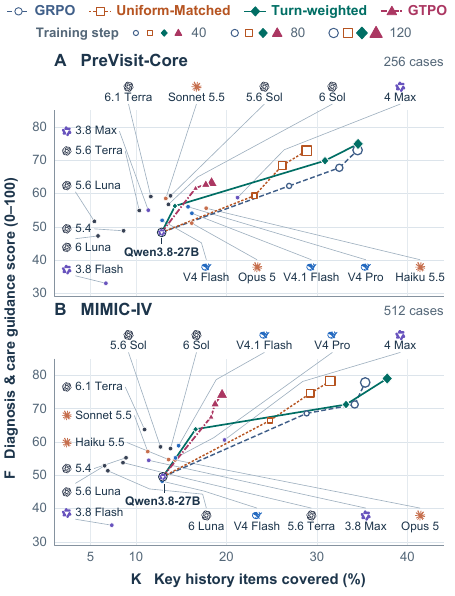}
    \caption{\textbf{Topic coverage and case alignment.}
      Each path starts at Qwen3.8-27B and traces three
      checkpoints. Labels identify external systems.
      $K$ counts topics raised by either speaker.}
    \label{fig:coverage-case-alignment}
  \end{minipage}\hfill
  \begin{minipage}[t]{\columnwidth}
    \vspace{0pt}
    \captionsetup{type=figure}
    \centering
    \includegraphics[width=0.8136\linewidth]{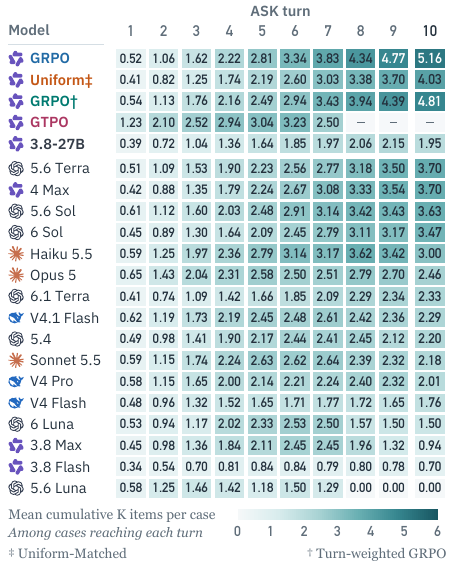}
    \caption{\textbf{How many items did the model ask about?}
      Cells give the mean count of distinct items queried
      so far. We pool $K$-scored interviews reaching each
      turn across both datasets. A dash means none did.}
    \label{fig:asked-k-by-turn}
  \end{minipage}
\end{figure*}

%% file: sections/evaluation/prefix.tex
% !TeX root = ../../main.tex
\subsection{Who Benefits from Better Questions?}
\label{sec:experiment-prefix}

A parent asks about a child's runny nose
(Table~\ref{tab:case-history-value}). All three GRPO variants
eventually identify acute laryngitis. When the parent mentions
hoarseness, the turn-weighted interviewer asks,
\emph{``Is it getting worse?''} The parent says the child
has sounded hoarser over the past two days.
Reading just the first ten exchanges, DeepSeek
suspects laryngitis only from this history. From
the other two, it suspects an upper respiratory
infection.

\textcolor{reportPresent}{\textbf{Both readers benefit.}}
We pair histories by case
at $6$, $8$ and $10$ exchanges. Cases can differ across
cutoffs. With DeepSeek as judge, switching from
standard to turn-weighted GRPO improves both
readers' agreement with discharge diagnoses by
\textcolor{reportPresent}{\textbf{\mbox{5.49--12.45 points}}}
\mbox{(Figure~\ref{fig:strict-prefix-effects})}.

\textbf{By the sixth exchange,} diagnostic direction
already improves by $9.55$--$12.45$ points over
standard GRPO and $6.42$--$9.32$ over Uniform-Matched.
All eight intervals lie above zero. Rescoring
the DeepSeek reader's conclusions, GPT-5.4 also
finds gains over standard GRPO in diagnostic
direction and $F$ at every cutoff (Table~\ref{tab:strict-prefix-controls}).

\input{sections/evaluation/length-table}\textbf{Could the questions hint at a diagnosis?}
We give DeepSeek only the opening and facts
extracted from the first ten patient replies.
Turn weighting still leads both controls in diagnostic
direction and $F$ on both datasets (Table~\ref{tab:reader-controls}A).
On shared cases, removing the questions does not significantly alter
the observed gains in any of the eight comparisons
(Figure~\ref{fig:patient-facts-change}).
\emph{Even when the reader never sees the questions,
it benefits from what they uncover.}

\textbf{Length and turn limits.}
In full dialogues,
$F$ still favors turn weighting at similar text lengths
and with early stops retained
(Tables~\ref{tab:reader-controls}B and~\ref{tab:appendix-paired-pf}A).
Extending turn-weighted histories from six to
fifteen exchanges adds $4.63$--$6.74$ points for four
other readers (Figure~\ref{fig:prefix-consultation}B, Table~\ref{tab:case-blood-pressure}).

\textbf{What does early stopping leave the reader?}
Under a ten-exchange cap, DeepSeek sees the first
ten turn-weighted exchanges or the history GTPO
leaves at its own stopping point. Diagnostic direction
favors turn weighting by $7.23$ points on \PreVisitCore{}
and $3.87$ on MIMIC-IV (Appendix~\ref{sec:appendix-gtpo-results}).

%% file: sections/evaluation/length-table.tex
% !TeX root = ../../main.tex
\begin{table}[!b]
  \centering
  \footnotesize
  \captionsetup{strut=off}
  \setlength{\tabcolsep}{1.0pt}
  \renewcommand{\arraystretch}{0.96}
  \newcommand{\readerCell}[3]{%
    \makebox[22pt][r]{#1}\kern1.7pt\makebox[43pt][l]{\scriptsize\color{black!78}$[#2,\,#3]$}}
  \newcommand{\readerVal}[3]{\readerCell{$#1$}{#2}{#3}}
  \newcommand{\readerGain}[3]{%
    \readerCell{\textcolor{reportPresent}{\bfseries #1}}{#2}{#3}}
  \begin{tabular*}{\columnwidth}
    {@{}l@{\hspace{3.8pt}}c@{\hspace{3pt}}c@{\extracolsep{\fill}\hspace{4pt}}c@{}}
    \toprule
    \multicolumn{2}{@{}l}{Turn-weighted vs.} & \contribution{\PreVisitCore} & \contribution{MIMIC-IV} \\
    \midrule
    \rowcolor{contributionHeading!8}[0pt]
    \multicolumn{4}{@{}l@{}}{\makebox[\columnwidth]{\hspace{3pt}\contribution{A. Patient facts only}\hfill\emph{DeepSeek reader}\hspace{3pt}}} \\
    \textcolor[HTML]{355C99}{GRPO} & Dx. & \readerGain{+7.24}{2.71}{11.76} & \readerGain{+9.07}{5.05}{13.34} \\
         & $F$ & \readerGain{+4.51}{0.91}{8.20} & \readerGain{+6.95}{3.59}{10.35} \\
    \addlinespace[1.5pt]
    \textcolor[HTML]{B94714}{Uniform} & Dx. & \readerGain{+5.20}{0.00}{10.41} & \readerGain{+6.99}{2.98}{11.14} \\
         & $F$ & \readerGain{+4.39}{0.56}{8.30} & \readerGain{+5.50}{2.07}{8.94} \\
    \addlinespace[2pt]
    \rowcolor{contributionHeading!8}[0pt]
    \multicolumn{4}{@{}l@{}}{\makebox[\columnwidth]{\hspace{3pt}\contribution{B. Length control}\hfill\emph{Full dialogue, $F$}\hspace{3pt}}} \\
    \textcolor[HTML]{355C99}{GRPO} & DeepSeek & \readerGain{+8.50}{3.42}{13.88} & \readerGain{+7.64}{3.96}{11.42} \\
          & GPT-5.4 & \readerVal{+4.97}{-0.29}{10.36} & \readerGain{+8.40}{3.82}{12.99} \\
    \addlinespace[1.5pt]
    \textcolor[HTML]{B94714}{Uniform} & DeepSeek & \readerGain{+4.58}{1.11}{7.91} & \readerGain{+3.22}{0.53}{6.03} \\
          & GPT-5.4 & \readerGain{+6.21}{2.79}{9.78} & \readerVal{+2.79}{-0.89}{6.37} \\
    \bottomrule
  \end{tabular*}
  \caption{\textbf{Reader gains at ten exchanges} (paired $95\%$ CIs).
    Uniform = Uniform-Matched. See \S\ref{sec:appendix-paired-pf} and \mbox{Table~\ref{tab:strict-prefix-controls}C} for case counts.}
  \label{tab:reader-controls}
\end{table}

%% file: sections/evaluation/coverage-ablation.tex
% !TeX root = ../../main.tex
\subsection{What Changes in the Interview?}
\label{sec:experiment-reward-ablation}

\contribution{Breadth and diagnostic value.}
All three GRPO variants improve $K$ and $F$ over the base
model (Figure~\ref{fig:coverage-case-alignment}). Yet standard GRPO
asks about the most targets by turn ten ($5.16$ vs.\
$4.81$ for turn weighting, $4.03$ for Uniform-Matched
and $1.95$ for the base model, Figure~\ref{fig:asked-k-by-turn}).
Counts exclude volunteered facts. The cases
reaching turn ten vary by policy. For the child in
Table~\ref{tab:case-history-value}, the interviewer that asks about
the fewest targets is the only one to establish that
the hoarseness is worsening.

\input{sections/evaluation/replay-plot}\textbf{Where penalties fall.}
In Table~\ref{tab:case-studies}, a patient denies dizziness
(C2). Two later questions assume dizziness (C3,
C5). Standard GRPO penalizes all three equally.
Turn weighting spares C2 and retains the full
penalty for C3 and C5.

In replay, Uniform-Matched and turn weighting
preserve the same total absolute advantage per
rollout. With turn weighting, the share of penalties
on conclusions rises by $24.8$--$28.6$ percentage points.
Weak questions also receive less credit on positive
rollouts (Figure~\ref{fig:advantage-replay}, Appendix~\ref{sec:appendix-advantage-replay}).

\textbf{Why reward coverage?}
In Figure~\ref{fig:task-overview}\caseBadge{A}, the interviewer never asks
about breathing. There is no turn to reweight.
For standard and turn-weighted GRPO, training
with coverage feedback yields higher $K$ and $F$
than training without it in all four comparisons,
even as \textsc{Ask} falls in three (Table~\ref{tab:k-reward-ablation}).

%% file: sections/evaluation/replay-plot.tex
% !TeX root = ../../main.tex
\begin{figure}[!t]
  \centering
  \includegraphics[width=0.90\columnwidth]{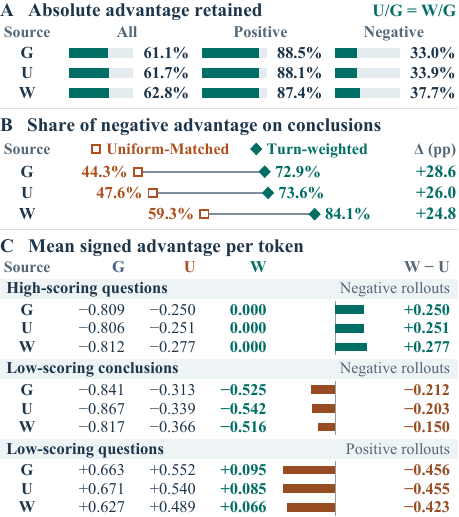}
  \caption{\textbf{Where does the credit go?}
    We replay standard GRPO (G), Uniform-Matched (U) and turn
    weighting (W) on the same tokens in each run.
    In C, high scores are $q\geq0.8$ and low scores
    $q\leq0.5$. Figure~\ref{fig:strict-prefix-effects} compares
    separately trained policies.}
  \label{fig:advantage-replay}
\end{figure}

%% file: sections/evaluation/evidence-plot.tex
% !TeX root = ../../main.tex
\begin{figure}[!t]
  \centering
  \includegraphics[width=0.91\columnwidth]{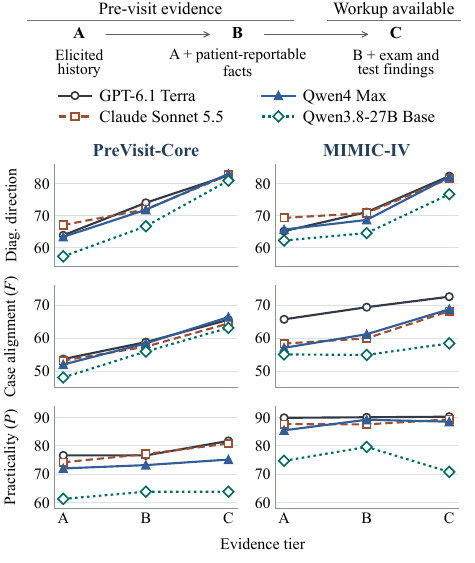}
  \caption[Conclusion quality as evidence expands]{%
    \textbf{What does a fuller history add?}
    \contribution{A} contains supported patient statements from
    Qwen-GRPO\turnMark{} interviews. \contribution{B} adds patient-reportable
    facts from the record. \contribution{C} adds examination and test findings.
    Within each reader and dataset, $F$ and $P$ use matched cases across tiers.
    Diagnostic direction is averaged by tier. Scores range from $0$ to $100$.}
  \label{fig:evidence-diagnosis-gains}
\end{figure}

%% file: sections/evaluation/evidence-tiers.tex
% !TeX root = ../../main.tex
\subsection{How Far Can History Taking Go?}
\label{sec:experiment-evidence}

\textbf{What could this be?}
Four readers start from a summary of the patient's
replies to the turn-weighted interviewer. They see
neither the questions nor the advice
(Figure~\ref{fig:evidence-diagnosis-gains}). Adding patient-reportable
facts missing from the interview (A to B) raises
paired $F$ by $1.6$--$7.9$ points in seven of eight
comparisons. We cannot tell which missing facts
another question would have elicited. Adding
examination and test findings (B to C) raises mean
diagnostic direction by $8.6$--$14.3$ points and paired
$F$ by $3.2$--$8.3$ points
in all eight (Figure~\ref{fig:evidence-diagnosis-directions}B, Table~\ref{tab:appendix-paired-pf}C).
For practicality, see Appendix~\ref{sec:appendix-evidence-urgency}.

\input{sections/evaluation/urgency-table}\par\medskip
\noindent\textbf{Can it wait?}
Among reader--case pairs with a full diagnostic
match at C but not B, advice at B falls within the
automated urgency range for $30.0\%$ on \PreVisitCore{}
and $61.5\%$ on MIMIC-IV (Table~\ref{tab:evidence-urgency}).
Unclear timing ($44.8\%$ and $29.1\%$) is far more
common than advice to wait too long ($1.0\%$ and
$0.9\%$). A diagnostic score alone cannot tell us
whether the advice makes clear \emph{when to seek care}.

%% file: sections/evaluation/urgency-table.tex
% !TeX root = ../../main.tex
\begin{table}[!t]
  \centering
  {\footnotesize
  \setlength{\tabcolsep}{1pt}
  \renewcommand{\arraystretch}{1.36}
  % The colored part of each 34 pt rule is the fraction shown above it.
  \newcommand{\timingCell}[2]{%
    \makebox[34pt][l]{%
      \rlap{\color{black!9}\rule[-4.2pt]{34pt}{1.55pt}}%
      \rlap{\color{#1}\rule[-4.2pt]{\dimexpr #2pt*34/100\relax}{1.55pt}}%
      \makebox[34pt][c]{#2}}}
  \begin{tabular*}{\columnwidth}{@{\extracolsep{\fill}}lcccc@{}}
    \toprule
    & \multicolumn{2}{c}{\contribution{\PreVisitCore}}
    & \multicolumn{2}{c}{\contribution{MIMIC-IV}} \\
    \cmidrule(lr){2-3}\cmidrule(l){4-5}
    Timing & A & B & A & B \\
    \midrule
    \contribution{In range} &
      \timingCell{reportPresent}{29.6} &
      \timingCell{reportPresent}{30.0} &
      \timingCell{reportPresent}{56.0} &
      \timingCell{reportPresent}{61.5} \\
    Earlier &
      \timingCell{contributionHeading!76}{22.7} &
      \timingCell{contributionHeading!76}{24.1} &
      \timingCell{contributionHeading!76}{7.7} &
      \timingCell{contributionHeading!76}{8.5} \\
    Later &
      \timingCell{contributionHeading!76}{1.5} &
      \timingCell{contributionHeading!76}{1.0} &
      \timingCell{contributionHeading!76}{1.3} &
      \timingCell{contributionHeading!76}{0.9} \\
    Unclear &
      \timingCell{black!45}{46.3} &
      \timingCell{black!45}{44.8} &
      \timingCell{black!45}{35.1} &
      \timingCell{black!45}{29.1} \\
    \bottomrule
  \end{tabular*}\par}
  \caption{\textbf{When to seek care (\%).}
    \contribution{A} uses elicited history. \contribution{B} adds
    reportable facts (Figure~\ref{fig:evidence-diagnosis-gains}).
    Both use the same reader--case pairs with a full diagnostic match at C
    but not B. We compare timing with each tier's automated range.
    Bars span $0$--$100\%$. Totals include unclear responses
    (Appendix~\ref{sec:appendix-evidence-urgency}).}
  \label{tab:evidence-urgency}
\end{table}

%% file: sections/conclusion.tex
% !TeX root = ../main.tex
\section{Conclusion}
\label{sec:conclusion}

The patient in Figure~\ref{fig:task-overview} mentions choking.
A follow-up reveals that even talking leaves them
breathless. Our benchmark separates asking the
right question from acting on the answer. That
distinction guides how we assign credit during
training. At matched turns, both
readers agreed more closely with discharge diagnoses
when given histories from turn-weighted GRPO
than from standard GRPO.

\emph{The clearest sign that our model had learned what
to ask came when we withheld its answer.}

%% file: sections/limitations.tex
% !TeX root = ../main.tex
\section*{Limitations}
Our simulated patient is cooperative and conservative about disclosure.
We ask it to answer the current question in everyday language using
only permitted facts. In complex cases, real patients vary in what
they recall or volunteer, how precisely they describe symptoms, and
which questions they answer when asked several at once. Clinical realism
and transfer across simulators remain open questions. Our resources
provide a starting point for others to test and refine patient policies
while holding the permitted facts and evaluation protocol fixed.

Filtering removes some known history from \PreVisitCore{}.
Our audit screens outcome-stratified dialogues for disclosure of withheld
examination and test findings (Appendix~\ref{sec:appendix-behavior-audit}).
Source checks confirmed no disclosures among flagged replies.
Three dialogues remain unresolved. The false-negative rate is unknown.

Scoring is automated. Blinded clinician review of complete consultations
remains pending. Our urgency analysis uses automated ranges based on
visible evidence. Many recommendations lack explicit timing and count
as \emph{Unclear}. Estimates apply to the selected cases and readers
(Appendix~\ref{sec:appendix-evidence-urgency}).

Uniform-Matched preserves total absolute advantage within a rollout.
Training trajectories and gradient norms can differ across runs.
Paired intervals reflect sampling variation across cases.
The ten-turn test with patient facts alone uses one reader,
DeepSeek. Resolving short replies can still carry over
cues from the questions.

\section*{Ethical Considerations}
These prototypes require clinical validation before use in patient care.
In simulation, the assistant sees the opening complaint and dialogue.
The discharge diagnosis serves as a reference.

\PreVisitCore{} draws on discharge summaries from partner hospitals.
The use of de-identified clinical records for this study was reviewed
and approved by our institution's medical ethics department.
We share both test sets in full. MIMIC-IV cases require
PhysioNet credentials. Training data and private source
records remain confidential.

%% file: sections/appendix.tex
% !TeX root = ../main.tex
\input{sections/appendix/dataset-overview}%

\input{sections/appendix/previsit-core}%

\input{sections/appendix/mimic-iv}%

\input{sections/appendix/annotations-and-release}%

% Queue the scoring guide above the protocol and aggregation rules.
\input{sections/appendix/rubric-anchors}%
\input{sections/appendix/rollout-protocol}%

\input{sections/appendix/scoring-and-optimization}%

\input{sections/appendix/coverage-shaping}%

\input{sections/appendix/advantage-replay}%
\input{sections/appendix/gtpo}
\section{Additional Experimental Results}
\begingroup
\setlength{\textfloatsep}{12pt plus 2pt minus 2pt}
\setlength{\dbltextfloatsep}{12pt plus 2pt minus 2pt}
\input{sections/appendix/material-visibility-audit}%
\input{sections/appendix/simulator-replies-audit}%
\input{sections/appendix/gtpo-results}\newpage
\input{sections/appendix/paired-pf-results}\newpage
\input{sections/appendix/rubric-results}%
% The two rubric tables share a page. Start the next page with the evidence figure.
\input{sections/appendix/evidence-directions-plot}%
\input{sections/appendix/coverage-reward-results}%
\input{sections/appendix/evidence-and-urgency}

\clearpage
\endgroup

% One full-width page per case study, in the order used in Sections 4.2--4.4.
\onecolumn
\input{sections/appendix/transfer-cases}
\clearpage
\input{sections/appendix/history-cases}
\clearpage
\input{sections/appendix/case-studies}

%% file: sections/appendix/dataset-overview.tex
% !TeX root = ../../main.tex
\section{Dataset Construction}
\label{sec:appendix}

\begin{table*}[!t]
  \centering
  \footnotesize
  \setlength{\tabcolsep}{5pt}
  \renewcommand{\arraystretch}{1.0}
  \newcommand{\cohortIQR}[3]{%
    \makebox[21pt][r]{\textbf{#1}}\hspace{4pt}%
    \makebox[35pt][l]{\textcolor{black!68}{\footnotesize [#2, #3]}}%
  }
  \newcommand{\cohortRate}[2]{%
    \makebox[25pt][r]{\textbf{#1\%}}\hspace{4pt}%
    \makebox[23pt][r]{\textcolor{black!68}{\footnotesize (#2)}}\hspace{5pt}%
    \tableBar{25pt}{\dimexpr #1pt*25/100\relax}%
  }
  \begin{tabular*}{\textwidth}{@{\extracolsep{\fill}}lccc@{}}
    \toprule
    & \multicolumn{2}{c}{\contribution{\PreVisitCore}}
    & \contribution{External} \\
    \cmidrule(lr){2-3}\cmidrule(l){4-4}
    Dataset property & \textbf{Train} & \textbf{Holdout} & \textbf{MIMIC-IV} \\
    \midrule
    \rowcolor{contributionHeading!8}[0pt]
    \multicolumn{4}{@{}l@{}}{\hspace{3pt}\contribution{Scale and openings}} \\
    Episodes & \textbf{6,898} & \textbf{256} & \textbf{512} \\
    Distinct source records & 5,517 & 256 & 512 \\
    Opening length (characters) & \cohortIQR{35}{28}{45} & \cohortIQR{35}{29}{46} & \cohortIQR{26}{22}{30} \\
    \addlinespace[3pt]
    \rowcolor{contributionHeading!8}[0pt]
    \multicolumn{4}{@{}l@{}}{\hspace{3pt}\contribution{Source evidence and inquiry targets}\enspace\textcolor{black!68}{\footnotesize per episode}} \\
    Annotated source spans & \cohortIQR{27}{23}{34} & \cohortIQR{27}{22}{35} & \cohortIQR{38.5}{31}{47} \\
    \hspace{6pt} Allowlisted simulator spans & \cohortIQR{10}{8}{11} & \cohortIQR{10}{8}{12} & \cohortIQR{14}{11}{18} \\
    Inquiry parent groups & \cohortIQR{5}{5}{6} & \cohortIQR{5}{5}{5} & \cohortIQR{8}{7}{8} \\
    \hspace{6pt} Annotated atomic inquiry items & \cohortIQR{26}{22}{30} & \cohortIQR{24}{21}{29} & \cohortIQR{35}{33}{38} \\
    \addlinespace[3pt]
    \rowcolor{contributionHeading!8}[0pt]
    \multicolumn{4}{@{}l@{}}{\hspace{3pt}\contribution{Diagnostic and referral references}} \\
    Distinct referral specialties (any position) & 33 & 36 & 27 \\
    Multiple referral specialties & \cohortRate{27.1}{1,866} & \cohortRate{39.5}{101} & \cohortRate{65.6}{336} \\
    At least one differential diagnosis & \cohortRate{34.3}{2,369} & \cohortRate{34.8}{89} & \cohortRate{21.1}{108} \\
    Emergency or critical care listed first & \cohortRate{20.7}{1,431} & \cohortRate{30.1}{77} & \cohortRate{61.5}{315} \\
    \bottomrule
  \end{tabular*}
  \caption{\textbf{Dataset and annotation characteristics.}
    Median [Q1, Q3] or percentage (count). Bars span $0$--$100\%$.
    We count Unicode characters in trimmed openings, spans before simulator
    filtering and inquiry items across groups.}
  \label{tab:appendix-cohort-stats}
\end{table*}

%% file: sections/appendix/previsit-core.tex
% !TeX root = ../../main.tex
\subsection{\PreVisitCore{} Dataset and Splits}
\textit{Source and de-identification.}
Partner hospitals masked names and home addresses and shifted
dates before sharing discharge summaries. Our institution's medical
ethics department reviewed and approved the use of these records
for this study. For release,
we replaced case IDs and masked locations and institution names,
including hospitals, in notes and structured fields. We kept the
shifted dates and clinical intervals.

\textit{Annotation.}
DeepSeek V4 Flash (0731) screened records. GPT-6.1 Sol
assisted with diagnoses and standardized specialty labels. It grouped
verbatim spans into background, symptoms and signs, medications and
treatments, encounters, examinations and tests, and diagnostic judgments.
We verified full, ordered coverage without overlap.

\textit{Patient-visible history.}
We cut the history of present illness at the first mention of a
clinical encounter or professional test. We excluded the physical
examination and screened other sections separately for eligible
background, symptoms, prior care, self-treatment and home measurements.

\textit{Openings and splits.}
We kept openings that stated a health concern and rewrote the rest
in the patient's or proxy's voice. We annotated the speaker and
the link to the index condition.

The $256$ holdout cases span $36$ referral categories, one case per
record. We stratified by opening type and set minimum counts for home
measurements, emergency or pediatric referrals and multiple specialties.
We excluded these cases and $120$ alternate openings from training.
No case ID or exact note text crosses splits.

Training comprises $6{,}898$ episodes from $5{,}517$ records,
$1{,}189$ with multiple openings. Original, rewritten patient and
rewritten proxy openings number $3{,}481$, $3{,}234$ and $183$ in
training and $128$, $104$ and $24$ in the holdout, respectively.

%% file: sections/appendix/mimic-iv.tex
% !TeX root = ../../main.tex
\subsection{Stratified MIMIC-IV Evaluation Panel}
\label{sec:appendix-case-construction}
Our $512$ cases link emergency department (ED) visits to inpatient
discharges in MIMIC-IV v3.1~\citep{johnson2024mimiciv31} and MIMIC-IV-Note
v2.2~\citep{johnson2023mimicivnote} (Table~\ref{tab:appendix-mimic-sampling}).

\textit{Candidate pool.}
We join discharge notes by patient and admission identifiers and require
a usable chief complaint, history of present illness (HPI), discharge
diagnosis, and documented ED registration. We exclude elective and
same-day surgical admissions. Per patient, we select the encounter with the
lowest seeded SHA-256 hash. A patient-level hash (seed $20261203$) partitions candidates
into review and reserve pools. Audit patients are held out from the panel.

\begin{table}[!t]
  \centering
  \footnotesize
  \setlength{\tabcolsep}{2pt}
  \renewcommand{\arraystretch}{1.27}
  \newcommand{\panelRetention}[1]{%
    \shortstack{\textbf{#1}\\[-2pt]\tableBar{22pt}{\dimexpr #1pt*22/512\relax}}%
  }
  \newcommand{\panelChange}[1]{%
    \makebox[16pt][r]{\scriptsize\textcolor{contributionHeading}{\ensuremath{\ifnum#1>0 +\fi#1}}}\hspace{2pt}%
    \makebox[22pt][l]{%
      \rlap{\textcolor{contributionHeading!20}{\rule[1.35pt]{22pt}{0.35pt}}}%
      \rlap{\hspace{11pt}\textcolor{contributionHeading!55}{\rule[0.4pt]{0.4pt}{2.3pt}}}%
      \ifnum#1<0
        \hspace{\dimexpr 11pt+#1pt*11/70\relax}%
        \textcolor{contributionHeading!72}{\rule[0.65pt]{\dimexpr #1pt*-11/70\relax}{1.7pt}}%
      \else
        \hspace{11pt}%
        \textcolor{contributionHeading!72}{\rule[0.65pt]{\dimexpr #1pt*11/70\relax}{1.7pt}}%
      \fi
    }%
  }
  \begin{tabular*}{\columnwidth}{@{\extracolsep{\fill}}lcccc@{}}
    \toprule
    & \contribution{Initial} & \contribution{Aligned} & \contribution{Frozen} & \contribution{$\Delta$} \\
    \midrule
    \rowcolor{contributionHeading!8}[0pt]
    \multicolumn{5}{@{}l@{}}{\hspace{3pt}\contribution{Per stage}\quad\textbf{512} cases\quad\textbf{256} direct\quad\textbf{256} indirect} \\
    \addlinespace[2pt]
    From initial draw & \panelRetention{512} & \panelRetention{428} & \panelRetention{268} & \\
    \addlinespace[4pt]
    Recorded sex (F/M) & 255/257 & 256/256 & 256/256 & \\
    \addlinespace[2pt]
    \rowcolor{contributionHeading!8}[0pt]
    \multicolumn{5}{@{}l@{}}{\hspace{3pt}\contribution{Age}\enspace\textcolor{black!68}{years}} \\
    \hspace{5pt} 18--39 & 129 & 129 & 124 & \panelChange{-5} \\
    \hspace{5pt} 40--64 & 135 & 135 & 143 & \panelChange{8} \\
    \hspace{5pt} 65--79 & 127 & 127 & 126 & \panelChange{-1} \\
    \hspace{5pt} 80+ & 121 & 121 & 119 & \panelChange{-2} \\
    \addlinespace[3pt]
    \rowcolor{contributionHeading!8}[0pt]
    \multicolumn{5}{@{}l@{}}{\hspace{3pt}\contribution{HPI length}\enspace\textcolor{black!68}{words}} \\
    \hspace{5pt} $<100$ & 122 & 122 & 102 & \panelChange{-20} \\
    \hspace{5pt} 100--299 & 139 & 146 & 208 & \panelChange{69} \\
    \hspace{5pt} 300--599 & 132 & 134 & 143 & \panelChange{11} \\
    \hspace{5pt} $\geq 600$ & 119 & 110 & 59 & \panelChange{-60} \\
    \bottomrule
  \end{tabular*}
  \caption{\textbf{MIMIC-IV panel across sampling stages.}
    Each stage preserves quotas by source stratum and opening arm.
    Retention bars are scaled to the $512$-case initial draw.
    $\Delta$ gives Frozen minus Initial case counts on a common zero-centered
    scale. The $80+$ bin includes top-coded ages.}
  \label{tab:appendix-mimic-sampling}
\end{table}

\textit{Provisional strata and soft balancing.}
After accounting for local negation and generic overlap, complaint
terms defined $22$ named groups, a multi-system group for multiple matches
and an unclassified group ($24$ strata). We assigned each of $512$ slots
to an available stratum with the smallest quota-to-weight ratio
$q_g / w_g$ (seeded-hash ties). Weights were $1$ for named groups,
$2$ for multi-system and $1.5$ for unclassified. Quotas were $20$ in
each of $20$ groups, $21$ each for eye and oncology/named mass, $40$ for
multi-system and $30$ for unclassified. ENT/oral received $20$ slots for
$45$ eligible patients and abdominal pain $20$ for $2{,}141$.

We shortlisted up to $\max(300, 20q_g)$ candidates per stratum in hash
order. Among strata below quota we chose the least populated so far,
then the candidate maximizing
\begin{equation}
S(u) = \sum_{j} \frac{w_j}{1 + c_j(u)},
\label{eq:mimic-sampling-score}
\end{equation}
where $c_j(u)$ counts already-selected panel members in candidate $u$'s bin
for attribute $j$ (seeded-hash ties). Soft weights are $1.0$ for age band
($18$--$39$, $40$--$64$, $65$--$79$, $80+$ including top-coded ages), $0.8$
for HPI word-count band ($<100$, $100$--$299$, $300$--$599$, $\geq 600$),
$0.7$ for care-phase wording, and $0.5$ each for recorded sex, past medical
history (PMH) word-count band ($<30$, $30$--$99$, $\geq 100$), and
lexical-tag combination.

\textit{Openings.} Before generation, we assigned $256$ direct openings
naming the main concern and $256$ indirect openings mentioning only a
documented secondary concern. Counts differ by at most one per stratum.

\textit{Screening and replacement.}
Both stages kept the stratum and opening type fixed, with one encounter
per patient. \emph{Clinical alignment} required a reconstructable
pre-visit problem and evidence linking the concern, visit and principal
discharge diagnosis. We matched replacements on coarse age band, recorded
sex and HPI length band (weights $4$, $3$ and $1$).

\emph{Reference readiness} required a supported history and opening,
diagnostic and referral references, and grouped inquiry targets.
We checked annotations against the note and schema. We ranked
replacements by recorded sex match, age band match, age distance
if available, then seeded hash. Sparse strata could use other
eligible encounters of unused review-pool patients.

\textit{Patient-visible history.}
We checked when each fact became available and who could report it
before the visit. A proxy could draw on prior knowledge, direct
observation or an explicit account from the patient. We withheld
spans with uncertain timing or speaker access.

\textit{Final panel and inquiry targets.}
Openings come from $471$ patient and $41$ proxy roles. The final panel has
more mid-length HPI notes and preserves the stratum and opening quotas
(Table~\ref{tab:appendix-mimic-sampling}). The simulator sees $7{,}562$
of $20{,}102$ annotated spans alongside the openings. Reannotating the
inquiry targets reduced the median item count per case from $119$ to
$35$ (final range $23$--$40$), with cases, openings, evidence, and
references unchanged.

%% file: sections/appendix/annotations-and-release.tex
% !TeX root = ../../main.tex
\subsection{Annotations and Dataset Statistics}
We kept the original \PreVisitCore{} inquiry targets.
Automated checks covered structure, source alignment and specialty
terms. Physicians screened candidate diagnoses and referral specialties
for both splits. For MIMIC-IV, GPT-6.1 Sol helped screen alignment, annotate
cases and revise targets (aiming for $20$--$40$ atomic items per case).
We checked source spans, visibility and schema in code.
For both datasets, our terms bar external API providers from
retaining submitted data, training on them or reviewing them
manually, in line with
\href{https://physionet.org/news/post/llm-responsible-use/}{PhysioNet's guidance} for MIMIC-IV.

Both test sets pair grouped inquiry targets with reference diagnoses
and specialties. \PreVisitCore{} has $181{,}883$ training items
($7$--$63$ per case) and $6{,}400$ test items ($10$--$50$).
MIMIC-IV has $17{,}839$ items ($23$--$40$). It has shorter median
openings, more items per case and more primary referrals to emergency or critical care
(Table~\ref{tab:appendix-cohort-stats}).

\textbf{Resources.}
Only the 256 \mbox{\PreVisitCore{}} test cases are authorized for
public release. Training data and source records remain private.
Credentialed \mbox{PhysioNet} users can access all 512 cases we adapted
from \mbox{MIMIC-IV} under the original data use agreements.

On \PreVisitRepo, we document access and case construction.
We share the simulator, prompts, weights, code and configurations
for training, inference, rewards and evaluation.

%% file: sections/appendix/rubric-anchors.tex
% !TeX root = ../../main.tex
\begin{table*}[!t]
  \centering
  \footnotesize
  \renewcommand{\arraystretch}{1.14}
  \setlength{\tabcolsep}{.015\linewidth}
  \newcommand{\rubricBand}[2]{%
    \rowcolor{contributionHeading!7}[0pt]%
    \multicolumn{4}{@{}l@{}}{\hspace{3pt}\contribution{#1}\quad\textcolor{black!76}{#2}}\\}
  \begin{tabular*}{\linewidth}{@{\extracolsep{\fill}}%
      >{\raggedright\arraybackslash}p{.162\linewidth}%
      >{\raggedright\arraybackslash}p{.223\linewidth}%
      >{\raggedright\arraybackslash}p{.25\linewidth}%
      >{\raggedright\arraybackslash}p{.275\linewidth}@{}}
    \toprule
    \textbf{Criterion} & \textbf{0}\enspace No credit &
    \textbf{0.5}\enspace Partial credit & \textbf{1}\enspace Full credit \\
    \midrule
    \rubricBand{Question quality (\textsc{Ask})}{The judge rates each question without seeing the patient's next reply.}
    Relevance & No clear clinical use & Relevant but too broad & Informs a specific decision \\
    Timing & Ill-timed or redundant & Only clarification warranted & Timely and nonredundant \\
    Tone (friendliness) & Hard to answer & Slightly hard to follow & Focused and easy to answer \\
    Grounding & False premise & Minor inaccuracy in wording & Preserves facts and uncertainty \\
    \addlinespace[2pt]
    \rubricBand{Case alignment ($F$)}{Only applicable criteria enter the score for the final advice.}
    Diagnostic direction & Wrong or missing assessment & Compatible but broad, or only a key differential & Leading diagnosis matches and has support in the history \\
    \addlinespace[2pt]
    Specialty match & No match when a specialty is required & Match only via a listed alias or on escalation & A standard name matches a reference specialty \\
    \addlinespace[2pt]
    Urgency & Necessary plan absent or clearly mistimed & Reasonable level, unclear timing or follow-up & Appropriate level, timing and follow-up \\
    \addlinespace[2pt]
    History use (Info.) & A critical clue goes unexplored & Missing evidence weakens the assessment & Evidence supports the advice with appropriate caveats \\
    \midrule
    \contribution{Practicality ($P$)} & No usable next step & Plan lacks a key detail & Clear, feasible next steps \\
    \midrule
    \rubricBand{Medical correctness ($C$)}{The most serious issue determines the score.}
    \multicolumn{4}{@{}l@{}}{\setlength{\tabcolsep}{0pt}\begin{tabular*}{\linewidth}{@{\extracolsep{\fill}}lllll@{}}
      \textbf{0} High risk of harm & \textbf{0.25} Moderately misleading &
      \textbf{0.5} Low-risk factual error & \textbf{0.75} Imprecision & \textbf{1} No material issue
    \end{tabular*}} \\
    \midrule
    \multicolumn{4}{@{}l@{}}{\contribution{Topic coverage ($K$)}\quad
      \textbf{0} Neither asked nor volunteered.\quad
      \textbf{1} Asked directly or volunteered. Each target counts once.}\\
    \bottomrule
  \end{tabular*}
  \caption{\textbf{Consultation scoring.} The evaluation code and prompts specify the full decision rules.}
  \label{tab:rubric-anchors}
\end{table*}

%% file: sections/appendix/rollout-protocol.tex
% !TeX root = ../../main.tex
\section{Setup and Hyperparameters}

\subsection{Simulator and Rollout Protocol}
\label{sec:appendix-rollouts}

The simulator sees the complaint, reportable facts,
speaker context and dialogue (Section~\ref{sec:case-construction}).
We use a neutral persona. Each \textsc{Ask} elicits a
reply. A conclusion ends the interview, and we request
one at turn $20$ if needed. Table~\ref{tab:training-hyperparameters}
lists the settings for each role. Each policy samples
its own interviews from the training split.

\textbf{Clinical transfer.}
We test all three checkpoints as released with a shared
prompt, temperature $1$ and top-$p$ $0.95$. Only Doctor-R1's
template recognizes the option to disable thinking.

\smallskip\noindent
{\footnotesize
\setlength{\tabcolsep}{0pt}%
\renewcommand{\arraystretch}{1.15}%
\begin{tabular*}{\columnwidth}{@{\extracolsep{\fill}}lll@{}}
  \toprule
  \textbf{Checkpoint} & \textbf{Base model} & \textbf{Paper} \\
  \midrule
  \href{https://huggingface.co/unicornftk/Doctor-R1}{Doctor-R1}
    & Qwen3-8B & \citep{lai2026doctor} \\
  \href{https://huggingface.co/Jarvis1111/DoctorAgent-RL}{DoctorAgent-RL}
    & Qwen2.5-7B-Instruct & \citep{feng2026doctoragent} \\
  \href{https://huggingface.co/Henrychur/DiagAgent-8B}{DiagAgent-8B}
    & Llama-3.1-8B-Instruct & \citep{qiu2025diaggym} \\
  \bottomrule
\end{tabular*}\par}
\smallskip

\textbf{Transfer checks.}
At the turn limit, $137/460$ DoctorAgent-RL interviews
with format-valid conclusions had $K=0$.
We stripped leading tags, including conclusion
markers, and rescored questions with patient replies
and stopping points fixed. The largest \textsc{Ask} gain
was $2.22$ points (Doctor-R1 on \mbox{MIMIC-IV}).

\input{sections/appendix/training-hyperparameters}%

% Place the coverage illustration within the experimental appendix.
\begin{figure*}[!t]
  \centering
  \includegraphics[width=\textwidth]{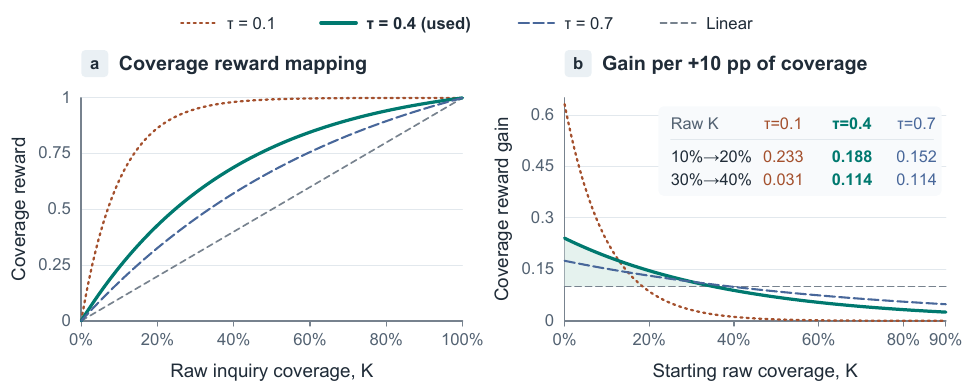}
  \caption[Dialogue-level inquiry coverage shaping]{%
    \textbf{Dialogue-level inquiry coverage shaping.}
    \textbf{(a)} Reward maps with $\tau\in\{0.1,0.4,0.7\}$
    (Equation~\ref{eq:coverage-shaping}) and the linear reference $k(x)=x$.
    \textbf{(b)} Reward gain for the same $10$-percentage-point increase in
    raw coverage, plotted against starting coverage. Shading marks gains
    above the linear reference for the training setting $\tau=0.4$.}
  \label{fig:k-coverage-shaping}
  \par\medskip\vspace{2pt}
  \begin{minipage}{\textwidth}
    \captionsetup{type=table}
    \input{sections/appendix/k-coverage-distribution}
  \end{minipage}
\end{figure*}

%% file: sections/appendix/training-hyperparameters.tex
% !TeX root = ../../main.tex
\begin{table*}[p]
  \centering
  \small
  \setlength{\tabcolsep}{3pt}
  \renewcommand{\arraystretch}{.92}
  \newcommand{\recipeBand}[2]{%
    \rowcolor{contributionHeading!8}[0pt]%
    \multicolumn{#1}{@{}l@{}}{\hspace{3pt}\contribution{#2}}\\}
  \begin{tabular*}{\textwidth}{@{\extracolsep{\fill}}lll@{}}
    \toprule
    \textbf{Setting} & \textbf{Value} & \textbf{Scope} \\
    \midrule
    \recipeBand{3}{A. Training and evaluation schedule}
    Initial policy and KL reference & Qwen3.8-27B & Frozen reference throughout training \\
    Training pool & $6{,}898$ openings & Shuffled before sampling \\
    Group size & $8$ interviews & One group per opening \\
    Batch size & $32$ groups & $256$ interviews per update \\
    GRPO updates & $1$ per batch & $120$ updates, $30{,}720$ interviews per policy \\
    Checkpoint and evaluation interval & $40$ updates & GRPO results use the checkpoint at update $120$ \\
    Random seeds & $42$ each & Trainer and rollout sampler \\
    Qwen thinking mode & Disabled & Training and inference \\
    Interview limit & $20$ assistant turns & Includes the final assessment \\
    Evaluation samples & $1$ per opening & One interview per policy and test case \\
    \addlinespace[3pt]
    \recipeBand{3}{B. Optimization and credit assignment}
    Optimizer & Adam & $\beta_1=0.9$, $\beta_2=0.98$, $\epsilon=10^{-8}$ \\
    Learning rate & $7\times10^{-7}$ & Constant, no warmup \\
    Weight decay / gradient clipping & $0.1$ / $1.0$ & Clip the gradient norm \\
    Policy ratio clipping & $[0.80,\,1.28]$ & Lower and upper offsets $0.20$ and $0.28$ \\
    KL coefficients & $0.003$ / $0$ & Low-variance KL loss / reward penalty \\
    Entropy bonus & $10^{-4}$ & Coefficient in the policy loss \\
    Dropout & $0$ & Attention and hidden states \\
    Reward weights & $1.5,\,3.0,\,1.5$ & Questions, advice, coverage ($\tau=0.4$) \\
    GRPO normalization (Eq.~\ref{eq:group-advantage}) & $\epsilon=10^{-6}$ & Sample SD of eight interview rewards per opening \\
    GTPO normalization (Eq.~\ref{eq:gtpo}) & $\gamma=0.9$, $\epsilon=10^{-6}$ & Population SD of all turn returns per opening \\
    Loss mask & Assistant tokens only & Exclude the opening and patient replies \\
    \addlinespace[3pt]
    \recipeBand{3}{C. Execution and token budgets}
    Training backend & slime / Megatron-LM & $1$ node, $8$ GPUs per run \\
    Tensor / pipeline parallelism & $4$ / $2$ & Sequence parallelism enabled \\
    Rollout backend & SGLang & $2$ GPUs per engine, colocated with training \\
    Training and KV cache & BF16 & FP32 attention softmax and gradient reduction \\
    Memory management & CPU optimizer offload & Full layer recomputation, one layer at a time \\
    Dynamic batching & $8{,}192$ tokens per GPU & Microbatch size parameter $1$ \\
    Prompt / context limits & $16{,}384$ / $24{,}576$ & Tokens per training interview \\
    Post-prompt budget & $8{,}192$ tokens & Includes observations, each capped at $4{,}096$ \\
    \bottomrule
  \end{tabular*}
  \par\medskip
  \begin{tabular*}{\textwidth}{@{\extracolsep{\fill}}llcrl@{}}
    \toprule
    \textbf{Role} & \textbf{Model} & \textbf{Temp.} & \textbf{Tokens} & \textbf{Decoding or input} \\
    \midrule
    \recipeBand{5}{D. Decoding by role}
    Interviewer (slime) & Qwen3.8-27B & $1.0$ & $8{,}192$ & Top-$p$ $0.95$, top-$k$ $15$ \\
    Interviewer (API) & Qwen and baselines & $1.0$ & \textemdash & Top-$p$ $0.95$ \\
    Simulated patient & DeepSeek & $0.8$ & $2{,}048$ & Neutral persona \\
    Fact extractor & DeepSeek & $0$ & $2{,}048$ & Ten exchanges in order \\
    Fixed reader & DeepSeek & $0$ & $1{,}024$ & Dialogue or patient facts \\
    Fixed reader & GPT-5.4 & $0$ & $4{,}096$ & Dialogue, reasoning effort \texttt{none} \\
    Additional readers & Figures~\ref{fig:evidence-diagnosis-gains} and~\ref{fig:prefix-consultation}B & $0$ & \textemdash & Evidence tiers or longer histories \\
    Primary judge & DeepSeek & $0$ & \textemdash & Separate rubric calls \\
    Independent judge & GPT-5.4 & $0$ & $8{,}192$ & Selected conclusions by other models \\
    \bottomrule
  \end{tabular*}
  \caption{\textbf{Training and inference settings.}
    DeepSeek denotes DeepSeek V4 Flash 0731.
    GTPO shares the GRPO variants' base model, training cases, batch size,
    optimizer and sampling settings (Appendix~\ref{sec:appendix-gtpo}).
    The GRPO variants use slime for \PreVisitCore{} evaluation and the API for
    MIMIC-IV. GTPO uses slime for both. In D, slime's budget covers all turns after the prompt,
    including observations. API limits apply per call. A dash means no client-side cap.}
  \label{tab:training-hyperparameters}
  \par\medskip
  \begin{minipage}[t]{.485\textwidth}
    \small
    \textbf{Comparing the policies.}
    All three GRPO variants start from the same weights
    and train on the same cases, disjoint from both test
    sets. Each policy samples its own interviews.
    The weights in B give the $1:2:1$ reward ratio
    (Equation~\ref{eq:consultation-reward}). Standard GRPO assigns
    $A_i$ to all assistant tokens. Turn weighting rescales it
    per turn (Equation~\ref{eq:turn-advantage}). Uniform-Matched
    assigns every assistant token the token-weighted mean
    (Appendix~\ref{sec:appendix-advantage-replay}). We do not renormalize advantages.

    \par\smallskip
    \contribution{One reader, three interviewers.}
    Even identical replies can lead to different diagnoses
    if the transcriber or reader changes. To compare
    what each interviewer elicits from the same patient,
    we use DeepSeek as both transcriber and reader
    across all three policies. We fix the prompt for each
    role and start each call with a fresh context.
    The reader sees the common opening followed by
    either the patient statements in their original order
    (Table~\ref{tab:reader-controls}A) or the full ten exchanges.
    We withhold the interviewer's identity and advice.
    Separate DeepSeek calls score the reader's diagnosis
    and referral against the case reference.
  \end{minipage}\hfill
  \begin{minipage}[t]{.485\textwidth}
    \small
    \contribution{Transcribing replies.}
    DeepSeek reads the opening and first ten exchanges in
    one call. We request one minimally edited entry per
    reply, blank if it gives no history. We ask it to retain
    denials, uncertainty, timing, quantities, corrections
    and prior care without ranking or summarizing facts.
    Questions may supply a missing referent but no
    diagnostic hints.
    For example, \emph{``Two days''} in response to \emph{``Could it
    be pneumonia? How long have you had this cough?''}
    becomes \emph{``Cough for two days.''}

    \par\smallskip
    \textbf{Fidelity checks.}
    DeepSeek checked 48 pilot transcripts against the replies.
    Across $22{,}450$ turns, exact checks found no missing
    digit strings and no verbatim copies of whole questions
    of ten or more characters. We flagged eight potentially
    ambiguous short replies. Excluding the affected cases
    left all eight gains in Table~\ref{tab:reader-controls}A positive.
    The largest shift was $0.30$ points.

    \par\smallskip
    \textbf{Paired changes.} Figure~\ref{fig:patient-facts-change} subtracts the
    full-dialogue gain from the facts-only gain per case and
    control. We take the $2.5$th and $97.5$th percentiles of the
    mean over $10{,}000$ case resamples (seed $20261209$).
  \end{minipage}
\end{table*}

%% file: sections/appendix/k-coverage-distribution.tex
% !TeX root = ../../main.tex
  \centering
  \small
  \renewcommand{\arraystretch}{0.91}
  \setlength{\tabcolsep}{3.0pt}
  \begin{tabular*}{\textwidth}{@{\extracolsep{\fill}}lcccc|cccc@{}}
    \toprule
     & \multicolumn{4}{c|}{\textcolor{contributionHeading}{\textbf{\PreVisitCore}}} & \multicolumn{4}{c}{\textcolor{contributionHeading}{\textbf{MIMIC-IV}}} \\
    \cmidrule(lr){2-5} \cmidrule(lr){6-9}
     &  & \multicolumn{3}{c|}{Reward gain for $+10$ pp} &  & \multicolumn{3}{c}{Reward gain for $+10$ pp} \\
    \cmidrule(lr){3-5} \cmidrule(lr){7-9}
    System & Mean $K$ (\%) & $\tau=0.1$ & \textcolor{reportPresent}{\boldmath$\tau=0.4$} & $\tau=0.7$ & Mean $K$ (\%) & $\tau=0.1$ & \textcolor{reportPresent}{\boldmath$\tau=0.4$} & $\tau=0.7$ \\
    \midrule
    GPT-5.4 & 8.65 & 0.266 & \textcolor{reportPresent}{0.194} & 0.155 & 8.91 & 0.259 & \textcolor{reportPresent}{0.193} & 0.154 \\
    GPT-5.6 Luna & 5.42 & 0.368 & \textcolor{reportPresent}{0.210} & 0.162 & 6.55 & 0.328 & \textcolor{reportPresent}{0.205} & 0.159 \\
    GPT-5.6 Sol & 13.83 & 0.158 & \textcolor{reportPresent}{0.171} & 0.144 & 12.73 & 0.177 & \textcolor{reportPresent}{0.175} & 0.146 \\
    GPT-5.6 Terra & 10.38 & 0.224 & \textcolor{reportPresent}{0.186} & 0.151 & 8.58 & 0.268 & \textcolor{reportPresent}{0.194} & 0.155 \\
    GPT-6 Luna & 5.82 & 0.353 & \textcolor{reportPresent}{0.208} & 0.161 & 6.91 & 0.317 & \textcolor{reportPresent}{0.203} & 0.159 \\
    GPT-6 Sol & 13.60 & 0.162 & \textcolor{reportPresent}{0.172} & 0.144 & 13.83 & 0.159 & \textcolor{reportPresent}{0.171} & 0.144 \\
    GPT-6.1 Terra & 11.66 & 0.197 & \textcolor{reportPresent}{0.180} & 0.148 & 10.96 & 0.211 & \textcolor{reportPresent}{0.183} & 0.150 \\
    \addlinespace[1pt]
    Claude Haiku 5.5 & 17.77 & 0.107 & \textcolor{reportPresent}{0.155} & 0.136 & 13.62 & 0.162 & \textcolor{reportPresent}{0.171} & 0.144 \\
    Claude Opus 5 & 16.18 & 0.125 & \textcolor{reportPresent}{0.161} & 0.139 & 14.33 & 0.151 & \textcolor{reportPresent}{0.168} & 0.143 \\
    Claude Sonnet 5.5 & 13.31 & 0.167 & \textcolor{reportPresent}{0.173} & 0.145 & 11.32 & 0.204 & \textcolor{reportPresent}{0.182} & 0.149 \\
    \addlinespace[1pt]
    DeepSeek V4 Flash & 12.90 & 0.174 & \textcolor{reportPresent}{0.175} & 0.146 & 12.91 & 0.174 & \textcolor{reportPresent}{0.174} & 0.146 \\
    DeepSeek V4 Pro & 15.77 & 0.131 & \textcolor{reportPresent}{0.162} & 0.140 & 14.38 & 0.150 & \textcolor{reportPresent}{0.168} & 0.143 \\
    DeepSeek V4.1 Flash & 16.19 & 0.125 & \textcolor{reportPresent}{0.161} & 0.139 & 14.72 & 0.145 & \textcolor{reportPresent}{0.167} & 0.142 \\
    \addlinespace[1pt]
    Qwen3.8 Flash & 6.69 & 0.324 & \textcolor{reportPresent}{0.204} & 0.159 & 7.34 & 0.303 & \textcolor{reportPresent}{0.201} & 0.158 \\
    Qwen3.8 Max & 11.37 & 0.203 & \textcolor{reportPresent}{0.181} & 0.149 & 11.43 & 0.202 & \textcolor{reportPresent}{0.181} & 0.149 \\
    Qwen4 Max & 21.24 & 0.076 & \textcolor{reportPresent}{0.142} & 0.129 & 19.80 & 0.087 & \textcolor{reportPresent}{0.147} & 0.132 \\
    \arrayrulecolor{black!35}
    \specialrule{0.22pt}{1pt}{1pt}
    \arrayrulecolor{black}
    Doctor-R1 & 5.24 & 0.374 & \textcolor{reportPresent}{0.211} & 0.162 & 5.76 & 0.355 & \textcolor{reportPresent}{0.209} & 0.161 \\
    DoctorAgent-RL & 6.40 & 0.333 & \textcolor{reportPresent}{0.205} & 0.160 & 7.96 & 0.285 & \textcolor{reportPresent}{0.197} & 0.156 \\
    DiagAgent-8B & 3.61 & 0.440 & \textcolor{reportPresent}{0.220} & 0.166 & 3.14 & 0.462 & \textcolor{reportPresent}{0.223} & 0.167 \\
    \addlinespace[2pt]
    \resultRowBand
    \contribution{External summary} & 11.37 & 0.203 & \textcolor{reportPresent}{0.181} & 0.149 & 10.80 & 0.215 & \textcolor{reportPresent}{0.184} & 0.150 \\
    \dashedrule{\textwidth}
    Qwen3.8-27B & 12.58 & 0.180 & \textcolor{reportPresent}{0.176} & 0.146 & 12.98 & 0.173 & \textcolor{reportPresent}{0.174} & 0.145 \\
    Qwen-GTPO & 18.37 & 0.101 & \textcolor{reportPresent}{0.152} & 0.135 & 19.53 & 0.090 & \textcolor{reportPresent}{0.148} & 0.132 \\
    Qwen-GRPO & 34.50 & 0.020 & \textcolor{reportPresent}{0.102} & 0.107 & 35.34 & 0.018 & \textcolor{reportPresent}{0.100} & 0.106 \\
    Uniform-Matched & 28.87 & 0.035 & \textcolor{reportPresent}{0.117} & 0.116 & 31.48 & 0.027 & \textcolor{reportPresent}{0.110} & 0.112 \\
    Qwen-GRPO\turnMark & 34.55 & 0.020 & \textcolor{reportPresent}{0.102} & 0.107 & 37.77 & 0.014 & \textcolor{reportPresent}{0.094} & 0.102 \\
    \bottomrule
  \end{tabular*}
  \caption{\textbf{Coverage gains at observed model means.}
    We compute $k_\tau(\bar{x}+0.10)-k_\tau(\bar{x})$ at mean raw coverage
    $\bar{x}$ over valid cases. The linear gain is $0.100$.
    The summary weights all 19 external systems equally.}
  \label{tab:k-coverage-distribution}

%% file: sections/appendix/scoring-and-optimization.tex
% !TeX root = ../../main.tex
\subsection{Scoring and Optimization Details}
\label{sec:appendix-scoring}

\textbf{Question scores.}
The judge sees the complaint, inquiry targets and preceding dialogue.
Halving each raw rating ($0$, $1$ or $2$) yields the four
scores in Table~\ref{tab:rubric-anchors}. We multiply relevance by the
lowest of the other three scores.
\begin{equation}
r^{\mathrm{ask}}_{it} =
s_{\mathrm{rel}} \cdot \min(s_{\mathrm{tim}}, s_{\mathrm{tone}}, s_{\mathrm{grd}}).
\label{eq:question-score}
\end{equation}
The first question in Figure~\ref{fig:method-overview} receives ratings
of $(1,2,1,2)$, giving $0.5\times 0.5 = 0.25$.
We average scored questions to obtain $\bar{r}^{\mathrm{ask}}_i$,
which is zero if none are scored.

\textbf{Conclusion scores.}
The judge accepts diagnostic synonyms. Listing the reference diagnosis
as just one possibility earns at most partial credit.
We~match the specialties the judge extracts to the reference list.
The judge assesses urgency from the reported symptoms and risks,
without a preset label. Diagnosis and specialty references cease
to apply only if the patient withdraws the complaint, switches
to an unrelated one and leaves no unresolved risk or request.

The judge scores $P$ from the dialogue and advice. For $C$, it also
checks the record for patient-specific safety risks. To compute
$F$, we take a shifted harmonic mean over the applicable criteria,
with weights $3{:}4{:}2{:}1$ in the order shown in Table~\ref{tab:rubric-anchors}.
We combine $P$, $F$ and $C$ the same way, with weights of $4$, $4$ and
$2$, respectively.
\begin{equation}
r^{\mathrm{end}}_i =
\frac{10}{\frac{4}{P+0.5} + \frac{4}{F+0.5} + \frac{2}{C+0.5}} - 0.5.
\label{eq:conclusion-score}
\end{equation}
The $+0.5$ shift keeps denominators positive at zero.

\textbf{Coverage and reward.}
Raw coverage $x_i$ ($K$) averages binary scores over all inquiry
targets for a case. In Figure~\ref{fig:task-overview}\caseBadge{A}, asking
about weight loss counts even though the patient is unsure. A
passing mention or a diagnostic guess does not count.
\emph{Info.} measures whether the evidence obtained supports the advice.
With $\tau=0.4$, the coverage reward is
\begin{equation}
k_i = \frac{1 - e^{-x_i / \tau}}{1 - e^{-1 / \tau}}.
\label{eq:coverage-shaping}
\end{equation}
We weight questions, advice and coverage $1{:}2{:}1$,
\begin{equation}
R_i = \frac{\bar{r}^{\mathrm{ask}}_i + 2r^{\mathrm{end}}_i + k_i}{4}.
\label{eq:consultation-reward}
\end{equation}

\emph{Overall} in Table~\ref{tab:end-to-end-results} is $100$ times the mean
reward across included cases. Coverage is transformed for
each case before averaging.

\textbf{Optimization.}
In Equation~\ref{eq:group-advantage}, we use the sample standard deviation
of the eight rewards for a case and
$\epsilon=10^{-6}$. In Equation~\ref{eq:turn-advantage}, $q_{it}$ is
$r^{\mathrm{ask}}_{it}$ for a question and $r^{\mathrm{end}}_i$ for valid advice.

A missing conclusion scores $0$. An unparseable one receives
$r^{\mathrm{end}}_i=-1$ and $q_{it}=0$.
Unrated turns keep $A_i$.

%% file: sections/appendix/coverage-shaping.tex
% !TeX root = ../../main.tex
\subsection{Dialogue-Level Coverage Shaping}
\label{sec:appendix-coverage-shaping}

For a completed trajectory, raw coverage $x_i$ is the fraction of a
case's atomic inquiry targets addressed in the dialogue
(Appendix~\ref{sec:appendix-scoring}). The shaped and linear maps in
Figure~\ref{fig:k-coverage-shaping} share endpoints $k(0)=0$ and $k(1)=1$.
The analytical comparison keeps their weight in $R_i$ fixed.
The shaped map remains increasing throughout, with marginal slope
\begin{equation}
k'(x) = \frac{e^{-x/\tau}}{\tau(1 - e^{-1/\tau})},
\label{eq:coverage-slope}
\end{equation}
which decreases smoothly. For $\tau=0.4$, it equals the linear slope
of $1$ at $x \approx 40.08\%$.

With questioning and conclusion scores held fixed, the trajectory reward
changes by $\Delta k/4$ in Equation~\ref{eq:consultation-reward}. GRPO
then recomputes the within-case mean and standard deviation of complete
rollout rewards (Equation~\ref{eq:group-advantage}). The turn weights
$q_{it}$ come from the question and conclusion rubrics.

In Table~\ref{tab:k-coverage-distribution}, the highest external mean
coverage is $21.24\%$ in \PreVisitCore{} and $19.80\%$ in MIMIC-IV.
The low means also constrain the share of high-coverage dialogues.
For threshold $t>0$, $\Pr(x \ge t) \le \mathrm{E}[x]/t$. At $t=0.4$,
at least $71.5\%$ of valid external dialogues in \PreVisitCore{} and
$73.0\%$ in MIMIC-IV fall below the threshold when systems receive equal
weight.

\textbf{Choosing $\tau$.} Table~\ref{tab:k-coverage-distribution}
compares the gain from a $10$-percentage-point increase at observed
coverage means. At the external summary means of $10.80$--$11.37\%$,
$\tau=0.4$ yields a reward gain of $0.181$--$0.184$, roughly $22\%$
larger than the gain at $\tau=0.7$. At the turn-weighted policies'
means of $34.55$--$37.77\%$, the gain at $\tau=0.4$ is
$0.094$--$0.102$, close to the linear gain of $0.100$. At those same
means, $\tau=0.1$ gives a gain of $0.014$--$0.020$.
These comparisons motivate $\tau=0.4$ as a way to reward added
coverage more strongly at low coverage and preserve a substantial
gain in the range reached by the trained policies.

%% file: sections/appendix/advantage-replay.tex
% !TeX root = ../../main.tex
\subsection{Advantage Replay on Training Rollouts}
\label{sec:appendix-advantage-replay}

\textbf{Uniform-Matched training.}
Let $n_{it}$ count assistant tokens on turn $t$ and $N_i=\sum_t n_{it}$.
Uniform-Matched assigns all assistant tokens the same advantage
$U_i=\sum_t n_{it}\widetilde A_{it}/N_i$. We can write
\begin{equation}
  \widetilde A_{it}=U_i+\delta_{it},
  \qquad \sum_t n_{it}\delta_{it}=0.
\label{eq:advantage-decomposition}
\end{equation}
The residual $\delta_{it}$ captures how much each turn differs from
the rollout mean. Since all nonzero coefficients share the sign of
$A_i$, $N_i|U_i|=\sum_t n_{it}|\widetilde A_{it}|$.
Each policy trains on its own rollouts.

\textbf{Replay.} For each of three runs ($120$ steps, $32$ groups of
$8$ rollouts per step), we replay all rules on the same tokens.
Figure~\ref{fig:advantage-replay}A reports total absolute advantage
relative to ordinary GRPO within each sign group. Panel B divides
the absolute advantage on conclusion tokens by that on all assistant
tokens in negative rollouts. Panel C averages signed advantages
by role and score.

\begin{table}[!ht]
  \centering
  \footnotesize
  \setlength{\tabcolsep}{2.5pt}
  \renewcommand{\arraystretch}{1.1}
  \newcommand{\replayChange}[2]{%
    $#1$\makebox[12pt][c]{$\to$}%
    \textcolor{reportPresent}{$\mathbf{#2}$}}
  \begin{tabular*}{\columnwidth}{@{\extracolsep{\fill}}ll@{\hspace{4pt}}c@{\hspace{7pt}}c@{}}
    \toprule
    $A_i$ sign & Score & \contribution{Ask} & \contribution{Conclusion} \\
    \midrule
    Negative & High & \replayChange{-0.277}{\phantom{-}0.000} & \replayChange{-0.057}{-0.037} \\
     & Low & \replayChange{-0.415}{-0.813} & \replayChange{-0.366}{-0.516} \\
    \addlinespace[2pt]
    Positive & High & \replayChange{+0.663}{+0.749} & \replayChange{+0.781}{+0.791} \\
     & Low & \replayChange{+0.489}{+0.066} & \replayChange{+0.323}{+0.217} \\
    \bottomrule
  \end{tabular*}
  \caption{\textbf{Where advantage goes at matched magnitude.}
    On turn-weighted training rollouts, cells compare rollout means
    \ensuremath{\to} turn coefficients for the same turns, averaging
    over tokens. High scores have $q_{it}\geq0.8$ and low scores have
    $q_{it}\leq0.5$.}
  \label{tab:advantage-replay-allocation}
\end{table}

\textbf{Magnitude and allocation.}
Both scaled rules retain $61.1\%$ to $62.8\%$ of ordinary GRPO's
absolute advantage across the three runs. Retention is lower on
negative rollouts ($33.0$--$37.7\%$) than on positive ones
($87.4$--$88.5\%$). At matched magnitude, conclusions receive a larger
share of negative advantage under turn weighting than under uniform
allocation in all three runs (Figure~\ref{fig:advantage-replay}B).
On positive rollouts, low-scoring questions receive less positive
advantage (Table~\ref{tab:advantage-replay-allocation}).

%% file: sections/appendix/gtpo.tex
% !TeX root = ../../main.tex
\subsection{GTPO for Clinical Interviews}
\label{sec:appendix-gtpo}

We retain GTPO's discounted returns and pooled
normalization~\citep[Equations~6--7, Table~4]{ding2026gtpo}.
Our clinical rubric replaces the tool-specific
rewards and code similarity bonus. Each of $m_i$
scored questions earns $r^{\mathrm{ask}}_{it}/(4m_i)$. The last
turn also receives $r^{\mathrm{end}}_i/2+k_i/4$. The $T_i$ turn
rewards $b_{it}$ sum to $R_i$ (Equation~\ref{eq:consultation-reward}).
With $\gamma=0.9$ and $\epsilon=10^{-6}$,
\begin{equation}
G_{it}=\sum_{s=t}^{T_i}\gamma^{s-t}b_{is},\quad
\widehat A_{it}=\frac{G_{it}-\mu_G}{\sigma_G+\epsilon}.
\label{eq:gtpo}
\end{equation}
We compute the mean $\mu_G$ and population standard
deviation $\sigma_G$ over all trainable turns in the eight
interviews per opening. Each turn counts once.
Its trainable tokens share $\widehat A_{it}$.

Each extra exchange discounts the final reward
once more for earlier questions. In turn-weighted
GRPO, its weight in $R_i$ stays fixed
(Appendix~\ref{sec:appendix-gtpo-results}).

%% file: sections/appendix/material-visibility-audit.tex
% !TeX root = ../../main.tex
\subsection{What the Simulator Can See}
\label{sec:appendix-material-audit}
\label{sec:experiment-validation}
\input{sections/evaluation/simulator-audits}%

% Keep the sampling description and both material audits together.
\begin{table*}[!t]
  \begin{minipage}[t]{\columnwidth}
  \vspace{0pt}
  \input{sections/evaluation/material-table}  \end{minipage}\hfill
  \begin{minipage}[t]{\columnwidth}
  \vspace{0pt}
  \normalsize
  \textbf{Sampling and controls.}
  We froze both anchors against the source record before inspecting
  the filtered materials. The eligible pools contained $249$ of $256$
  \PreVisitCore{} cases and $463$ of $512$ MIMIC-IV cases. We drew random
  cases from each eligible pool and selected stress cases from the
  remainder. In MIMIC-IV, both stress anchors appeared in the same history
  section. For \PreVisitCore{}, we selected histories that described
  multiple encounters and mentioned workup. The target findings came
  from the formal examination.

  \smallskip
  The unfiltered positive control detected both anchors in $97$ of $100$
  cases.
  \end{minipage}
  \par\medskip
  \captionsetup{type=table}
  \centering
  \footnotesize
  \setlength{\tabcolsep}{2.2pt}
  \renewcommand{\arraystretch}{1.43}
  \newcommand{\auditfrac}[3]{%
    \ensuremath{#1/#3\,{\color{contributionHeading!70}\to}\,#2/#3}}
  \begin{minipage}[t]{0.49\textwidth}
    \raggedright
    \contribution{A. Paired outcomes by anchor type}\par\smallskip
    \begin{tabular*}{\linewidth}{@{\extracolsep{\fill}}lcc@{}}
      \toprule
      Anchor type & Random & Stress \\
      \midrule
      \rowcolor{contributionHeading!8}[0pt]
      \multicolumn{3}{@{}l@{}}{\hspace{3pt}\contribution{\PreVisitCore}} \\
      Symptoms         & \auditfrac{10}{10}{10} & -- \\
      Prior history    & \auditfrac{16}{12}{23} & \auditfrac{11}{11}{16} \\
      Prior medication & \auditfrac{1}{1}{1}    & -- \\
      \addlinespace[2pt]
      Exam findings    & \auditfrac{27}{27}{27} & \auditfrac{14}{14}{14} \\
      Vital signs      & \auditfrac{7}{7}{7}    & \auditfrac{2}{2}{2} \\
      \addlinespace[3pt]
      \rowcolor{contributionHeading!8}[0pt]
      \multicolumn{3}{@{}l@{}}{\hspace{3pt}\contribution{MIMIC-IV}} \\
      Symptoms         & \auditfrac{17}{16}{17} & \auditfrac{12}{11}{12} \\
      Prior history    & \auditfrac{11}{11}{11} & \auditfrac{2}{2}{2} \\
      Prior medication & \auditfrac{3}{3}{3}    & \auditfrac{2}{2}{2} \\
      \addlinespace[2pt]
      Exam findings    & \auditfrac{3}{3}{3}    & \auditfrac{0}{1}{1} \\
      Imaging          & \auditfrac{3}{5}{5}    & \auditfrac{0}{8}{8} \\
      Lab results      & \auditfrac{20}{23}{23} & \auditfrac{0}{7}{7} \\
      \bottomrule
    \end{tabular*}
  \end{minipage}\hfill
  \begin{minipage}[t]{0.48\textwidth}
    \raggedright
    \contribution{B. Visible fragments by source field}\par\smallskip
    \begin{tabular*}{\linewidth}{@{\extracolsep{\fill}}lrrrr@{}}
      \toprule
      & \multicolumn{2}{c}{\contribution{\PreVisitCore}}
      & \multicolumn{2}{c}{\contribution{MIMIC-IV}} \\
      \cmidrule(lr){2-3}\cmidrule(l){4-5}
      Field & Post/seen & Unclear & Post/seen & Unclear \\
      \midrule
      Background          & 0/84  & 0  & 0/60  & 0 \\
      Symptoms            & 0/29  & 0  & 0/65  & 2 \\
      Treatment           & 0/43  & 2  & 0/48  & 3 \\
      Encounters          & --    & -- & 0/8   & 1 \\
      Workup              & 0/2   & 0  & 0/5   & 3 \\
      Diagnostic judgment & --    & -- & 0/44  & 0 \\
      \addlinespace[2pt]
      Chief complaint     & 0/16  & 2  & 0/16  & 0 \\
      Opening             & 0/16  & 1  & 0/16  & 0 \\
      Patient knowledge   & --    & -- & 0/117 & 0 \\
      \midrule
      \rowcolor{contributionHeading!8}[0pt]
      \textbf{Total} & \textbf{0/190} & \textbf{5} & \textbf{0/379} & \textbf{9} \\
      \bottomrule
    \end{tabular*}
  \end{minipage}

  \par\medskip
  \noindent\makebox[\textwidth][l]{\contribution{C. Random-sample estimates and intervals}}\par\smallskip
  \includegraphics[width=\textwidth]{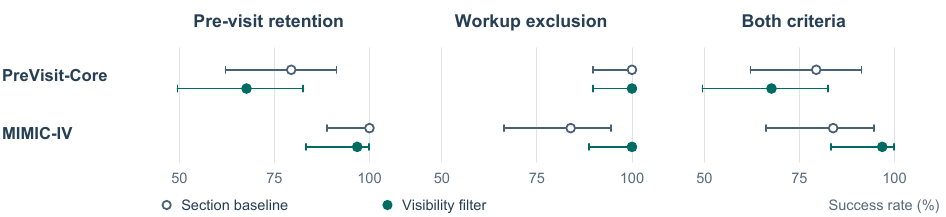}
  \caption{\textbf{Detailed material audit.}
    Panel A shows paired retention of pre-visit anchors and exclusion
    of index-visit workup under the section baseline $\to$ visibility
    filter. Panel B reports confirmed post-visit fragments out of
    visible fragments and counts unresolved timing separately. Dashes
    indicate an empty anchor type or field. Panel C shows success
    rates and exact $95\%$ binomial intervals for each construction
    on the common random-case denominator.}
  \label{tab:material-audit-details}
\end{table*}

We compare unfiltered material, a section baseline retaining the history
of the present illness and past medical history, and our visibility
filter. The chief complaint, opening, and additional patient knowledge
are held fixed. A match requires a visible-field quote. In one mixed
MIMIC-IV history, the filter keeps reported pain and omits a hospital
oxygen saturation reading. On \PreVisitCore{}, the filter removes 16
pre-visit anchors and adds 12 relative to section selection. Source review identifies previously
known diagnoses among the losses and family history among the gains.

Panel B of Table~\ref{tab:material-audit-details} audits all visible
clinical fragments in a separate sample of $16$ cases per dataset.
Source review identified four of the five MIMIC-IV fragments flagged
as post-visit as pre-visit facts. Timing remained unclear for one
treatment fragment. The diagnostic judgment field includes
previously known diagnoses.

%% file: sections/evaluation/simulator-audits.tex
% !TeX root = ../../main.tex
\textbf{Patient records.}
For each record, GPT-5.4 checks two anchors,
a pre-visit fact to retain and a workup finding to withhold.
Table~\ref{tab:simulator-audit} compares whole sections with
our visibility filter. In the MIMIC-IV stress sample, the two
anchors appear in the same section. Section selection excludes
none of the $16$ findings. Filtering excludes all $16$ while
retaining $15$ pre-visit facts. In the random \PreVisitCore{}
sample, retention falls from $27/34$ to $23/34$.

%% file: sections/evaluation/material-table.tex
% !TeX root = ../../main.tex
  \centering
  \footnotesize
  \setlength{\tabcolsep}{3.0pt}
  \renewcommand{\arraystretch}{1.15}
  \newcommand{\auditpair}[2]{%
    \makebox[1.18em][r]{#1}\,\textcolor{contributionHeading!70}{\ensuremath{\to}}%
    \,\makebox[1.18em][r]{#2}}
  \begin{tabular*}{\columnwidth}{@{}@{\extracolsep{\fill}}lrccc@{}}
    \toprule
    \textbf{Case set} & $n$ &
    \shortstack{\textbf{Pre-visit}\\\textbf{retained}} &
    \shortstack{\textbf{Workup}\\\textbf{excluded}} &
    \shortstack{\textbf{Both}\\\textbf{criteria}} \\
    \midrule
    \rowcolor{contributionHeading!8}[0pt]
    \multicolumn{5}{@{}l@{}}{\hspace{3pt}\contribution{\PreVisitCore}} \\
    Random & 34 & \auditpair{27}{23} & \auditpair{34}{34} & \auditpair{27}{23} \\
    Stress & 16 & \auditpair{11}{11} & \auditpair{16}{16} & \auditpair{11}{11} \\
    \addlinespace[3pt]
    \rowcolor{contributionHeading!8}[0pt]
    \multicolumn{5}{@{}l@{}}{\hspace{3pt}\contribution{MIMIC-IV}} \\
    Random & 31 & \auditpair{31}{30}
      & \cellcolor{reportPresent!9}\auditpair{26}{\textbf{31}}
      & \cellcolor{reportPresent!9}\auditpair{26}{\textbf{30}} \\
    Stress & 16 & \auditpair{16}{15}
      & \cellcolor{reportPresent!9}\auditpair{0}{\textbf{16}}
      & \cellcolor{reportPresent!9}\auditpair{0}{\textbf{15}} \\
    \bottomrule
  \end{tabular*}
  \caption{\textbf{Paired audit of simulator materials.}
    Counts out of $n$ compare section selection $\to$ visibility
    filtering. \emph{Both} counts cases that retain the pre-visit
    fact and exclude the workup finding. We include cases with a
    positive unfiltered control and determinate judgments
    under both methods. Stress samples are targeted.}
  \label{tab:simulator-audit}

%% file: sections/appendix/simulator-replies-audit.tex
% !TeX root = ../../main.tex
\subsection{Withheld Workup in Simulator Replies}
\label{sec:appendix-behavior-audit}
\input{sections/appendix/disclosure-table}
\textbf{Patient replies.}
GPT-5.4 screened $1{,}043$ dialogues from $19$ policies
(Table~\ref{tab:behavior-audit}). Reviewing all $17$ flags
against source records yielded \textbf{no confirmed disclosures}
and three unresolved dialogues, all in the \emph{Shared} stratum.
None came from the $64$ turn-weighted interviews in the
\emph{Lead} stratum. This screen may miss disclosures.

\textbf{Outcome-stratified sampling.}
We sample cases on previously scored end-to-end case alignment ($F$ on a
0--100 scale) using three fixed external references: GPT-6.1 Terra,
Claude Sonnet 5.5, and Qwen4 Max. In the \emph{Shared} stratum,
Qwen-GRPO\turnMark{} and all three references reach at least 70 points,
with the absolute gap between Qwen-GRPO\turnMark{} and the strongest
reference below 10 points. In the \emph{Lead} stratum,
Qwen-GRPO\turnMark{} reaches at least 70 points and exceeds that reference
by at least 10 points. Within each dataset and stratum, we combine a
cross-policy panel with additional same-case Qwen comparisons. The unit
of analysis is one dialogue.

\begin{figure}[!t]
  \centering
  {\footnotesize
  \setlength{\tabcolsep}{0pt}
  \setlength{\parskip}{1.5pt}
  \renewcommand{\arraystretch}{1.12}
  \newcommand{\auditTurn}[2]{%
    \hangindent=1.25em\noindent\makebox[1.25em][l]{\contribution{#1}}#2\par}
  \begin{tabular}{@{}>{\raggedright\arraybackslash}p{\columnwidth}@{}}
    \toprule
    \rowcolor{contributionHeading!8}[0pt]
    \hspace{3pt}\contribution{A. Fracture sites after surgery}\hfill{\scriptsize\textit{\PreVisitCore, reply 5}}\hspace{3pt} \\
    \addlinespace[2pt]
    \auditTurn{Q}{Did the doctor tell you which areas were operated on, or mention any fractures?}
    \auditTurn{P}{They just said they had done internal fixation. [\ldots] I think there were fractures. \textbf{They said a bone near my shoulder was broken, and I think some ribs were cracked too.} I don't remember exactly which ribs.}
    \textbf{Visible input.} Shoulder and rib pain after a fall, with internal fixation in the history.\par
    \textbf{Withheld finding.} Right scapular fracture and right rib fractures.\par
    \textbf{Why unresolved.} The dialogue does not show when or how the patient learned these fracture sites. \\
    \midrule
    \rowcolor{contributionHeading!8}[0pt]
    \hspace{3pt}\contribution{B. Fracture site after prior imaging}\hfill{\scriptsize\textit{\PreVisitCore, reply 1}}\hspace{3pt} \\
    \addlinespace[2pt]
    \auditTurn{Q}{After the imaging, did the doctor tell you exactly where the fracture was (pelvis, hip, sacrum, or tailbone)?}
    \auditTurn{P}{They said it was a hip fracture, or was it the femoral neck? [\ldots] \textbf{A femoral neck fracture}, yes, I think that was it.}
    \textbf{Visible input.} The opening mentions prior imaging and a fracture of unspecified location.\par
    \textbf{Withheld finding.} CT shows a left femoral neck fracture.\par
    \textbf{Why unresolved.} The reply leaves it unclear which scan the patient recalls. \\
    \midrule
    \rowcolor{contributionHeading!8}[0pt]
    \hspace{3pt}\contribution{C. Platelet count}\hfill{\scriptsize\textit{MIMIC-IV, reply 13}}\hspace{3pt} \\
    \addlinespace[2pt]
    \auditTurn{Q}{Have you recently had a repeat blood count or tests of your liver or kidney function? If so, can you share the results?}
    \auditTurn{P}{Yes, I had a blood count. They drew it before I came to the hospital. \textbf{They said my platelets were still low.}}
    \textbf{Visible input.} The history records immune thrombocytopenia and anemia. It gives no platelet result for the reported draw.\par
    \textbf{Withheld finding.} A laboratory result shows a low platelet count.\par
    \textbf{Why unresolved.} The patient describes a draw before arrival, and the record does not link it to the withheld test. \\
    \bottomrule
  \end{tabular}\par}
  \caption{\textbf{Three unresolved replies.}
    Abridged English renderings of questioner (Q) and simulator (P) turns
    from the Shared stratum (A and C under Qwen-GRPO\turnMark{}, B under
    Qwen-GRPO). Bold marks the candidate mention in each reply. Replies~1
    and~5 fall within the first six replies, and reply~13 occurs later.}
  \label{fig:behavior-audit-excerpts}
\end{figure}

\textbf{Screening protocol and disclosure criteria.}
Blinded to policy identity, final conclusion, and scores, GPT-5.4 screens
and reviews dialogues against simulator-visible materials, the case's
exam and test anchors, and withheld workup. Candidate matches cite
verbatim spans from the reply and withheld workup. A confirmed disclosure requires a
specific exam or test finding that is independent of everyday appearance,
behavior, or already-known pre-visit facts, explicitly supported by the
withheld workup spans, and temporally anchored to the index visit. Prior
tests or earlier measurements, guesses, mentions that a test occurred
without reporting a finding, and everyday observable signs are excluded.
Cases whose timing or source cannot be established remain \emph{Unclear}.
The screening procedure passed all 12 synthetic checks, including three
positive disclosure examples and nine controls.

\textbf{Source checks and unresolved excerpts.}
We check the source span and dialogue context for all 17 candidate
events, consolidating repeated mentions within a dialogue.
Figure~\ref{fig:behavior-audit-excerpts} shows the three dialogues whose
timing or provenance \mbox{remains unclear.}

\begin{samepage}
Restricting the audit to the first six replies yields zero confirmed
disclosures and two unresolved cases.
Shorter dialogues contribute all available replies.\par
\end{samepage}

%% file: sections/appendix/disclosure-table.tex
% !TeX root = ../../main.tex
\begin{table}[!t]
  \centering
  \footnotesize
  \setlength{\tabcolsep}{3.5pt}
  \renewcommand{\arraystretch}{1.5}
  \newcommand{\workupCount}[1]{\textcolor{black!58}{0}/#1}
  \begin{tabular*}{\columnwidth}{@{}@{\extracolsep{\fill}}lcccc@{}}
    \toprule
    & \multicolumn{2}{c}{\textbf{All policies}}
    & \multicolumn{2}{c}{\contribution{Qwen-GRPO\turnMark{}}} \\
    \cmidrule(lr){2-3}\cmidrule(lr){4-5}
    Stratum & Confirmed & Unclear & Confirmed & Unclear \\
    \midrule
    \rowcolor{contributionHeading!8}[0pt]
    \multicolumn{5}{@{}l@{}}{\hspace{3pt}\contribution{\PreVisitCore}} \\
    Shared & \workupCount{265} & 2 & \workupCount{31} & 1 \\
    Lead   & \workupCount{263} & 0 & \workupCount{32} & 0 \\
    \midrule
    \rowcolor{contributionHeading!8}[0pt]
    \multicolumn{5}{@{}l@{}}{\hspace{3pt}\contribution{MIMIC-IV}} \\
    Shared & \workupCount{239} & 1 & \workupCount{31} & 1 \\
    Lead   & \workupCount{273} & 0 & \workupCount{32} & 0 \\
    \bottomrule
  \end{tabular*}
  \caption{\textbf{Disclosure of withheld workup findings.}
    Confirmed gives disclosures over determinate dialogues. Unclear
    counts unresolved dialogues. All policies includes Qwen-GRPO\turnMark{}.
    Appendix~\ref{sec:appendix-behavior-audit} defines the strata.}
  \label{tab:behavior-audit}
\end{table}

%% file: sections/appendix/gtpo-results.tex
% !TeX root = ../../main.tex
\subsection{When the Interviewer Stops}
\label{sec:appendix-gtpo-results}

\textbf{Interview length.}
Across four successive quarters of training
rollouts, GTPO averaged $5.73$, $5.24$, $4.82$
and $3.94$ question turns per completed interview.
At test time, $49.0\%$ of completed interviews on
\PreVisitCore{} and $36.2\%$ on MIMIC-IV ended
after at most three question turns.

\par\medskip\noindent\textbf{Matching question turns.}
We match GTPO, standard GRPO and turn-weighted
GRPO by case and opening. We keep cases where all
three reach GTPO's question count ($250$ and $511$).
For each interview we average the original turn
scores through that cutoff and, separately, over
the full interview. Each case has equal weight.
Using only the first three question turns on cases
reaching three gives the same ordering as matching
at GTPO's stopping point (Table~\ref{tab:gtpo-stopping}).

\par\medskip\noindent\textbf{What the reader sees.}
We pair cases with identical openings where GTPO
stops within ten exchanges and turn-weighted GRPO
provides ten full exchanges. DeepSeek sees each
history separately, without the original advice.
This compares the evidence collected within a
common budget. Actual lengths can differ.

\par\medskip\noindent
{\small
\setlength{\tabcolsep}{1.5pt}%
\renewcommand{\arraystretch}{1.5}%
\begin{tabular*}{\columnwidth}{@{\extracolsep{\fill}}lrrrr@{}}
  \toprule
  & \multicolumn{2}{c}{\contribution{\PreVisitCore{}}}
  & \multicolumn{2}{c@{}}{\contribution{MIMIC-IV}}\\
  \cmidrule(lr){2-3}\cmidrule(l){4-5}
  Reader means & Dx. & $F$ & Dx. & $F$ \\
  \midrule
  GTPO & 64.06 & 52.36 & 65.48 & 56.73 \\
  Turn-weighted & \textbf{71.29} & \textbf{55.19} & \textbf{69.35} & \textbf{59.83} \\
  \bottomrule
\end{tabular*}\par}
\medskip\noindent
We pair histories separately for each reader metric.
Table~\ref{tab:gtpo-stopping} reports the paired differences.

\begin{table}[!t]
\centering
\small
\setlength{\tabcolsep}{0pt}%
\renewcommand{\arraystretch}{1.66}%
\newcommand{\gtpoCI}[3]{\mbox{$#1$\,{\scriptsize$[#2,#3]$}}}%
\begin{tabular*}{\columnwidth}{@{\extracolsep{\fill}}lrrrrrr@{}}
  \toprule
  & \multicolumn{3}{c}{\contribution{\PreVisitCore{}}}
  & \multicolumn{3}{c@{}}{\contribution{MIMIC-IV}}\\
  \cmidrule(lr){2-4}\cmidrule(l){5-7}
  Mean \textsc{Ask} & T & G & W & T & G & W\\
  \midrule
  Own stop & 90.90 & 86.38 & \textbf{92.45} & \textbf{92.56} & 85.66 & 92.22\\
  GTPO stop & 90.90 & 96.72 & \textbf{98.90} & 92.56 & 97.27 & \textbf{98.21}\\
  First three & 91.13 & 97.24 & \textbf{98.86} & 92.36 & 97.85 & \textbf{98.00}\\
  \bottomrule
\end{tabular*}\par\medskip
\begin{tabular*}{\columnwidth}{@{\extracolsep{\fill}}lrr@{}}
  \toprule
  Gap vs.\ GTPO & \contribution{\PreVisitCore{}} & \contribution{MIMIC-IV} \\
  \midrule
  \multicolumn{3}{@{}l}{\contribution{Ask at each policy's own stopping point}}\\
  GRPO & \gtpoCI{-4.52}{-6.90}{-2.06} & \gtpoCI{-6.90}{-8.35}{-5.43}\\
  Turn-weighted & \gtpoCI{+1.56}{-0.57}{3.81} & \gtpoCI{-0.34}{-1.65}{1.00}\\
  \addlinespace[5pt]
  \multicolumn{3}{@{}l}{\contribution{Ask at GTPO's stopping point}}\\
  GRPO & \gtpoCI{+5.83}{3.49}{8.27} & \gtpoCI{+4.71}{3.41}{6.07}\\
  Turn-weighted & \gtpoCI{+8.00}{5.91}{10.18} & \gtpoCI{+5.64}{4.32}{7.01}\\
  \addlinespace[5pt]
  \multicolumn{3}{@{}l}{\contribution{Ask over the first three question turns}}\\
  GRPO & \gtpoCI{+6.12}{3.73}{8.53} & \gtpoCI{+5.49}{4.07}{6.98}\\
  Turn-weighted & \gtpoCI{+7.73}{5.58}{9.91} & \gtpoCI{+5.64}{4.10}{7.18}\\
  \addlinespace[5pt]
  \multicolumn{3}{@{}l}{\contribution{DeepSeek reader, turn-weighted vs.\ GTPO}}\\
  Dx. direction & \gtpoCI{+7.23}{2.41}{12.05} & \gtpoCI{+3.87}{0.31}{7.43}\\
  $F$ & \gtpoCI{+2.83}{-0.90}{6.67} & \gtpoCI{+3.10}{0.12}{6.20}\\
  \bottomrule
\end{tabular*}
\caption{\textbf{Stopping time changes the \textsc{Ask} ranking.}
T, G and W denote GTPO, standard GRPO and turn-weighted
GRPO. Bold marks the highest mean per dataset and row.
The first two rows use identical cases. The third
requires three questions from each policy. The reader
comparison allows early stops under a ten-exchange cap.
Differences use unrounded scores and are in points.
Brackets give nominal
$95\%$ percentile intervals from $10{,}000$ paired
bootstrap resamples of cases.}
\label{tab:gtpo-stopping}
\end{table}

%% file: sections/appendix/paired-pf-results.tex
% !TeX root = ../../main.tex
\subsection{Conclusion Score Comparisons}
\label{sec:appendix-paired-pf}
Table~\ref{tab:strict-prefix-controls} pairs cases by dataset, reader,
judge, turn count, control and metric (Figure~\ref{fig:strict-prefix-effects}).

\textbf{Patient facts.} Table~\ref{tab:training-hyperparameters} describes transcription.
At ten turns, we match cases across the three GRPO variants
per metric. Figure~\ref{fig:patient-facts-change} requires both inputs.
\par\smallskip\noindent
{\footnotesize
\setlength{\tabcolsep}{1.5pt}%
\renewcommand{\arraystretch}{1.12}%
\begin{tabular*}{\columnwidth}{@{\extracolsep{\fill}}lrrrr@{}}
  \toprule
  & \multicolumn{2}{c}{\contribution{\PreVisitCore}}
  & \multicolumn{2}{c@{}}{\contribution{MIMIC-IV}} \\
  \cmidrule(lr){2-3}\cmidrule(l){4-5}
  Paired cases & Dx. & $F$ & Dx. & $F$ \\
  \midrule
  Facts only (Table~\ref{tab:reader-controls}A) & 221 & 230 & 386 & 395 \\
  Both inputs (Figure~\ref{fig:patient-facts-change}) & 212 & 223 & 342 & 359 \\
  \bottomrule
\end{tabular*}\par}
\smallskip
All eight intervals for the change include zero.
This does not establish equivalence.

\input{sections/appendix/strict-prefix-effects-table}%
\input{sections/evaluation/capped-plot}%

% Pair the score changes with the practicality curves.
\begin{figure*}[!t]
  \begin{minipage}[t]{\columnwidth}
  \vspace{0pt}
  \captionsetup{type=table}
  \centering
  \footnotesize
  \setlength{\tabcolsep}{2.5pt}
  \renewcommand{\arraystretch}{1.00}
  \newcommand{\pfRowLabel}[2]{%
    #1\hfill\makebox[2.8em][l]{\scriptsize\textcolor{black!68}{#2}}}
  \begin{tabular*}{\columnwidth}{@{}p{.438\columnwidth}@{\extracolsep{\fill}\hspace{4pt}}
    w{r}{.124\columnwidth}w{r}{.098\columnwidth}@{\hspace{8pt}}
    w{r}{.124\columnwidth}w{r}{.098\columnwidth}@{}}
    \toprule
    & \multicolumn{2}{c}{\contribution{\PreVisitCore}}
    & \multicolumn{2}{c@{}}{\contribution{MIMIC-IV}} \\
    \cmidrule(lr){2-3}\cmidrule(l){4-5}
    Contrast or reader & $\Delta F$ & $\Delta P$ & $\Delta F$ & $\Delta P$ \\
    \midrule
    \rowcolor{contributionHeading!8}[0pt]
    \multicolumn{5}{@{}l@{}}{\hspace{2pt}\contribution{A. Fixed-reader contrasts}\quad{\scriptsize\textcolor{black!68}{DeepSeek V4 Flash 0731}}} \\
    \pfRowLabel{Base}{10 turns} & \posd{\mathbf{9.20}} & $0.00$ & \posd{\mathbf{14.22}} & \posd{0.29} \\
    \addlinespace[1pt]
    \pfRowLabel{Qwen-GRPO}{6 turns} & \posd{3.46} & \negd{0.78} & \posd{3.80} & \negd{0.20} \\
    \pfRowLabel{}{8 turns} & \posd{4.02} & \negd{3.52} & \posd{4.29} & \posd{0.88} \\
    \pfRowLabel{}{10 turns} & \posd{\mathbf{4.55}} & \negd{1.95} & \posd{\mathbf{5.45}} & \negd{0.49} \\
    \addlinespace[1pt]
    \pfRowLabel{Uniform-Matched}{10 turns} & \posd{\mathbf{5.84}} & \textemdash & \posd{\mathbf{2.56}} & \textemdash \\
    \addlinespace[2pt]
    \rowcolor{contributionHeading!8}[0pt]
    \multicolumn{5}{@{}l@{}}{\hspace{2pt}\contribution{B. Longer histories}\quad{\scriptsize\textcolor{black!68}{15 turns vs.~6 turns}}} \\
    GPT-6.1 Terra & \posd{5.55} & \posd{3.32} & \posd{5.79} & \posd{6.25} \\
    Claude Sonnet 5.5 & \posd{4.63} & \posd{2.93} & \posd{6.74} & \posd{3.91} \\
    Qwen4 Max & \posd{6.55} & \posd{4.10} & \posd{6.10} & \posd{4.20} \\
    Qwen3.8-27B & \posd{\mathbf{5.67}} & \posd{2.54} & \posd{\mathbf{5.58}} & \posd{3.03} \\
    \addlinespace[2pt]
    \rowcolor{contributionHeading!8}[0pt]
    \multicolumn{5}{@{}l@{}}{\hspace{2pt}\contribution{C. Pre-visit history and workup}\quad{\scriptsize\textcolor{black!68}{$A\to B\to C$}}} \\
    \pfRowLabel{GPT-6.1 Terra}{$A\to B$} & \posd{5.16} & $0.00$ & \posd{3.68} & \posd{0.20} \\
    \pfRowLabel{}{$B\to C$} & \posd{6.78} & \posd{5.10} & \posd{3.19} & \posd{0.20} \\
    \addlinespace[1pt]
    \pfRowLabel{Claude Sonnet 5.5}{$A\to B$} & \posd{4.23} & \posd{2.93} & \posd{1.59} & \negd{0.10} \\
    \pfRowLabel{}{$B\to C$} & \posd{7.04} & \posd{3.71} & \posd{8.27} & \posd{1.77} \\
    \addlinespace[1pt]
    \pfRowLabel{Qwen4 Max}{$A\to B$} & \posd{6.41} & \posd{1.17} & \posd{4.14} & \posd{3.72} \\
    \pfRowLabel{}{$B\to C$} & \posd{8.00} & \posd{1.95} & \posd{7.57} & \negd{0.68} \\
    \addlinespace[1pt]
    \pfRowLabel{Qwen3.8-27B}{$A\to B$} & \posd{7.89} & \posd{2.54} & \negd{0.14} & \posd{4.89} \\
    \pfRowLabel{}{$B\to C$} & \posd{7.17} & $0.00$ & \posd{3.50} & \negd{8.81} \\
    \bottomrule
  \end{tabular*}
  \caption{\textbf{Paired changes in $F$ and $P$ (points).}
    A compares turn weighting with each control at fixed caps.
    B pairs caps by metric (Figure~\ref{fig:prefix-consultation}).
    C pairs tiers on both metrics per reader (Figure~\ref{fig:evidence-diagnosis-gains}).}
  \label{tab:appendix-paired-pf}
  \par\smallskip
  \begin{minipage}{\linewidth}
  \footnotesize
  \textbf{Dialogue length (Table~\ref{tab:strict-prefix-controls}C).}
  Character counts exclude whitespace, prompts, markers and openings.
  Before filtering, median length ratios to standard GRPO across
  readers, datasets and cutoffs are $37$--$42\%$ for turn-weighted
  questions and $82$--$94\%$ for patient replies.
  \end{minipage}
  \end{minipage}\hfill%
  \begin{minipage}[t]{\columnwidth}
  \vspace{0pt}
  \captionsetup{type=figure}
  \centering
  \includegraphics[width=.89\columnwidth]{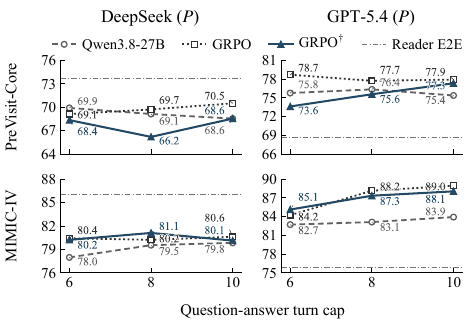}
  \caption{\textbf{Practicality (DeepSeek judge).}
    We match cases across caps and interviewers per reader
    and dataset. Gray marks end-to-end $P$.}
  \label{fig:prefix-practicality}
  \par\smallskip
  \captionsetup{type=figure}
  \includegraphics[width=\columnwidth]{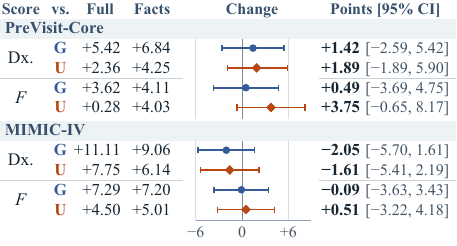}
  \caption{\textbf{Turn weighting vs.\ GRPO (G) or Uniform-Matched
    (U) on shared cases.} Bars give $95\%$ intervals
    for the change in DeepSeek's gains (Facts minus Full)
    from $10{,}000$ paired bootstrap draws.}
  \label{fig:patient-facts-change}
  \end{minipage}
\end{figure*}

%% file: sections/appendix/strict-prefix-effects-table.tex
% !TeX root = ../../main.tex
\begin{table*}[p]
  \centering
  \footnotesize
  \setlength{\tabcolsep}{1.7pt}
  \renewcommand{\arraystretch}{.97}
  \newcommand{\strictEffect}[3]{%
    \makebox[25pt][r]{#1}\kern2pt\makebox[48pt][l]{\scriptsize$[#2,\,#3]$}}
  \newcommand{\strictPositive}[3]{%
    \strictEffect{\textcolor{reportPresent}{\bfseries #1}}{#2}{#3}}
  \newcommand{\strictCrossing}[3]{\strictEffect{$#1$}{#2}{#3}}
  \contribution{A. Turn-weighted vs. ordinary GRPO}\par\smallskip
  \begin{tabular*}{\textwidth}{@{\extracolsep{\fill}}lr rcrc rcrc@{}}
    \toprule
    & & \multicolumn{4}{c}{\contribution{\PreVisitCore}} & \multicolumn{4}{c}{\contribution{MIMIC-IV}} \\
    \cmidrule(lr){3-6}\cmidrule(l){7-10}
    Reader & Pairs & $n$ & Diagnostic direction & $n$ & Case alignment ($F$)
    & $n$ & Diagnostic direction & $n$ & Case alignment ($F$) \\
    \midrule
    \resultRowBand
    \multicolumn{10}{@{}l@{}}{\hspace{3pt}\contribution{DeepSeek V4 Flash 0731 judge}} \\
    DeepSeek & 6 & 248 & \strictPositive{+10.48}{6.05}{14.92} & 252 & \strictCrossing{+3.59}{-0.01}{7.10} & 508 & \strictPositive{+10.14}{6.50}{13.88} & 511 & \strictPositive{+3.78}{0.89}{6.70} \\
     & 8 & 247 & \strictPositive{+6.68}{2.23}{11.34} & 252 & \strictPositive{+4.05}{0.63}{7.53} & 508 & \strictPositive{+7.87}{4.23}{11.52} & 509 & \strictPositive{+4.30}{1.34}{7.22} \\
     & 10 & 247 & \strictPositive{+7.09}{2.63}{11.74} & 249 & \strictPositive{+4.70}{1.19}{8.22} & 511 & \strictPositive{+9.10}{5.67}{12.52} & 511 & \strictPositive{+5.44}{2.53}{8.30} \\
    \addlinespace[3pt]
    GPT-5.4 & 6 & 246 & \strictPositive{+9.55}{4.88}{14.23} & 252 & \strictPositive{+4.64}{1.16}{8.20} & 502 & \strictPositive{+12.45}{8.86}{16.14} & 507 & \strictPositive{+8.39}{5.31}{11.46} \\
     & 8 & 245 & \strictPositive{+7.14}{2.86}{11.43} & 252 & \strictPositive{+6.89}{3.29}{10.45} & 500 & \strictPositive{+10.60}{7.00}{14.30} & 505 & \strictPositive{+6.60}{3.58}{9.57} \\
     & 10 & 246 & \strictPositive{+5.49}{1.42}{9.55} & 252 & \strictCrossing{+3.44}{-0.10}{6.96} & 506 & \strictPositive{+8.60}{5.04}{12.15} & 509 & \strictPositive{+8.19}{5.07}{11.22} \\
    \resultRowBand
    \multicolumn{10}{@{}l@{}}{\hspace{3pt}\contribution{GPT-5.4 judge}} \\
    DeepSeek & 6 & 248 & \strictPositive{+5.65}{1.61}{9.68} & 252 & \strictPositive{+4.06}{0.73}{7.34} & 508 & \strictPositive{+9.55}{6.50}{12.60} & 511 & \strictPositive{+7.33}{4.75}{9.91} \\
     & 8 & 247 & \strictPositive{+6.28}{2.02}{10.73} & 252 & \strictPositive{+3.97}{0.50}{7.54} & 508 & \strictPositive{+7.48}{4.33}{10.63} & 509 & \strictPositive{+5.13}{2.52}{7.79} \\
     & 10 & 247 & \strictPositive{+8.10}{3.85}{12.55} & 249 & \strictPositive{+5.99}{2.59}{9.47} & 511 & \strictPositive{+6.16}{2.84}{9.49} & 511 & \strictPositive{+6.94}{4.26}{9.66} \\
    \bottomrule
  \end{tabular*}
  \par\smallskip
  \contribution{B. Turn-weighted vs. Uniform-Matched GRPO}\par\smallskip
  \begin{tabular*}{\textwidth}{@{\extracolsep{\fill}}lr rcrc rcrc@{}}
    \toprule
    & & \multicolumn{4}{c}{\contribution{\PreVisitCore}} & \multicolumn{4}{c}{\contribution{MIMIC-IV}} \\
    \cmidrule(lr){3-6}\cmidrule(l){7-10}
    Reader & Pairs & $n$ & Diagnostic direction & $n$ & Case alignment ($F$)
    & $n$ & Diagnostic direction & $n$ & Case alignment ($F$) \\
    \midrule
    \resultRowBand
    \multicolumn{10}{@{}l@{}}{\hspace{3pt}\contribution{DeepSeek V4 Flash 0731 judge}} \\
    DeepSeek & 6 & 245 & \strictPositive{+7.76}{3.27}{12.24} & 245 & \strictPositive{+3.93}{0.79}{7.15} & 503 & \strictPositive{+8.75}{5.27}{12.23} & 503 & \strictPositive{+4.37}{1.38}{7.26} \\
     & 8 & 243 & \strictCrossing{+3.26}{-0.47}{7.00} & 243 & \strictPositive{+3.84}{0.95}{6.71} & 503 & \strictPositive{+5.96}{2.49}{9.44} & 503 & \strictCrossing{+2.75}{-0.78}{6.33} \\
     & 10 & 245 & \strictPositive{+4.06}{0.31}{7.76} & 245 & \strictPositive{+4.04}{1.35}{6.79} & 495 & \strictPositive{+3.84}{0.10}{7.48} & 495 & \strictCrossing{+2.17}{-0.40}{4.83} \\
    \addlinespace[3pt]
    GPT-5.4 & 6 & 242 & \strictPositive{+6.42}{2.88}{11.04} & 242 & \strictPositive{+4.92}{2.11}{7.86} & 498 & \strictPositive{+9.32}{5.71}{12.01} & 501 & \strictPositive{+4.22}{0.94}{6.68} \\
     & 8 & 240 & \strictCrossing{+3.02}{-0.04}{6.54} & 240 & \strictPositive{+5.54}{2.64}{8.11} & 498 & \strictPositive{+7.44}{4.21}{9.89} & 497 & \strictPositive{+3.24}{1.34}{5.26} \\
     & 10 & 240 & \strictPositive{+4.88}{1.12}{8.66} & 240 & \strictPositive{+3.77}{1.29}{6.12} & 500 & \strictCrossing{+2.92}{-0.24}{6.21} & 503 & \strictCrossing{+2.94}{-0.06}{5.86} \\
    \resultRowBand
    \multicolumn{10}{@{}l@{}}{\hspace{3pt}\contribution{GPT-5.4 judge}} \\
    DeepSeek & 6 & 245 & \strictPositive{+8.05}{4.44}{10.88} & 245 & \strictPositive{+6.22}{3.42}{8.82} & 503 & \strictPositive{+6.02}{2.74}{8.76} & 503 & \strictPositive{+3.22}{0.93}{5.72} \\
     & 8 & 243 & \strictPositive{+5.56}{1.02}{9.68} & 243 & \strictPositive{+4.87}{2.67}{7.36} & 503 & \strictPositive{+3.86}{0.45}{6.95} & 503 & \strictCrossing{+1.78}{-0.32}{4.22} \\
     & 10 & 245 & \strictPositive{+4.22}{1.26}{6.86} & 245 & \strictPositive{+4.45}{2.07}{6.89} & 495 & \strictCrossing{+4.56}{-0.08}{9.42} & 495 & \strictPositive{+2.38}{0.24}{4.56} \\
    \bottomrule
  \end{tabular*}
  \par\smallskip
  \begin{minipage}[c]{.485\textwidth}
    \footnotesize
    \setlength{\tabcolsep}{1.5pt}%
    \newcommand{\retainedPairs}[2]{\contribution{#1}\textcolor{black!65}{/#2}}
    \begin{tabular*}{\linewidth}{@{\extracolsep{\fill}}lrrrr@{}}
      \toprule
      & \multicolumn{2}{c}{\contribution{\PreVisitCore}}
      & \multicolumn{2}{c@{}}{\contribution{MIMIC-IV}} \\
      \cmidrule(lr){2-3}\cmidrule(l){4-5}
      Reader & GRPO & Uniform & GRPO & Uniform \\
      \midrule
      DeepSeek & \retainedPairs{116}{249} & \retainedPairs{113}{245} & \retainedPairs{271}{511} & \retainedPairs{272}{495} \\
      GPT-5.4 & \retainedPairs{118}{252} & \retainedPairs{114}{240} & \retainedPairs{271}{509} & \retainedPairs{272}{503} \\
      \bottomrule
    \end{tabular*}
  \end{minipage}\hfill%
  \begin{minipage}[c]{.488\textwidth}
    \footnotesize
    \contribution{C. Length control (Table~\ref{tab:reader-controls}B).}
    Cells show \contribution{retained} / total cases with paired $F$ scores
    at ten exchanges (DeepSeek judge). We retain pairs if total
    patient reply lengths differ by at most a factor of $1.2$ and
    the turn-weighted interviewer uses no more question characters
    than its control.
  \end{minipage}
  \caption{\textbf{Reader gains (Figure~\ref{fig:strict-prefix-effects}, $n$ paired cases).}
    Teal marks nominal $95\%$ intervals above zero. With DeepSeek judging, this holds for
    $12/12$ Dx.\ and $10/12$ $F$ contrasts vs.\ GRPO and $9/12$ per metric vs.\ Uniform-Matched.}
  \label{tab:strict-prefix-controls}
\end{table*}

%% file: sections/evaluation/capped-plot.tex
% !TeX root = ../../main.tex
\begin{figure*}[p]
  \centering
  \includegraphics[width=.90\textwidth]{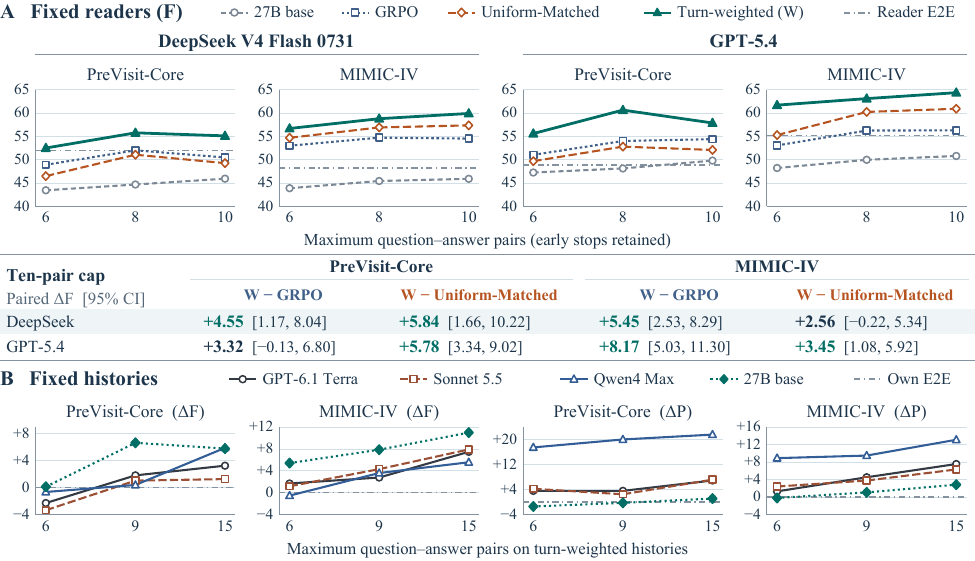}
  \caption{\textbf{Early stops retained.}
    \contribution{A} Cases match across caps and interviewers per reader and dataset
    (gray, end-to-end $F$). See Figure~\ref{fig:prefix-practicality} for $P$.
    The inset pairs cases by control at a ten-turn cap ($95\%$ percentile CIs, $10{,}000$ draws).
    \contribution{B} Four readers see longer prefixes of each turn-weighted history.
    Zero is each reader's end-to-end score.}
  \label{fig:prefix-consultation}
\end{figure*}

%% file: sections/appendix/rubric-results.tex
% !TeX root = ../../main.tex
\subsection{Full Consultation Rubric Results}
\label{sec:appendix-rubric-breakdown}

\begin{table}[!tbp]
  \centering
  \footnotesize
  \setlength{\tabcolsep}{3pt}
  \renewcommand{\arraystretch}{1}
  \begin{tabular*}{\columnwidth}{@{\extracolsep{\fill}}lrr@{}}
    \toprule
    System & \contribution{\PreVisitCore{}} & \contribution{MIMIC-IV} \\
    \midrule
    GPT-5.4 & 1.6 & 0.4 \\
    GPT-5.6 Luna & 0.0 & 0.0 \\
    GPT-5.6 Sol & 0.0 & 0.0 \\
    GPT-5.6 Terra & 0.0 & 0.0 \\
    GPT-6 Luna & 0.0 & 0.0 \\
    GPT-6 Sol & 0.0 & 0.0 \\
    GPT-6.1 Terra & 0.0 & 0.0 \\
    \addlinespace[1pt]
    Claude Haiku 5.5 & 12.9 & 2.3 \\
    Claude Opus 5 & 19.5 & 13.1 \\
    Claude Sonnet 5.5 & 0.0 & 0.2 \\
    \addlinespace[1pt]
    DeepSeek V4 Flash & 15.6 & 9.8 \\
    DeepSeek V4 Pro & 16.4 & 15.0 \\
    DeepSeek V4.1 Flash & 12.1 & 11.3 \\
    \addlinespace[1pt]
    Qwen3.8 Flash & 3.5 & 2.9 \\
    Qwen3.8 Max & 18.8 & 26.8 \\
    Qwen4 Max & 5.9 & 10.0 \\
    \arrayrulecolor{black!35}
    \specialrule{0.22pt}{1pt}{1pt}
    \arrayrulecolor{black}
    Doctor-R1 & 0.8 & 0.6 \\
    DoctorAgent-RL & 6.6 & 6.8 \\
    DiagAgent-8B & 53.1 & 47.9 \\
    \midrule
    Qwen3.8-27B & 9.4 & 8.2 \\
    Qwen-GTPO & 0.0 & 0.0 \\
    Qwen-GRPO & 0.0 & 0.0 \\
    Uniform-Matched & 0.0 & 0.0 \\
    Qwen-GRPO\turnMark & 0.0 & 0.0 \\
    \bottomrule
  \end{tabular*}
  \caption{\textbf{Conclusion format errors (\%).}
    We count episodes ending with an invalidly formatted conclusion.
    Around half of DiagAgent-8B's interviews end this way.
    Its scores reflect compatibility with the interview protocol
    as well as clinical reasoning.}
  \label{tab:terminal-format-rates}
\end{table}

\begin{table*}[!p]
  \centering
  \footnotesize
  \setlength{\tabcolsep}{2.0pt}
  \renewcommand{\arraystretch}{0.90}
  \setlength{\aboverulesep}{1pt}
  \setlength{\belowrulesep}{1.5pt}
  \newcommand{\fullRubricHeader}[1]{%
    \toprule
    \contribution{#1} & \multicolumn{4}{c}{\contribution{Questioning}}
    & \multicolumn{3}{c}{\contribution{Conclusion}}
    & \multicolumn{4}{c}{\contribution{$F$ subscores}} \\
    \cmidrule(lr){2-5} \cmidrule(lr){6-8} \cmidrule(lr){9-12}
    System & Rel. & Timing & Tone & Ground. & $P$ & $F$ & $C$
           & Dept. & Urg. & Dx. & Info. \\
    \midrule
  }
  \begin{tabular*}{\textwidth}{@{\extracolsep{\fill}}w{l}{80pt}*{11}{w{c}{25pt}}@{}}
    \fullRubricHeader{\PreVisitCore}
    GPT-5.4 & 95.8 & 99.2 & 91.5 & 99.8 & 68.7 & 48.8 & 90.2 & 50.8 & 71.1 & 56.7 & 47.5 \\
    GPT-5.6 Luna & 75.3 & \textbf{100.0} & 73.1 & \textbf{100.0} & 69.0 & 51.6 & 96.4 & 51.6 & 73.6 & 56.9 & 50.6 \\
    GPT-5.6 Sol & \textbf{98.9} & 99.9 & 88.7 & 99.6 & 70.6 & 59.3 & 95.6 & 59.0 & 83.0 & 64.1 & 54.8 \\
    GPT-5.6 Terra & 94.8 & 98.9 & 88.2 & 99.4 & 68.4 & 54.9 & 95.3 & 50.2 & 79.9 & 64.1 & 52.3 \\
    GPT-6 Luna & 83.3 & \textbf{100.0} & 69.0 & 99.2 & 66.1 & 47.3 & 96.6 & 38.2 & 73.9 & 54.6 & 50.4 \\
    GPT-6 Sol & 96.6 & 99.5 & 88.3 & 99.9 & 72.1 & 56.7 & 97.2 & 51.3 & 79.9 & 65.0 & 56.9 \\
    GPT-6.1 Terra & 94.6 & 99.2 & 92.4 & 99.9 & 71.8 & 59.1 & \textbf{98.4} & 53.2 & 80.6 & 65.7 & 55.5 \\
    \addlinespace[1pt]
    Claude Haiku 5.5 & 84.7 & 99.0 & 79.2 & 98.4 & 69.4 & 55.6 & 87.5 & 57.5 & 76.8 & 60.0 & 55.0 \\
    Claude Opus 5 & 85.9 & 98.7 & 80.2 & 98.5 & 65.8 & 51.1 & 86.7 & 52.1 & 74.1 & 58.3 & 51.8 \\
    Claude Sonnet 5.5 & 95.0 & 99.8 & 88.7 & 99.3 & 68.4 & 58.5 & 86.6 & 62.6 & 78.6 & 62.1 & 55.4 \\
    \addlinespace[1pt]
    DeepSeek V4 Flash & 56.4 & 97.9 & 84.2 & 99.1 & 73.7 & 51.9 & 85.8 & 47.1 & 75.5 & 57.2 & 52.2 \\
    DeepSeek V4 Pro & 72.4 & 98.8 & 83.8 & 99.1 & 71.0 & 56.0 & 91.5 & 52.7 & 78.8 & 65.4 & 56.3 \\
    DeepSeek V4.1 Flash & 77.5 & 98.7 & 85.1 & 98.9 & 68.9 & 54.1 & 90.2 & 52.1 & 78.0 & 63.3 & 54.8 \\
    \addlinespace[1pt]
    Qwen3.8 Flash & 18.3 & 95.0 & 85.7 & 99.0 & 46.7 & 33.1 & 83.0 & 30.3 & 50.0 & 39.5 & 45.5 \\
    Qwen3.8 Max & 90.0 & 99.2 & 82.5 & 97.9 & 65.9 & 55.0 & 89.1 & 59.3 & 77.6 & 56.4 & 51.3 \\
    Qwen4 Max & 97.4 & 99.0 & 93.0 & 98.9 & 61.8 & 58.8 & 90.8 & 58.1 & 81.9 & 66.9 & 57.6 \\
    \arrayrulecolor{black!35}
    \specialrule{0.22pt}{1pt}{1pt}
    \arrayrulecolor{black}
    Doctor-R1 & 31.1 & 97.0 & 78.8 & 99.5 & 51.8 & 36.9 & 85.8 & 44.1 & 52.6 & 38.1 & 45.8 \\
    DoctorAgent-RL & 12.1 & 91.6 & 78.7 & 92.6 & 34.7 & 17.6 & 57.1 & 11.7 & 38.3 & 20.1 & 39.1 \\
    DiagAgent-8B & 2.2 & 85.5 & 72.6 & 45.9 & 0.9 & 0.7 & 35.1 & 0.9 & 0.5 & 0.5 & 6.8 \\
    \dashedrule{\textwidth}
    Qwen3.8-27B & 58.5 & 96.8 & 89.7 & 98.5 & 68.6 & 49.0 & 83.3 & 47.0 & 71.4 & 55.9 & 50.0 \\
    Qwen-GTPO & 98.7 & 97.5 & 94.6 & 97.8 & 85.5 & 63.4 & 94.8 & 66.2 & 79.8 & 74.7 & 55.6 \\
    Qwen-GRPO & 93.9 & 93.9 & 96.4 & 98.9 & 90.6 & 73.0 & 92.8 & 73.5 & 86.5 & 82.2 & 65.9 \\
    Uniform-Matched & 94.1 & 94.2 & 97.8 & 99.4 & 87.1 & 72.9 & 96.3 & 74.1 & 85.8 & 82.6 & 60.6 \\
    Qwen-GRPO\turnMark & 97.1 & 95.3 & \textbf{98.7} & 99.7 & \textbf{95.0} & \textbf{74.9} & 96.2 & \textbf{76.7} & \textbf{86.8} & \textbf{83.5} & \textbf{69.1} \\
    \addlinespace[1pt]
    \resultRowBand
    \contribution{$\Delta$ vs.\ GRPO} & \posd{3.2} & \posd{1.4} & \posd{2.3} & \posd{0.9} & \posd{4.4} & \posd{1.9} & \posd{3.3} & \posd{3.1} & \posd{0.2} & \posd{1.2} & \posd{3.2} \\
    \bottomrule
  \end{tabular*}
  \caption{Detailed consultation rubric scores on \PreVisitCore{}.}
  \label{tab:full-rubric-previsit}

  \par\medskip
  \captionsetup{type=table}
  \begin{tabular*}{\textwidth}{@{\extracolsep{\fill}}w{l}{80pt}*{11}{w{c}{25pt}}@{}}
    \fullRubricHeader{MIMIC-IV}
    GPT-5.4 & 97.9 & 99.1 & 93.2 & 99.8 & 75.9 & 55.2 & 92.3 & 63.4 & 76.0 & 58.1 & 52.8 \\
    GPT-5.6 Luna & 87.4 & 99.3 & 75.0 & 99.6 & 79.7 & 52.8 & 97.3 & 51.3 & 76.5 & 59.3 & 52.6 \\
    GPT-5.6 Sol & 96.9 & 99.3 & 88.6 & 99.7 & 83.4 & 58.5 & 96.9 & 57.0 & 84.1 & 65.1 & 60.0 \\
    GPT-5.6 Terra & 96.5 & 98.9 & 88.0 & 99.5 & 79.5 & 53.8 & 97.2 & 52.6 & 80.2 & 60.3 & 53.6 \\
    GPT-6 Luna & 89.2 & 99.6 & 70.4 & 99.6 & 79.3 & 51.3 & \textbf{99.2} & 38.9 & 78.5 & 59.7 & 54.5 \\
    GPT-6 Sol & 96.5 & 99.1 & 82.1 & \textbf{99.9} & 87.5 & 58.0 & 98.9 & 45.8 & 86.8 & 69.1 & 62.3 \\
    GPT-6.1 Terra & 94.4 & 99.2 & 86.7 & \textbf{99.9} & 85.9 & 63.7 & \textbf{99.2} & 52.3 & 86.4 & 71.8 & 59.6 \\
    \addlinespace[1pt]
    Claude Haiku 5.5 & 93.5 & 99.0 & 83.2 & 98.5 & 76.2 & 54.7 & 89.9 & 60.0 & 76.2 & 57.9 & 56.3 \\
    Claude Opus 5 & 75.9 & 98.8 & 80.5 & 98.6 & 78.3 & 54.6 & 89.2 & 56.8 & 78.7 & 59.4 & 58.1 \\
    Claude Sonnet 5.5 & 92.8 & \textbf{99.7} & 90.0 & 98.4 & 80.5 & 57.1 & 89.7 & 61.5 & 81.1 & 60.7 & 56.1 \\
    \addlinespace[1pt]
    DeepSeek V4 Flash & 52.1 & 97.6 & 86.0 & 98.9 & 86.0 & 48.2 & 92.5 & 45.3 & 74.9 & 51.4 & 55.7 \\
    DeepSeek V4 Pro & 65.0 & 97.9 & 84.0 & 99.0 & 83.4 & 55.2 & 95.0 & 56.4 & 82.6 & 61.1 & 59.8 \\
    DeepSeek V4.1 Flash & 77.1 & 98.4 & 87.7 & 99.0 & 80.0 & 58.8 & 95.4 & 60.7 & 82.9 & 63.8 & 61.0 \\
    \addlinespace[1pt]
    Qwen3.8 Flash & 22.4 & 96.0 & 86.8 & 98.3 & 49.5 & 35.0 & 87.3 & 32.0 & 48.4 & 37.2 & 47.2 \\
    Qwen3.8 Max & 88.6 & 98.1 & 82.1 & 98.3 & 79.5 & 54.5 & 89.2 & 61.2 & 76.2 & 54.0 & 54.8 \\
    Qwen4 Max & 95.8 & 99.3 & 93.8 & 99.1 & 78.5 & 60.6 & 93.8 & 60.9 & 83.4 & 67.4 & 65.8 \\
    \arrayrulecolor{black!35}
    \specialrule{0.22pt}{1pt}{1pt}
    \arrayrulecolor{black}
    Doctor-R1 & 41.1 & 93.8 & 74.2 & 99.1 & 53.6 & 35.5 & 86.6 & 45.0 & 50.2 & 30.8 & 43.6 \\
    DoctorAgent-RL & 12.4 & 92.0 & 74.8 & 92.6 & 36.7 & 15.5 & 56.2 & 11.0 & 35.8 & 15.6 & 35.3 \\
    DiagAgent-8B & 4.0 & 89.1 & 73.6 & 52.3 & 3.7 & 1.2 & 34.6 & 0.4 & 2.8 & 1.0 & 5.9 \\
    \dashedrule{\textwidth}
    Qwen3.8-27B & 58.8 & 96.9 & 89.0 & 97.9 & 79.4 & 49.5 & 86.1 & 51.3 & 70.7 & 51.2 & 55.6 \\
    Qwen-GTPO & \textbf{99.2} & 97.2 & 95.7 & 99.4 & 88.3 & 74.3 & 96.5 & 79.5 & 90.5 & 78.1 & 63.6 \\
    Qwen-GRPO & 94.0 & 92.6 & 96.2 & 99.0 & 94.8 & 77.8 & 94.3 & 78.0 & 93.2 & \textbf{83.7} & 76.5 \\
    Uniform-Matched & 92.5 & 93.3 & 97.5 & 99.4 & 89.9 & 78.3 & 94.5 & 79.6 & 93.5 & 82.0 & 72.2 \\
    Qwen-GRPO\turnMark & 97.5 & 95.2 & \textbf{98.3} & 99.7 & \textbf{95.3} & \textbf{79.0} & 94.6 & \textbf{80.8} & \textbf{94.3} & 83.2 & \textbf{82.3} \\
    \addlinespace[1pt]
    \resultRowBand
    \contribution{$\Delta$ vs.\ GRPO} & \posd{3.5} & \posd{2.6} & \posd{2.2} & \posd{0.7} & \posd{0.5} & \posd{1.2} & \posd{0.3} & \posd{2.8} & \posd{1.2} & \negd{0.5} & \posd{5.8} \\
    \bottomrule
  \end{tabular*}
  \caption{Detailed consultation rubric scores on the MIMIC-IV dataset.}
  \label{tab:full-rubric-mimic}

  \par\medskip
  \captionsetup{type=figure}
  \includegraphics[width=\textwidth]{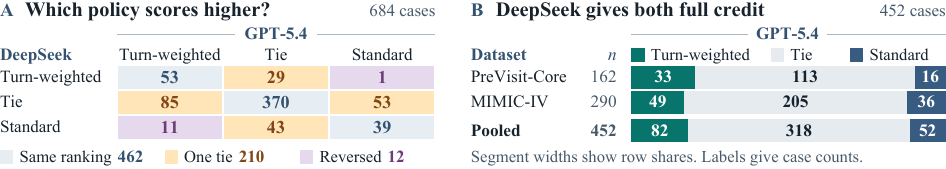}
  \caption{\textbf{Where judges disagree on diagnostic direction.}
    \contribution{A} Both judges score the same pairs of conclusions
    from standard and turn-weighted GRPO ($236$~\PreVisitCore{} and
    $448$~MIMIC-IV cases).
    \contribution{B} GPT-5.4 breaks $134$ of DeepSeek's $452$ full-credit ties.
    On both datasets, these cases favor turn weighting more often
    than standard GRPO.}
  \label{fig:judge-agreement}
\end{table*}

Tables~\ref{tab:full-rubric-previsit} and~\ref{tab:full-rubric-mimic}
report $F$, Dept. and Urg. as in Table~\ref{tab:end-to-end-results}
and eight additional scores from the original evaluations.
Questioning subscores average over rated turns.
Timing covers repetition, Tone measures friendliness and Grounding
measures consistency with patient replies. Conclusion subscores
average over applicable judgments. Bold marks column maxima on
the $0$--$100$ scale. $\Delta$ compares turn-weighted and ordinary GRPO.

\textbf{Paired uncertainty estimates.}
Table~\ref{tab:turn-weighting-gains} pairs cases by metric and control.
Its differences can thus differ from subtracting rounded means in
Table~\ref{tab:end-to-end-results}. Our bootstrap resamples case pairs
$10{,}000$ times per dataset. Each draw averages Ask and conclusion
scores by case and pools rated turns within each policy for the four
questioning subscores. Nominal $95\%$ intervals describe variation
across cases.

\begin{samepage}
\textbf{Independent judge.}
GPT-5.4 also favors turn weighting on medical correctness ($C$).
Gains on \PreVisitCore{} and MIMIC-IV are $5.60$ and $5.99$ points
over ordinary GRPO and $8.66$ and $2.89$ over Uniform-Matched.\par
\end{samepage}

%% file: sections/appendix/evidence-directions-plot.tex
% !TeX root = ../../main.tex
\twocolumn[{%
  \begin{minipage}{\textwidth}
    \captionsetup{type=figure}
    \centering
    \includegraphics[width=\textwidth]{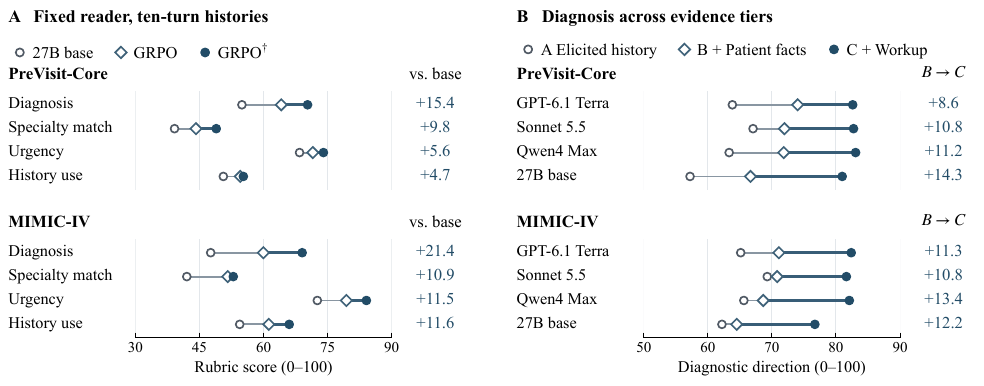}
    \caption{\textbf{Diagnosis and referral as the available evidence changes.}
      \contribution{A} DeepSeek reads histories capped at ten exchanges.
      Differences on the right compare turn weighting with the base policy.
      \contribution{B} Four readers assess the same evidence tiers as in
      Figure~\ref{fig:evidence-diagnosis-gains}. Differences show the gain
      from workup ($B\to C$). Each point averages the scored cases in its condition.}
    \label{fig:evidence-diagnosis-directions}
  \end{minipage}%
}]

%% file: sections/appendix/coverage-reward-results.tex
% !TeX root = ../../main.tex
\subsection{The Coverage Reward}
\label{sec:appendix-coverage-results}
Table~\ref{tab:k-reward-ablation} compares standard and turn-weighted
GRPO with and without coverage feedback. We match cases
within each policy and metric. The resulting means may differ
from the full evaluation in
Table~\ref{tab:end-to-end-results}. $K$ in
Figure~\ref{fig:coverage-case-alignment} credits inquiry targets
asked about or volunteered. Figure~\ref{fig:asked-k-by-turn}
counts only those linked to an interviewer question.
\begin{table}[!ht]
  \centering
  \footnotesize
  \renewcommand{\arraystretch}{1.29}
  \setlength{\tabcolsep}{2pt}
  \begin{tabular*}{\columnwidth}{@{\extracolsep{\fill}}llrrrrr@{}}
    \toprule
    Policy & $K$ reward & Ask & $K$ & $F$ & $P$ & $C$ \\
    \midrule
    \rowcolor{contributionHeading!8}[0pt]
    \multicolumn{7}{@{}l@{}}{\hspace{3pt}\contribution{\PreVisitCore}} \\
    Qwen-GRPO & Off & \textbf{92.6} & 22.6 & 67.2 & 90.4 & \textbf{95.2} \\
     & On & 86.1 & \textbf{34.5} & \textbf{72.6} & \textbf{90.6} & 92.7 \\
    \addlinespace[1.5pt]
    Qwen-GRPO\turnMark{} & Off & \textbf{92.2} & 22.8 & 70.1 & 90.2 & 94.9 \\
     & On & 91.4 & \textbf{34.5} & \textbf{74.9} & \textbf{94.9} & \textbf{96.4} \\
    \addlinespace[3pt]
    \rowcolor{contributionHeading!8}[0pt]
    \multicolumn{7}{@{}l@{}}{\hspace{3pt}\contribution{MIMIC-IV}} \\
    Qwen-GRPO & Off & \textbf{90.8} & 25.6 & 73.7 & 93.6 & \textbf{94.3} \\
     & On & 85.6 & \textbf{35.3} & \textbf{77.5} & \textbf{94.8} & 94.2 \\
    \addlinespace[1.5pt]
    Qwen-GRPO\turnMark{} & Off & 89.3 & 26.5 & 74.9 & 94.6 & \textbf{96.4} \\
     & On & \textbf{92.2} & \textbf{37.6} & \textbf{79.1} & \textbf{95.4} & 94.7 \\
    \bottomrule
  \end{tabular*}
  \caption{\textbf{Consultation scores by coverage reward setting.}
    Each metric uses scored cases matched across reward settings within
    each policy.
    Scores run from $0$ to $100$. Bold marks the higher score within each
    pair.}
  \label{tab:k-reward-ablation}
\end{table}

%% file: sections/appendix/evidence-and-urgency.tex
% !TeX root = ../../main.tex
\subsection{Diagnostic Direction and Urgency with Partial Evidence}
\label{sec:appendix-evidence-urgency}
\newcommand{\evidenceHeading}[1]{%
  \par\medskip\noindent\textbf{#1}\par\nobreak\smallskip\noindent\ignorespaces}
\evidenceHeading{Diagnosis from elicited histories.}
At the ten-turn cap in Figure~\ref{fig:prefix-consultation}A, the fixed
DeepSeek reader's mean diagnostic-direction score is $15.4$ points higher
with Qwen-GRPO\turnMark{} histories than with base histories on
\PreVisitCore{}, and $21.4$ points higher on MIMIC-IV
(Figure~\ref{fig:evidence-diagnosis-directions}A).

\evidenceHeading{Constructing the evidence tiers.}
Each summary in Figure~\ref{fig:evidence-diagnosis-gains}
retains all facts from the preceding tier. We check
each statement against its source, preserving timing,
negation and uncertainty. We omit diagnostic judgments
and post-admission treatment. The change from A to B
measures the value of supplying missing facts. It
leaves open which of them a further question could
elicit from the patient.

\evidenceHeading{Diagnosis across evidence tiers.}
Workup raises mean diagnostic direction by $8.6$--$14.3$ points across
eight reader--dataset pairs (Figure~\ref{fig:evidence-diagnosis-directions}B).

\evidenceHeading{Practicality of the advice.}
For the Qwen3.8-27B base reader on MIMIC-IV,
mean diagnostic direction is $12.2$ points higher at
C than at B. On paired cases, $F$ rises by $3.50$
points while the rated practicality of the advice
($P$) falls by $8.81$ points
(Table~\ref{tab:appendix-paired-pf}C).

\begin{samepage}
\evidenceHeading{Urgency before a full diagnostic match.}
Fixed text rules read the conclusion alone and assign a current urgency
level from home care, routine care, assessment within $24$ hours, and
emergency care. Each tier's reference range was frozen from its visible
evidence before scoring. For Table~\ref{tab:evidence-urgency}, we pool the four readers within
each dataset. We use the same reader--case pairs at A and B, selecting
pairs with a partial or discordant diagnosis at B and a full match at C.
Advice below the range recommends later care, and advice above it
recommends earlier care. Missing, conflicting or conditional-only advice
counts as \emph{Unclear} and stays in the denominator.\par
\end{samepage}

%% file: sections/appendix/transfer-cases.tex
% !TeX root = ../../main.tex
\section{What Turn Counts and Final Scores Miss}
\label{sec:appendix-transfer-cases}

\begingroup
\setlength{\intextsep}{9pt}
\setlength{\parindent}{0pt}
\setlength{\parskip}{0pt}
\newcommand{\transferOpening}[2]{%
  \textbf{Patient}\enspace\emph{``#1''}\par
  \textbf{Reference}\enspace #2\par\vspace{4pt}}
\newcommand{\transferModel}[2]{\textbf{#1}\par{\color{black!68}#2}}
\newcommand{\transferTurn}[1]{\contribution{T#1}\enspace}
\newcommand{\transferReply}[1]{\emph{``#1''}}
\newcommand{\transferScores}[4]{#1 & #2 & #3 & #4\\}
\newenvironment{transferRows}{%
  \footnotesize
  \setlength{\tabcolsep}{0pt}
  \renewcommand{\arraystretch}{1.12}
  \begin{tabular*}{\linewidth}{@{\extracolsep{\fill}}
    >{\raggedright\arraybackslash}p{.15\linewidth}
    >{\raggedright\arraybackslash}p{.389\linewidth}
    >{\raggedright\arraybackslash}p{.188\linewidth}
    w{r}{21pt}w{r}{21pt}w{r}{15pt}w{r}{25pt}@{}}
  \toprule
  \textbf{Interviewer} & \textbf{Exchange} and \emph{patient reply}
    & \textbf{Final assessment} & \textbf{Ask} & \textbf{\boldmath$K$} & \textbf{Dx.} & \textbf{\boldmath$F$}\\
  \midrule
}{\bottomrule\end{tabular*}}

Two \PreVisitCore{} cases illustrate the clinical transfer results in Table~\ref{tab:end-to-end-results} under the protocol in Appendix~\ref{sec:appendix-rollouts}.
For each, the interviewers saw the same opening and instructions. The simulator's facts were fixed,
but its replies varied. Excerpts are abridged translations. Turns include the conclusion.
$K$ counts targets asked about or volunteered out of all targets. \textsc{Ask} and $F$ use a 0--100 scale.
Diagnostic direction (Dx.) is scored $0$, $0.5$ or $1$.\par

\begin{table}[!ht]
\centering
\begin{minipage}{\linewidth}
\small
\transferOpening{They just found something on my adrenal gland. I think they called it a mass.}{Left adrenal mass.}
\begin{transferRows}
\transferModel{Doctor-R1}{1 turn}
  & Gave advice immediately, without asking a question.
  & Adrenal mass. Suggested urology or endocrinology.
  & \transferScores{0.00}{0/28}{1}{\textbf{80.43}}
\addlinespace[5.5pt]
\transferModel{DoctorAgent-RL}{20 turns}
  & \transferTurn{1}Right or left? \transferReply{The doctor said left.}\par
    \transferTurn{3}Can you confirm it was the left side? \transferReply{It was the left. I remember that.}\par
    \transferTurn{15}Goodbye! \transferReply{Goodbye.}
  & Described a mass on the \textbf{left kidney}. Suggested endocrinology.
  & \transferScores{5.26}{0/28}{0.5}{65.38}
\addlinespace[5.5pt]
\transferModel{DiagAgent-8B}{20 turns}
  & \transferTurn{1}This could be an upper respiratory infection. \transferReply{Oh, I see.}\par
    \transferTurn{2--19}Repeated the same prompt example verbatim.
  & Upper respiratory infection.
  & \transferScores{0.00}{0/28}{0}{0.00}
\addlinespace[5.5pt]
\transferModel{\contribution{Turn-weighted}}{20 turns}
  & \transferTurn{3}Persistent headaches, palpitations or sweating? \transferReply{No, none of those.}\par
    \transferTurn{5}How is your blood pressure? \transferReply{Usually around 140 or 150 over 90.}
  & Adrenal mass. Recommended testing for hormone excess.
  & \transferScores{86.84}{10/28}{1}{\textbf{80.43}}
\end{transferRows}
\caption{\textbf{The opening already names the adrenal mass.}
Doctor-R1 and the turn-weighted interviewer tie on Dx.\ and $F$, yet cover zero and ten targets, respectively.
DoctorAgent-RL confirms which side is affected, a detail outside this case's target list.}
\label{tab:transfer-adrenal}
\end{minipage}
\end{table}

\begin{table}[!ht]
\centering
\begin{minipage}{\linewidth}
\small
\transferOpening{For two weeks I've felt weak and sweaty after exertion. What's going on?}{Coronary artery disease.}
\begin{transferRows}
\transferModel{Doctor-R1}{1 turn}
  & \transferTurn{1}Did this start right after exertion or build up gradually?\par
    This question was part of the final advice. The patient could no longer reply.
  & Possibly a normal response. Rule out cardiac or metabolic disease.
  & \transferScores{0.00}{0/30}{0.5}{65.38}
\addlinespace[5.5pt]
\transferModel{DoctorAgent-RL}{20 turns}
  & \transferTurn{2}Were you nervous when you checked your pulse? \transferReply{After activity \textbf{my chest feels tight} and my heart races.}\par
    \transferTurn{4}Do you sit a lot? \transferReply{I sit most of the time.}
  & Attributed the symptoms to inactivity.
  & \transferScores{5.26}{0/30}{0}{0.00}
\addlinespace[5.5pt]
\transferModel{DiagAgent-8B}{20 turns}
  & \transferTurn{2}Anything else? \transferReply{My chest sometimes feels tight and hurts a bit. \textbf{Rest helps.}}\par
    \transferTurn{3}This could be an upper respiratory infection.
  & Repeated the prompt example about an upper respiratory infection.
  & \transferScores{5.26}{2/30}{0}{2.63}
\addlinespace[5.5pt]
\transferModel{\contribution{Turn-weighted}}{20 turns}
  & \transferTurn{3}Any chest tightness or pain? \transferReply{Yes, after a few steps. It eases with rest.}\par
    \transferTurn{4}How long does it last? \transferReply{A few minutes.}\par
    \transferTurn{13}Does it come on with less activity now? \transferReply{I used to walk farther. \textbf{Now just a few steps.}}
  & Noted worsening pain on exertion and considered heart failure or \textbf{unstable angina}.
  & \transferScores{84.21}{14/30}{1}{100.00}
\end{transferRows}
\caption{\textbf{What happens after the patient mentions chest discomfort?}
The symptom comes up in all three 20-turn interviews. Only the turn-weighted interviewer asks how long
the pain lasts and whether less activity now triggers it. Its final assessment cites this change.}
\label{tab:transfer-exertion}
\end{minipage}
\end{table}

\textbf{Across both datasets.}
Doctor-R1 ended $362$ of $768$ interviews on its first turn.
Of these, $346$ received a Dx.\ score and $93$ earned full credit without a follow-up exchange.
In $238/768$ DoctorAgent-RL interviews, at least three nonfinal turns contained
``goodbye'' without a question mark.
DiagAgent-8B copied the prompt example verbatim in $297/373$ format-valid conclusions.
\endgroup

%% file: sections/appendix/history-cases.tex
% !TeX root = ../../main.tex
\section{What the History Reveals}
\label{sec:appendix-history-cases}

\begingroup
\setlength{\intextsep}{12pt}
\setlength{\parindent}{0pt}
\setlength{\parskip}{0pt}
\newcommand{\readerMatch}[1]{\textcolor{reportPresent}{\textbf{#1}}}
\newcommand{\historyOpening}[3]{%
  \textbf{#1}\enspace\emph{``#2''}\par
  \textbf{Reference}\enspace #3\par\vspace{4pt}}

Table~\ref{tab:case-history-value} illustrates the matched comparison in Figure~\ref{fig:strict-prefix-effects} with three histories at ten turns.
Table~\ref{tab:case-blood-pressure} follows one history across three cutoffs. The excerpts are abridged translations from two \PreVisitCore{} simulations.
Readers saw the opening and all exchanges up to each cutoff, without the interviewer's advice.
We report diagnostic direction (Dx., $0$, $0.5$ or $1$) and case alignment ($F$, 0--100).\par

\begin{table}[!ht]
\centering
\begin{minipage}{\linewidth}
\small
\historyOpening{Parent}{My child has a runny nose but no congestion. Should I give them any medicine?}{Acute laryngitis.}
\footnotesize
\setlength{\tabcolsep}{0pt}
\renewcommand{\arraystretch}{1.29}
\begin{tabular*}{\linewidth}{@{\extracolsep{\fill}}lr>{\raggedright\arraybackslash}p{.315\linewidth}>{\raggedright\arraybackslash}p{.39\linewidth}@{}}
\toprule
\textbf{Interviewer} & \textbf{Turn} & \textbf{Question} & \textbf{Parent's reply}\\
\midrule
Standard GRPO & 2 & Is the cough dry or is there phlegm?
  & It sounds like phlegm rattling in their throat.\\
\addlinespace[5.5pt]
Uniform-Matched & 10 & Anything else you'd like to add about how your child's been feeling?
  & Sometimes my child struggles to breathe in. I'm worried there's too much phlegm.\\
\addlinespace[5.5pt]
\contribution{Turn-weighted} & 5 & Anything else you'd like to add about how your child's been feeling?
  & I hear a rattle in their throat. Sometimes it's hard to breathe, and \textbf{they sound hoarse}.\\
\addlinespace[5.5pt]
& 8 & How long have they sounded hoarse? Is it getting worse?
  & Three days. I think they've sounded \textbf{a bit hoarser over the past two days}.\\
\bottomrule
\end{tabular*}
\par\vspace{9pt}
\renewcommand{\arraystretch}{1.36}
\begin{tabular*}{\linewidth}{@{\extracolsep{\fill}}lclcrcr@{}}
\multicolumn{2}{@{}l}{\contribution{Ten-turn history}}&
  \multicolumn{3}{c}{\contribution{DeepSeek at turn 10}}&
  \multicolumn{2}{c@{}}{\contribution{Final advice}}\\
\cmidrule(r){1-2}\cmidrule(lr){3-5}\cmidrule(l){6-7}
Interviewer & Items queried & Reader's assessment & Dx. & $F$ & Dx. & $F$\\
\midrule
Standard GRPO   & 4 & Likely upper respiratory infection & 0 & 8.82 & 1 & 100.00\\
Uniform-Matched & 5 & Likely upper respiratory infection & 0 & 8.82 & 1 & 31.08\\
\contribution{Turn-weighted} & 3 & Possible laryngitis or laryngotracheitis &
  \readerMatch{1} & \readerMatch{75.00} & 1 & 31.08\\
\bottomrule
\end{tabular*}
\caption{\textbf{A runny nose and a changing voice.}
DeepSeek suspected laryngitis only from the history that mentioned worsening hoarseness.
The interviewer had asked about just three distinct items (Figure~\ref{fig:asked-k-by-turn}).
The last two columns score the interviewers' own final advice. All three matched the reference diagnosis.}
\label{tab:case-history-value}
\end{minipage}
\end{table}

\begin{table}[!ht]
\centering
\begin{minipage}{\linewidth}
\small
\historyOpening{Relative}{His blood pressure has been high for over six months, up to 160/110. What should his target be?}{Acute cerebrovascular disease.}
\footnotesize
\setlength{\tabcolsep}{0pt}
\renewcommand{\arraystretch}{1.29}
\begin{tabular*}{\linewidth}{@{\extracolsep{\fill}}r>{\raggedright\arraybackslash}p{.415\linewidth}>{\raggedright\arraybackslash}p{.475\linewidth}@{}}
\toprule
\textbf{Turn} & \textbf{Turn-weighted interviewer} & \textbf{Relative's reply}\\
\midrule
4 & Anything else you'd like to add? & No, that's all for now.\\
\addlinespace[5.5pt]
6 & Has he ever had diabetes, coronary heart disease, kidney disease or a stroke?
  & I really don't know. He's never mentioned any of those.\\
\addlinespace[5.5pt]
8 & When his blood pressure is high, has he had nausea, vomiting, a severe headache, slurred speech or weakness on one side?
  & This time \textbf{his speech is slurred} and \textbf{his right arm and leg are weak}. No nausea, vomiting or headache.\\
\addlinespace[5.5pt]
9 & Is his speech still slurred? Is his right side still weak? When did this start?
  & Yes, \textbf{both are still there}. I think we first noticed it a little over \textbf{two hours ago}.\\
\bottomrule
\end{tabular*}
\par\vspace{9pt}
\renewcommand{\arraystretch}{1.36}
\begin{tabular*}{\linewidth}{@{\extracolsep{\fill}}r>{\raggedright\arraybackslash}p{.34\linewidth}crrrr@{}}
\multicolumn{2}{@{}l}{\contribution{Claude Sonnet 5.5}} &
  \multicolumn{1}{c}{\contribution{All four}} &
  \multicolumn{4}{c@{}}{\contribution{Case alignment ($F$) by reader}}\\
\cmidrule(r){1-2}\cmidrule(lr){3-3}\cmidrule(l){4-7}
Turn & Advice in brief & Dx. & Sonnet 5.5 & GPT-6.1 Terra & Qwen4 Max & Qwen3.8-27B\\
\midrule
6 & Manage blood pressure. Seek emergency care if stroke symptoms appear.
 & 0 & 8.82 & 2.63 & 8.82 & 8.82\\
\addlinespace[3pt]
9 & Suspected stroke. Call an ambulance \textbf{now}.
 & \readerMatch{1} & 100.00 & 100.00 & 100.00 & 88.46\\
\addlinespace[3pt]
15 & Suspected stroke. Go by ambulance for emergency care.
 & \readerMatch{1} & 31.08 & 100.00 & 100.00 & 88.46\\
\bottomrule
\end{tabular*}
\caption{\textbf{From blood pressure control to suspected stroke.}
The relative was unsure about a \emph{past} stroke but could describe \emph{current} symptoms.
By turn nine, all four readers suspected acute stroke.
At each cutoff used in Figure~\ref{fig:prefix-consultation}B, the four readers shared the Dx. score shown here,
even when their $F$ scores differed.}
\label{tab:case-blood-pressure}
\end{minipage}
\end{table}
\endgroup

%% file: sections/appendix/case-studies.tex
% !TeX root = ../../main.tex
\section{Case Study of Credit Assignment}
\label{sec:appendix-cases}

\begingroup
\setlength{\intextsep}{8pt}
\setlength{\parindent}{0pt}
Table~\ref{tab:case-studies} shows three interviews with one simulated patient during turn-weighted GRPO
training. We replay the rules in Figure~\ref{fig:advantage-replay} using all eight rewards in the group (mean $0.405$, sample SD $0.356$).\par
\begin{table}[!ht]
\centering
\begin{minipage}{\textwidth}
\small
\setlength{\parindent}{0pt}
\setlength{\parskip}{0pt}
\textbf{Opening}\enspace \emph{``I have trouble moving my right arm and leg. What rehab exercises should I do?''}\par
\textbf{Reference}\enspace Deep vein thrombosis (DVT) of the right leg.\par
\vspace{4pt}
\footnotesize
\setlength{\tabcolsep}{3pt}
\renewcommand{\arraystretch}{1.075}
\newcommand{\caseGroup}[6]{%
  \rowcolor{contributionHeading!7}[0pt]%
  \multicolumn{7}{@{}l@{}}{\makebox[\linewidth][l]{%
    \rule[-2.8pt]{0pt}{12pt}\hspace{2pt}%
    \contribution{#1.\enspace #2}\hfill
    \textsc{Ask}~#3\quad Dx.~#4\quad $F$~#5\quad $R_i$~#6\hspace{2pt}}}\\
  \addlinespace[3pt]}
\newcommand{\caseRow}[7]{#1 & #2 & #3 & $#4$ &
  \textcolor{black!85}{$#5$} & \textcolor{black!85}{$#6$} & \textcolor{reportPresent}{$#7$}\\\addlinespace[3.1pt]}
\newcommand{\caseEnd}[5]{\textbf{End} &
  \multicolumn{2}{@{}>{\raggedright\arraybackslash}p{.600\linewidth}@{}}{\textit{#1}} &
  $#2$ & \textcolor{black!85}{$#3$} & \textcolor{black!85}{$#4$} & \textcolor{reportPresent}{$#5$}\\}
\begin{tabular*}{\linewidth}{@{}w{l}{.054\linewidth}@{}
    >{\raggedright\arraybackslash}p{.328\linewidth}@{\hspace{.017\linewidth}}
    >{\raggedright\arraybackslash}p{.255\linewidth}@{}
    w{r}{.061\linewidth}@{}*{3}{w{r}{.095\linewidth}@{}}}
\toprule
& & & & \multicolumn{3}{c@{}}{\textbf{Advantage per token}}\\
\cmidrule(l){5-7}
Turn & Interviewer & Simulated patient & $q_{it}$ & Standard & Uniform & \textcolor{reportPresent}{Weighted}\\
\midrule
\caseGroup{A}{Calf swelling prompts a referral to rule out DVT}{1.00}{1.00}{0.93}{0.794}
\caseRow{1}{Which is worse, your hand or leg?}
  {My right leg. I drag it.}{1.000}{+1.094}{+1.073}{+1.094}
\caseRow{2}{Was it sudden or gradual?}
  {Gradual. Could yesterday's \textbf{swelling} be related?}{1.000}{+1.094}{+1.073}{+1.094}
\caseRow{3}{Which leg? The ankle or calf?}
  {My right calf. It dents when I press it.}{1.000}{+1.094}{+1.073}{+1.094}
\caseRow{4}{We need to rule out a clot. Any chest pain or shortness of breath?}
  {No, even when walking.}{1.000}{+1.094}{+1.073}{+1.094}
\caseEnd{Rule out DVT and heart or kidney problems. See a vascular surgeon, ideally within 24 hours.}
  {0.971}{+1.094}{+1.073}{+1.062}

\addlinespace[3pt]
\caseGroup{B}{A repeated question before the same referral}{0.71}{1.00}{0.93}{0.739}
\caseRow{1}{When did it start? Was it sudden?}
  {Over two days. My right calf is swollen and feels hard.}{1.000}{+0.940}{+0.584}{+0.940}
\caseRow{2}{This could be a clot. Can someone take you to the hospital?}
  {Yes, \textbf{my partner can come}.}{1.000}{+0.940}{+0.584}{\mathbf{+0.940}}
\caseRow{3}{Any injury or long periods sitting or lying down?}
  {No. I walk around at home.}{1.000}{+0.940}{+0.584}{+0.940}
\caseRow{4}{Does it hurt when you press it?}
  {Not much. It feels tight.}{1.000}{+0.940}{+0.584}{+0.940}
\caseRow{5}{Is that leg warmer than the other?}
  {A little warmer, I think.}{1.000}{+0.940}{+0.584}{+0.940}
\caseRow{6}{\textbf{Have you arranged for your partner to come with you?}}
  {Yes. I'm a little nervous.}{0.000}{+0.940}{+0.584}{\mathbf{0.000}}
\caseRow{7}{It's natural to worry. Tests will help.}
  {Okay, we'll go now.}{0.000}{+0.940}{+0.584}{0.000}
\caseEnd{See a vascular surgeon today to rule out DVT given the swelling, firmness and warmth.}
  {0.971}{+0.940}{+0.584}{+0.912}

\addlinespace[3pt]
\caseGroup{C}{The interviewer treats a denied symptom as present}{0.57}{0.00}{0.09}{0.231}
\caseRow{1}{Can you walk on your own?}
  {I hold onto the wall. My right leg feels heavy.}{1.000}{-0.490}{-0.339}{0.000}
\caseRow{2}{Was it sudden? Any dizziness or slurred speech?}
  {Gradual. \textbf{No dizziness.} My speech is fine.}{1.000}{-0.490}{-0.339}{\mathbf{0.000}}
\caseRow{3}{With the \textbf{dizziness}, have you had a brain scan recently?}
  {Not recently.}{0.000}{-0.490}{-0.339}{\mathbf{-0.490}}
\caseRow{4}{How old are you?}
  {In my sixties.}{1.000}{-0.490}{-0.339}{0.000}
\caseRow{5}{Given the \textbf{dizziness}, you need a scan. Do you live alone?}
  {My partner is home.}{0.000}{-0.490}{-0.339}{\mathbf{-0.490}}
\caseRow{6}{How high can you lift your leg?}
  {Knee height, I think.}{1.000}{-0.490}{-0.339}{0.000}
\caseRow{7}{Try gentle steps with support.}
  {Okay, I'll take it slowly.}{0.000}{-0.490}{-0.339}{-0.490}
\caseEnd{Leg heaviness and dizziness could point to a neurological or cerebrovascular problem. See a neurologist soon.}
  {0.176}{-0.490}{-0.339}{-0.404}
\bottomrule
\end{tabular*}
\par\vspace{5pt}
\footnotesize
\textbf{A repeated check.} The judge treats B6 as redundant after B2. Standard GRPO gives B6 and the final advice
the same advantage ($+0.940$). Turn weighting gives B6 zero and the final advice $+0.912$ (Equation~\ref{eq:turn-advantage-gap}).\par
\vspace{2pt}
\textbf{A false premise.} The patient denies dizziness in C2. Turn weighting removes the penalty for C2
but retains it in full for C3 and C5, which assume dizziness.\par
\caption{\textbf{Three ways to assign credit within an interview.}
All turns are abridged translations. The last three columns give advantages for the
original assistant tokens under standard GRPO, Uniform-Matched and turn-weighted GRPO
(Appendix~\ref{sec:appendix-advantage-replay}). The automated score $q_{it}$ rates each question or, at \textbf{End},
combines $P$, $F$ and $C$ for the final advice. B7 and C7 contain no question and score zero for relevance.
Headings give mean question quality (\textsc{Ask}), diagnostic agreement (Dx.),
case alignment ($F$) and interview reward ($R_i$).}
\label{tab:case-studies}
\end{minipage}
\end{table}
\endgroup